\PassOptionsToPackage{table}{xcolor} 
\documentclass{fairmeta}

\usepackage{amsmath}        
\usepackage{amsfonts}       
\usepackage{url}            
\usepackage{nicefrac}       
\usepackage{float}          
\usepackage{array}          
\usepackage{tabularx}       
\microtypesetup{expansion=false,protrusion=false}

\definecolor{tabGrpA}{HTML}{E8F0F9}
\definecolor{tabGrpB}{HTML}{E6F2EA}
\definecolor{tabGrpC}{HTML}{FBF0DC}

\title{\fontsize{18.8}{22}\selectfont Panova 1.0: A Foundation Model for Panoramic Image Generation}

\author{Xinliang Wang}
\author[\dagger]{Yifeng Shi}
\author{Mingwei Xing}
\author{Weiwei Tan}
\author{Zhenjia Li}
\author{Jinrang Jia}
\affiliation{%
  \protect\raisebox{\dimexpr(\fontcharht\font`K-\baselineskip)/2\relax}[0pt][0pt]{%
    \protect\includegraphics[height=\baselineskip]{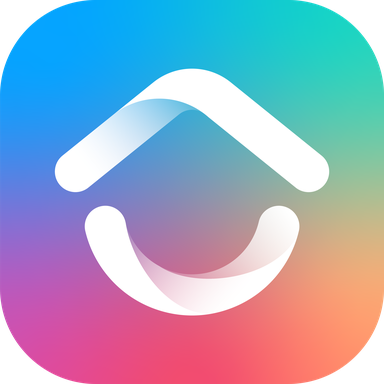}%
  }\hspace{0.3em}Ke Holdings Inc.}
\contribution[\dagger]{Corresponding author: \email{shiyifeng@tju.edu.cn}}

\abstract{
A full-sphere panorama captures the complete $360^\circ$ horizontal and $180^\circ$ vertical field of view from a single viewpoint and is typically stored as an equirectangular projection (ERP). ERP images must keep the left and right boundaries periodic, absorb latitude-dependent scale distortion, and stay coherent across viewing directions. We present Panova 1.0, a foundation model for panoramic image generation, together with a framework for scalable data curation, ERP-aware post-training, and multidimensional evaluation. From 12,201,444 multi-source candidates, an ERP-aware pipeline selects approximately one million captioned training panoramas. Building on FLUX.2-klein-base-9B, we combine circular positional encoding, circular latent encoding and decoding, and projection-aware flow matching into a strong baseline, then add Sphere-aware Detail LoRA and Step- and Region-aware On-Policy Distillation (SR-OPD) so that pretrained visual detail can be transferred while better preserving spherical consistency. Panobench scores eight objectives: global image-text alignment, fine-grained question answering, target-style adherence, visual quality, aesthetics, seam continuity, cross-seed diversity, and agreement with a real-world panorama distribution, and it checks those metrics with controlled diagnostics. On this benchmark Panova 1.0 leads the compared panoramic generators in text alignment, fine-grained instruction following, visual quality, aesthetic performance, and style control, while remaining competitive in seam continuity. The Panova framework further supports 8-step sampling for faster generation, panorama inpainting and outpainting, and high-resolution detail enhancement. The project page is available at \url{https://fyting.github.io/Panova-1.0}.
}

\crefname{subsection}{Section}{Sections}
\Crefname{subsection}{Section}{Sections}
\crefname{subsubsection}{Section}{Sections}
\Crefname{subsubsection}{Section}{Sections}

\titleformat{\paragraph}[hang]{\normalsize\sffamily\bfseries}{}{0pt}{}
\titlespacing*{\paragraph}{0pt}{1.25ex plus 0.2ex minus 0.2ex}{0.5ex}

\begin{document}
\maketitle

\begin{figure}[H]
  \centering
  \includegraphics[width=\textwidth]{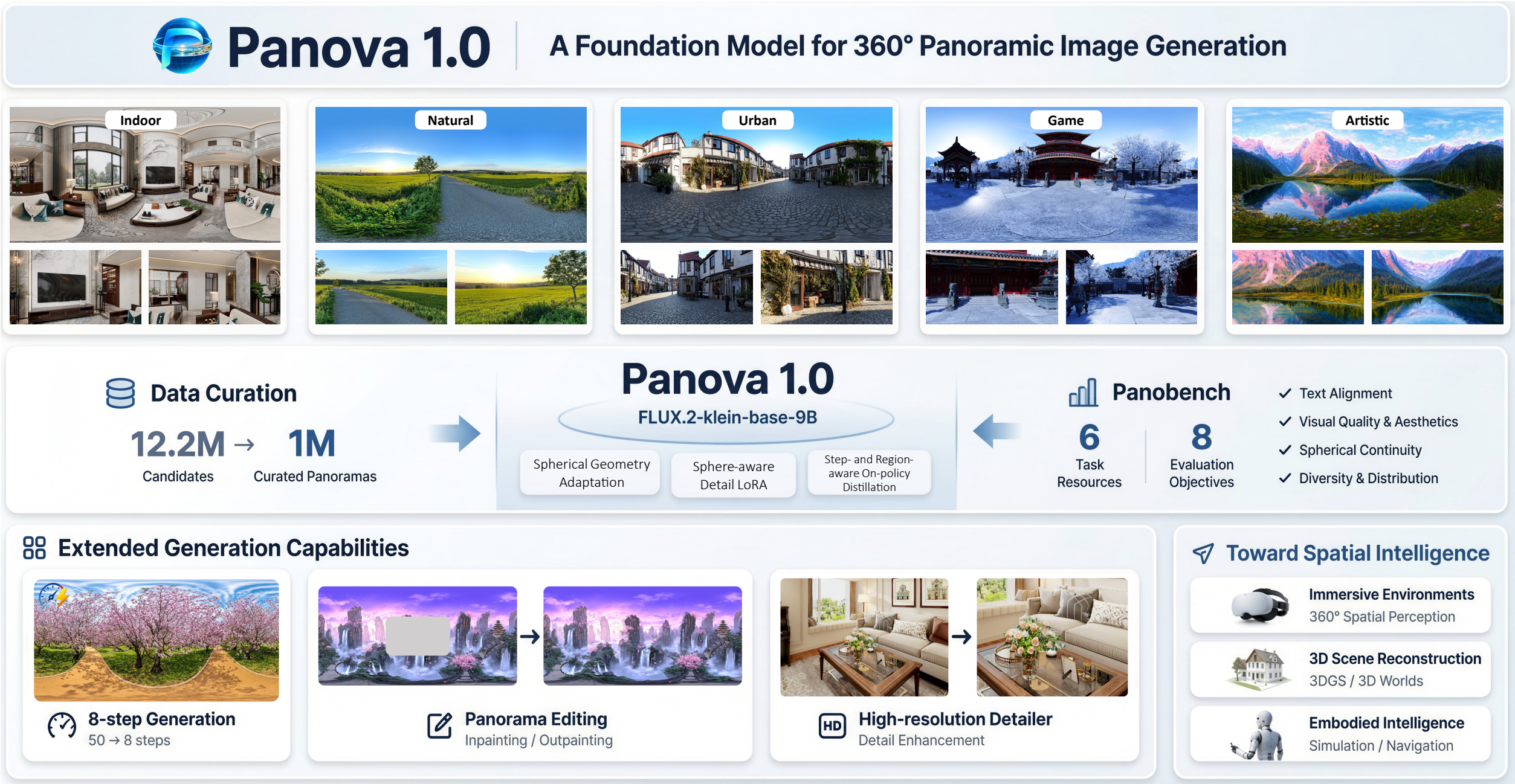}
  \caption{\textbf{Panova 1.0 is a foundation model for 360$^\circ$ panoramic image generation.} Its data pipeline curates one million high-quality, captioned ERP panoramas from 12.2 million candidates. Built on FLUX.2-klein-base-9B, Panova combines ERP-aware geometric adaptation, Sphere-aware Detail LoRA, and step- and region-aware on-policy distillation (SR-OPD), and is evaluated on Panobench. The Panova framework further supports 8-step panoramic generation, panorama inpainting and outpainting, and high-resolution detail enhancement. The figure also sketches potential downstream applications in spatial intelligence.}
  \label{fig:teaser}
\end{figure}

\section{Introduction}

The development of spatial intelligence \citep{xia2024vitcomer,lou2025llavasp,xing2026star} and world models is placing increasing demands on holistic environmental perception, spatial modeling \citep{xing2026adaptsplat,xu2025cruise,jia2026yogo,wang2026artifactworld}, and generation \citep{wang2025sat2realcity,jia2026panoworld,li2026pano2world,shi2026worldr0}, making wide-field visual observations increasingly important. A full-sphere panorama captures the complete $360^\circ$ horizontal and $180^\circ$ vertical field of view from a single viewpoint, providing omnidirectional visual information that supports spatial scene understanding, reconstruction, and generation. Meanwhile, large-scale pretrained image-generation models have demonstrated strong visual synthesis capabilities and offer transferable visual priors for panoramic generation, making the adaptation of pretrained models a promising direction.

Full-sphere panoramas are typically represented as 2D images using the equirectangular projection (ERP). Unlike conventional perspective images, ERP images are subject to distinctive spherical geometric constraints. The left and right image boundaries are adjacent on the sphere and must therefore maintain periodic continuity along the longitude axis. The spherical area covered by each pixel varies with latitude, introducing projection distortions in local shape and scale, particularly near the poles. Generated panoramas must also maintain plausible structures and visual coherence across different viewing directions and perspective viewports. These properties call for dedicated designs for data curation, model adaptation, and evaluation in panoramic image generation.

On the data side, existing panoramic-generation studies have primarily relied on public research datasets curated for specific scenes or tasks \citep{chang2017matterport3d,zhang2024panfusion,feng2026dit360,capuk2025tandit}, while expanding data sources and supervision formats through multi-source integration, generative editing, and synthetic scenes. These efforts have provided an important foundation for panoramic-generation research, but the resulting datasets remain insufficient in scale, scene coverage, and quality consistency for foundation-model training at scale. Industrial-scale training requires not only a larger data volume but also unified quality control, redundancy removal, and scene-distribution management across heterogeneous sources. Meanwhile, ERP panoramas may contain panorama-specific artifacts, including exposed camera tripods or photographers' hands, polar occlusions and artificially introduced blur, stitching-seam anomalies, and watermarks. Such defects are difficult to identify reliably through generic image-quality screening. In addition, image-quality and aesthetic assessment models trained primarily on perspective images may be affected by projection distortion during data curation. Therefore, a key challenge in scaling up panoramic-generation models is to establish ERP-aware artifact screening and quality assessment while preserving both sample quality and scene coverage throughout large-scale data curation.

On the model side, existing work has primarily focused on adapting pretrained image-generation models to panoramic generation, employing strategies such as cross-view generation, circular boundary handling, spherical positional encoding, and multi-view geometric supervision to improve spherical consistency \citep{zhang2024panfusion,ni2025unipano,feng2026dit360,capuk2025tandit}. However, geometric adaptation does not necessarily preserve the local detail-generation capabilities of pretrained models. Balancing spherical structure with local visual fidelity therefore remains an important challenge. Our preliminary experiments show that incorporating predictions from the original FLUX.2 model during the later denoising stages can improve visual quality and aesthetic performance in horizontal viewports. However, the gains depend on the switching point and may exacerbate discontinuities along the longitude seam. This indicates that the original model's visual priors are valuable for transfer, but directly incorporating them makes it difficult to balance visual improvements with spherical geometric consistency. Accordingly, there is a need to further strengthen local-detail modeling in the pretrained generative backbone during panoramic adaptation and to explore knowledge-transfer methods that account for both denoising steps and spatial regions.

On the evaluation side, existing studies have explored panoramic-generation evaluation at different viewing scopes, including the full panorama, seam regions, and perspective viewports \citep{zhang2024panfusion,ni2025unipano,feng2026dit360,capuk2025tandit}, and have progressively incorporated metrics for image quality, visual distribution, and local consistency \citep{liu2024vriqajufe,yang2024aigcoiqa,christensen2024geometry}. However, current evaluation frameworks still lack systematic coverage of the multidimensional capabilities involved in panoramic generation, as well as sufficient validation of evaluation protocols and metric reliability. On the one hand, panoramic generation involves diverse objectives, including text alignment, fine-grained question answering, style adherence, visual quality, aesthetics, seam continuity, and diversity. A single metric or a limited set of evaluation dimensions cannot fully characterize model capabilities. On the other hand, spherical viewing characteristics can introduce biases into existing evaluation protocols. For example, yaw rotation may be mistaken for generation diversity, boundary texture smoothing may conceal local detail loss, and the distributional characteristics of reference samples may affect the ranking of different models. Therefore, panoramic-generation evaluation requires not only a multidimensional capability assessment framework but also controlled experiments to diagnose the validity, stability, and applicability of evaluation protocols and metrics.

To address these challenges, we present Panova 1.0, a domain-specific foundation model for panoramic image generation, together with its supporting technical framework. The framework centers on scalable data curation, ERP-aware model post-training, and multidimensional generation evaluation. Specifically, we develop an ERP-aware data-curation pipeline, establish a panoramic-generation baseline based on a pretrained generative model and introduce two complementary post-training methods, and construct the Panobench benchmark to systematically evaluate panoramic-generation capabilities and diagnose metric reliability. We further explore few-step generation, conditional editing, and high-resolution detail enhancement to extend the model's generation capabilities and application scope. An overview of Panova 1.0 and its main capabilities is presented in Figure~\ref{fig:teaser}.

The main contributions are summarized as follows:

\begin{enumerate}
\item \textbf{Scalable Panoramic Data Curation.} We develop a scalable data-curation pipeline for ERP-based generation, selecting approximately one million captioned training panoramas from 12 million candidates collected from multiple sources. The pipeline combines multi-stage data screening, quality assessment, and scene-balanced sampling, and introduces ERP-specific artifact screening and multi-viewport perspective-based evaluation. This establishes a scalable data foundation for panoramic-generation models, balancing sample quality with scene coverage.
\item \textbf{ERP-aware and Detail-preserving Post-training.} Based on FLUX.2-klein-base-9B, we integrate effective panoramic-adaptation strategies from prior work to establish a strong panoramic-generation baseline with effective geometric adaptation. We then introduce two complementary post-training methods: Sphere-aware Detail LoRA enhances local detail representation, while Step- and Region-aware On-Policy Distillation (SR-OPD) enables the selective transfer of pretrained visual knowledge. Ablation studies validate the effectiveness of both methods, providing a post-training approach for better coordinating pretrained visual priors with spherical geometric constraints.
\item \textbf{Comprehensive and Diagnostic Evaluation of Panoramic Generation.} We construct Panobench, which covers six task resources and eight evaluation objectives. Through multidimensional generation capability assessment and controlled metric-diagnostic experiments, Panobench systematically examines model capabilities and the reliability of evaluation metrics. In our comparisons, Panova 1.0 achieves better overall performance than HunyuanWorld \citep{hunyuan2025world} and DiT360 \citep{feng2026dit360}. Panobench provides a unified evaluation basis for systematic comparison, capability assessment, and metric diagnosis in panoramic-generation research.
\item \textbf{Extending Panoramic Generation Capabilities.} We further extend Panova's generation efficiency, conditional editing, and high-resolution detail enhancement capabilities. These extensions include few-step distillation from 50 to 8 steps, panorama inpainting and outpainting, and single-step detail enhancement using the Detailer. Together, they broaden Panova's generation modes and application capabilities.
\end{enumerate}

\section{Related Work}

\subsection{Panoramic Datasets and Data Curation}

Existing panoramic-generation methods primarily rely on publicly available panoramic datasets, among which Matterport3D \citep{chang2017matterport3d} serves as a major data source for PanFusion \citep{zhang2024panfusion} and DiT360 \citep{feng2026dit360}. TanDiT \citep{capuk2025tandit} further integrates multiple data sources, including Flickr360 \citep{Cao_2023_CVPR} and Poly Haven \citep{polyhaven_hdris}, while some methods also incorporate perspective images to supplement general visual priors. Beyond publicly available datasets, Canvas360 \citep{feng2026canvas360} explores the construction of synthetic training samples through panorama inpainting, outpainting, and style editing. OmniX \citep{huang2025omnix} further expands data-generation approaches by rendering synthetic 3D environments and providing multimodal supervision, including depth, normal maps, and material information.

These studies have expanded panoramic data sources and supervision formats. However, achieving ERP-specific artifact screening, perceptual quality control, redundancy removal, and scene-distribution management simultaneously remains an important challenge in large-scale data curation. Panova addresses this challenge by developing a multi-stage, ERP-aware data-curation pipeline that integrates panorama-specific artifact filtering, multi-viewport quality and aesthetic assessment, visual deduplication, and scene-aware sampling, with the goal of constructing a large-scale, high-quality panoramic training dataset with diverse scene coverage.

\subsection{Panoramic Image Generation}

Recent studies have explored the application of diffusion models to panoramic image generation. Early approaches, including MVDiffusion \citep{tang2023mvdiffusion}, PanoDiff \citep{wang2023panodiff}, and DiffPano \citep{ye2024diffpano}, investigate diffusion-based panoramic image synthesis. Subsequent methods leverage pretrained text-to-image (T2I) models and introduce geometric constraints to improve spherical consistency. PanFusion \citep{zhang2024panfusion} adopts collaborative generation between perspective and panoramic images, while CubeDiff \citep{kalischek2025cubediff} explores cubemap-based generation. TanDiT \citep{capuk2025tandit} further introduces a unified Diffusion Transformer for spherical image generation. Beyond generation architectures, DiT360 \citep{feng2026dit360} incorporates mixed training with perspective and panoramic images, circular padding, and multi-view geometric supervision. 360Anything \citep{wu2026360anything} and SpheRoPE \citep{hirschorn2026spherope} respectively explore circular latent encoding and decoding and spherical positional encoding, while UniPano \citep{ni2025unipano} investigates adaptation strategies for attention projection parameters in pretrained diffusion models.

Despite the progress made in spherical modeling and pretrained-model adaptation, preserving local visual details while maintaining spherical consistency remains challenging. To address this issue, Panova establishes a panoramic-generation baseline with strong geometric adaptation and introduces two complementary post-training methods: Sphere-aware Detail LoRA and SR-OPD, targeting sphere-aware local detail modeling and the selective transfer of pretrained visual knowledge, respectively.

\subsection{Panoramic Generation Evaluation and Benchmarks}

General-purpose image-generation benchmarks, such as HEIM \citep{lee2023heim}, HRS-Bench \citep{bakr2023hrsbench}, T2I-CompBench \citep{huang2023t2icompbench}, and GenEval \citep{ghosh2023geneval}, evaluate image-generation capabilities across multiple dimensions, including semantic alignment, compositional accuracy, and object-level consistency. In panoramic generation, PanFusion \citep{zhang2024panfusion}, UniPano \citep{ni2025unipano}, DiT360 \citep{feng2026dit360}, and TanDiT \citep{capuk2025tandit} investigate generation evaluation from different observation scopes, including the full panorama, seam regions, and perspective viewports. TanDiT additionally reports IS and FID metrics on tangent-plane views. Furthermore, VRIQA-JUFE \citep{liu2024vriqajufe} and AIGCOIQA2024 \citep{yang2024aigcoiqa} provide a basis for subjective assessment of perceptual image quality and viewing experience in panoramic images, while ODI-Bench \citep{yang2026odibench} and PanoSpace-Bench \citep{wang2026panoworld} further explore panoramic semantic understanding and spherical reasoning.

However, comprehensive and reliable panoramic-generation evaluation cannot be achieved simply by combining existing metrics, as the observation scope, feature representations, and aggregation strategies can all affect evaluation results. To address this issue, Panobench establishes a multidimensional evaluation framework covering six task resources and eight evaluation objectives. By combining controlled metric-diagnostic experiments with human-based reference assessments, it systematically evaluates panoramic-generation capabilities as well as the reliability of evaluation protocols and metrics.

\section{Scalable Panoramic Data Curation}
\label{sec:data}

\subsection{Overview of the Data Curation Pipeline}

Leveraging large-scale in-house panoramic data resources and data accumulated from real-world business operations, Panova 1.0 constructs a training dataset of one million captioned panoramas from an initial pool of 12,201,444 candidate images.

Large-scale panoramic data curation faces three major challenges. First, panorama-specific artifacts, such as exposed camera tripods, polar occlusions, and stitching anomalies, exhibit distinct spatial distributions and therefore require screening across different viewing regions. Second, ERP projection distortions can compromise the reliability of generic image-quality and aesthetic assessment models. Third, quality distributions and sample volumes vary across scene categories, and directly ranking all samples globally may compromise scene coverage in the resulting training dataset.

\begin{figure}[t]
\centering
\includegraphics[width=\textwidth]{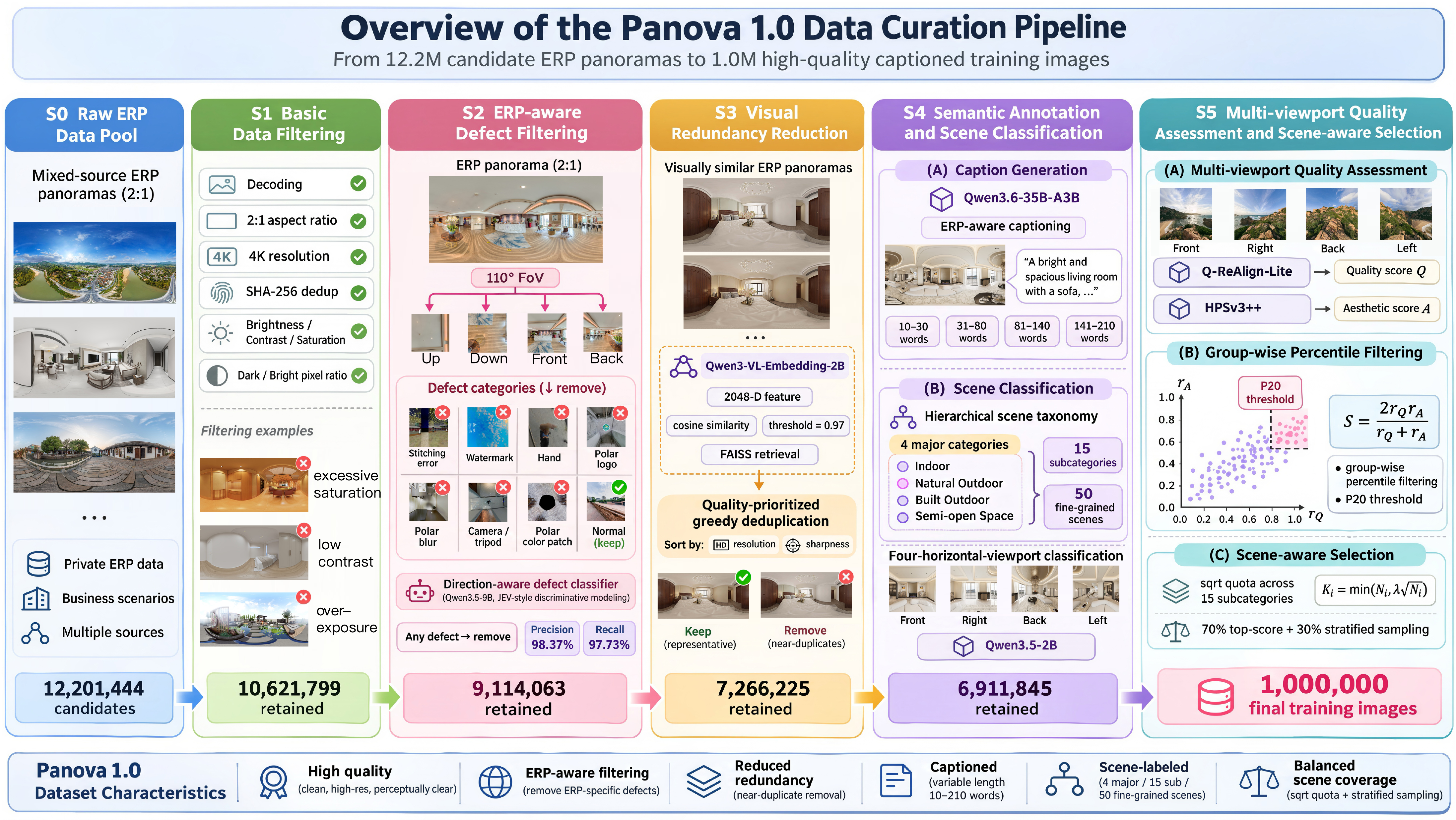}
\caption{\textbf{Overview of the Panova 1.0 data curation pipeline.}}
\label{fig:pipeline}
\end{figure}

To address these challenges, we develop a five-stage data curation pipeline: basic quality filtering (S1), ERP-aware artifact filtering (S2), visual redundancy reduction (S3), semantic annotation and scene classification (S4), and multi-viewport quality assessment and scene-aware selection (S5). This pipeline balances visual quality, content diversity, and scene coverage under a fixed training budget. The overall data curation pipeline is illustrated in Figure~\ref{fig:pipeline}.

\subsection{Basic Data Filtering}

Panoramic data collected from multiple sources vary in file validity, image specifications, and basic visual quality. We therefore begin with low-cost basic filtering to ensure that candidate samples meet the minimum requirements for training while reducing the computational overhead of subsequent processing stages.

We retain panoramas that can be successfully decoded, have an aspect ratio of 2:1, and have a longer side of at least 4K. File-level exact deduplication is performed using SHA-256 hashing. We then downsample the images to a longer-side resolution of 512 pixels and extract low-level visual statistics, including brightness, contrast, saturation, and the proportions of extremely dark and bright pixels. Filtering thresholds are determined through quantile-based sampling and manual inspection, allowing us to remove severely underexposed, overexposed, and low-dynamic-range samples, as well as other extremely low-quality images.

\subsection{ERP-aware Artifact Filtering}

Panorama-specific artifacts associated with image acquisition, stitching, and spherical projection exhibit distinct spatial distributions and are difficult to identify reliably through generic image-quality screening. To address this issue, we design an ERP-aware artifact-filtering method that combines perspective viewport projection with a dedicated vision-language classifier.

According to the spatial distributions of different artifacts, we project each ERP panorama into four perspective viewports: top, bottom, front, and rear. The bottom viewport is primarily used to identify acquisition-related artifacts, such as exposed camera tripods and photographers' hands. The top viewport is used to detect polar blur and artificial occlusions. The rear viewport spans the left and right boundaries of the ERP image to identify longitude-seam anomalies, while the front viewport provides complementary coverage for other visual defects. We expand the field of view from the standard $90^\circ$ of a cubemap face to $110^\circ$, bringing potential cubemap-face stitching boundaries into the viewport and leveraging visual context on both sides of the seams to improve artifact recognition.

Based on typical artifacts observed in real-world panoramas, we define eight categories: normal, stitching anomalies, watermarks, visible hands, logos in polar regions, localized blur in polar regions, visible cameras or tripods, and solid-color masking in polar regions. We construct a manually annotated dataset containing 9,844 training viewports and 1,019 evaluation viewports.

To meet the efficiency requirements of screening tens of millions of images, we adopt the discriminative modeling paradigm of JEV \citep{almeida2026systemonejev} and build a direction-aware artifact classifier based on Qwen3.5-9B. The model takes a perspective viewport and its corresponding directional identifier as input, and directly predicts class probabilities from joint vision-language representations, avoiding the additional overhead of autoregressive text generation. During training, LoRA \citep{hu2022lora} is used to adapt the visual encoder, while the visual alignment layer and the language model backbone are also updated. The model is optimized using cross-entropy loss. The training and evaluation sets are separated at the panorama-ID level to prevent data leakage across different viewports of the same panorama.

By treating all seven artifact categories as positive classes, the classifier achieves a viewport-level artifact detection precision of 98.37\% and recall of 97.73\%, respectively. During large-scale filtering, a panorama is discarded if any of its viewports is classified as an artifact category.

\subsection{Visual Redundancy Reduction}

File-level deduplication cannot identify visually near-duplicate samples caused by image re-encoding, slight changes in camera position, or local content modifications. To reduce visual redundancy under a fixed training budget, we further perform quality-prioritized deduplication in the visual feature space.

We employ the pretrained Qwen3-VL-Embedding-2B model \citep{qwen2026embedding} to extract 2,048-dimensional global visual embeddings from ERP images resized to 1920 $\times$ 960, followed by L2 normalization. By sampling and manually inspecting image pairs across different cosine-similarity ranges, we determine 0.97 as the threshold for identifying near-duplicate candidate pairs. We then combine FAISS-based approximate nearest-neighbor retrieval with similarity verification to identify near-duplicate candidates across the entire dataset.

Since visual similarity is not transitive, we adopt a quality-prioritized greedy deduplication strategy. Samples are prioritized sequentially by resolution and sharpness. A sample is removed only when its direct similarity to an already retained sample reaches the predefined threshold. This strategy prioritizes high-quality samples while reducing the loss of valid visual content caused by overly aggressive deduplication.

\subsection{Semantic Annotation and Scene Classification}

To construct image-text paired supervision for text-conditioned generation and support subsequent scene-distribution management, we perform caption generation and hierarchical scene classification on the candidate panoramas.

\textbf{Caption Generation.} We employ Qwen3.6-35B-A3B to perform semantic understanding of the complete ERP images resized to 2048 $\times$ 1024, generating English captions that describe scene categories, spatial layouts, objects and their relative relationships, materials, colors, and lighting conditions. To account for the spherical viewing characteristics of ERP images, we design dedicated prompting constraints to avoid redundant descriptions of the same object across longitude boundaries, describe spatial relationships based on visible content, and prevent artificial occlusions in polar regions from being misinterpreted as natural scene content. In addition, we adopt a four-level caption-length control strategy, with target lengths of 10--30, 31--80, 81--140, and 141--210 English words, covering different levels of semantic detail from brief scene summaries to fine-grained visual descriptions.

\textbf{Hierarchical Scene Classification.} To establish a unified scene taxonomy for panoramic data, we construct a three-level scene classification system consisting of four top-level categories (indoor, natural outdoor, man-made outdoor, and semi-open spaces), 15 second-level categories, and 50 fine-grained scene categories. Considering ERP projection distortions and the limited information available from a single viewing direction, we primarily adopt a multi-viewport classification approach. Each panorama is projected into four horizontal perspective viewports facing the front, right, rear, and left directions, each with a $110^\circ$ field of view, and resized to 256 $\times$ 256 pixels. Qwen3.5-2B jointly analyzes the information from these viewing directions to determine the primary scene category of each panorama.

\subsection{Multi-viewport Quality Assessment and Scene-aware Selection}

Under a fixed training budget, data selection must account not only for perceptual quality and aesthetic appeal but also prevent frequently occurring scenes from occupying a disproportionate share of the training samples. To this end, we combine multi-viewport perceptual assessment with hierarchical scene classification to perform scene-aware sample selection.

\textbf{Multi-viewport Quality and Aesthetic Assessment.} Since generic image-quality and aesthetic assessment models are primarily designed for perspective images, directly evaluating ERP panoramas may introduce biases due to projection distortions. We therefore project each panorama into four horizontal perspective viewports facing the front, right, rear, and left directions. Q-ReAlign-Lite \citep{qfuture2026qrealign} and HPSv3++ \citep{liu2026hpsv3pp} are applied to assess visual quality and aesthetics, respectively. The panorama-level horizontal-view quality score Q and aesthetic score A are obtained by averaging the four viewport scores with equal weights. This assessment complements the panorama-specific artifact filtering performed in S2.

\textbf{Scene-aware Quality Filtering.} Score distributions vary across data sources and scene categories. Direct global ranking may therefore lead to excessive filtering of certain scenes. To mitigate this issue, we group samples by data source and fine-grained scene category, and convert their quality and aesthetic scores into within-group percentile ranks, denoted by r\_Q and r\_A. Candidate samples with percentile ranks below the 20th percentile in either assessment dimension are discarded. For the remaining candidates, we calculate a composite score using the harmonic mean:

\begin{equation*}
S=\frac{2r_Qr_A}{r_Q+r_A}.
\end{equation*}

By combining within-group relative quality comparisons with constraints on both assessment dimensions, this strategy prioritizes samples with balanced perceptual quality and aesthetic performance.

\textbf{Hierarchical Scene Quotas and Sample Selection.} To mitigate the overrepresentation of frequently occurring scenes in the original data distribution, we adopt a sample-count-based square-root quota allocation strategy. This approach allows high-frequency scenes to retain relatively larger quotas while increasing the retention proportion of samples from less frequent scenes. Let N\_i denote the number of available samples in the i-th second-level scene category. Its target quota K\_i is defined as:

\begin{equation*}
K_i=\min(N_i,\lambda\sqrt{N_i}),
\qquad
\sum_{i=1}^{15}K_i=1{,}000{,}000,
\end{equation*}

where $\lambda$ is the quota scaling factor determined by the total training budget constraint. Based on these second-level quotas, the available quotas are further distributed among fine-grained scene categories in proportion to their respective sample counts within each second-level category.

To avoid restricting visual content diversity by retaining only the highest-scoring samples, approximately 70\% of each group's quota is allocated to samples with the highest composite scores. The remaining approximately 30\% is used for quality-weighted stratified sampling from the remaining eligible samples.

The resulting dataset contains approximately one million panoramic images, balancing perceptual quality, aesthetic performance, and scene coverage.

\subsection{Dataset Statistics and Analysis}

\textbf{Comparison with Existing Panoramic Datasets.} As shown in Table~\ref{tab:datasets}, Panova 1.0 scales the core ERP panorama training data to the million level, covering diverse scenes across indoor, outdoor, and semi-open environments. All samples are either captured from real-world scenes or generated through scene rendering, rather than being derived from inpainting, outpainting, or editing operations. All panoramas have a resolution of at least 4K. The combined advantages in dataset scale, scene coverage, and image resolution provide a solid data foundation for learning rich scene priors and high-resolution panoramic generation.

\begin{table}[H]
\centering
\small
\caption{\textbf{Comparison with existing panoramic training datasets.}}
\label{tab:datasets}
\resizebox{\textwidth}{!}{%
\begin{tabular}{lcccc}
\toprule
Method & \# Panoramas & Scene Coverage & Data Type & Data Resolution \\
\midrule
PanFusion \citep{zhang2024panfusion} & 9,820 & Indoor & Real & 2K \\
LayerPano3D \citep{yang2025layerpano3d} & 9,423 & Indoor \& Outdoor & Real + AI-generated & \textit{N/R} \\
CubeDiff \citep{kalischek2025cubediff} & $\sim$48,000 & Indoor \& Outdoor & Real + Rendered & \textit{N/R} \\
UniPano \citep{ni2025unipano} & 9,820 & Indoor & Real & 2K \\
Omni$^{2}$ \citep{yang2025omni2} & 20,000 & Indoor \& Outdoor & Real + Rendered & \textit{N/R} \\
TanDiT \citep{capuk2025tandit} & 12,450 & Indoor \& Outdoor & Real & 2K--4K \\
HunyuanWorld 1.0 \citep{hunyuan2025world} & \textit{N/R} & \textit{N/R} & Real + Rendered & \textit{N/R} \\
DiT360 \citep{feng2026dit360} & 10,000 & Indoor & Real & 2K \\
360Anything \citep{wu2026360anything} & \textit{N/R} & Indoor \& Outdoor & Real + Rendered & \textit{N/R} \\
OmniX \citep{huang2025omnix} & \textit{N/R} & Indoor \& Outdoor & Real + Rendered & \textit{N/R} \\
Canvas360 \citep{feng2026canvas360} & 100,000 & Indoor \& Outdoor & Real + AI-generated & \textit{N/R} \\
Zero to Four Views \citep{hong2026zerotofour} & 97,190 & Indoor \& Outdoor & Real + Rendered & Predominantly 1K \\
Panova 1.0 (Ours) & 1,000,000 & Indoor, Outdoor \& Semi-open & Real + Rendered & $\geq$4K (Predominantly 8K) \\
\bottomrule
\end{tabular}}
\vspace{0.45em}
\begin{minipage}{\textwidth}
\footnotesize
Note: Panorama counts are based on core ERP panoramas, excluding validation and test splits, auxiliary perspective images, duplicate entries associated with multiple captions, and samples derived from inpainting, outpainting, or editing. \textit{N/R} indicates that the information is not reported in the official paper, supplementary material, project page, or official repository.
\end{minipage}
\end{table}

\begin{figure}[t]
\centering
\includegraphics[width=\textwidth]{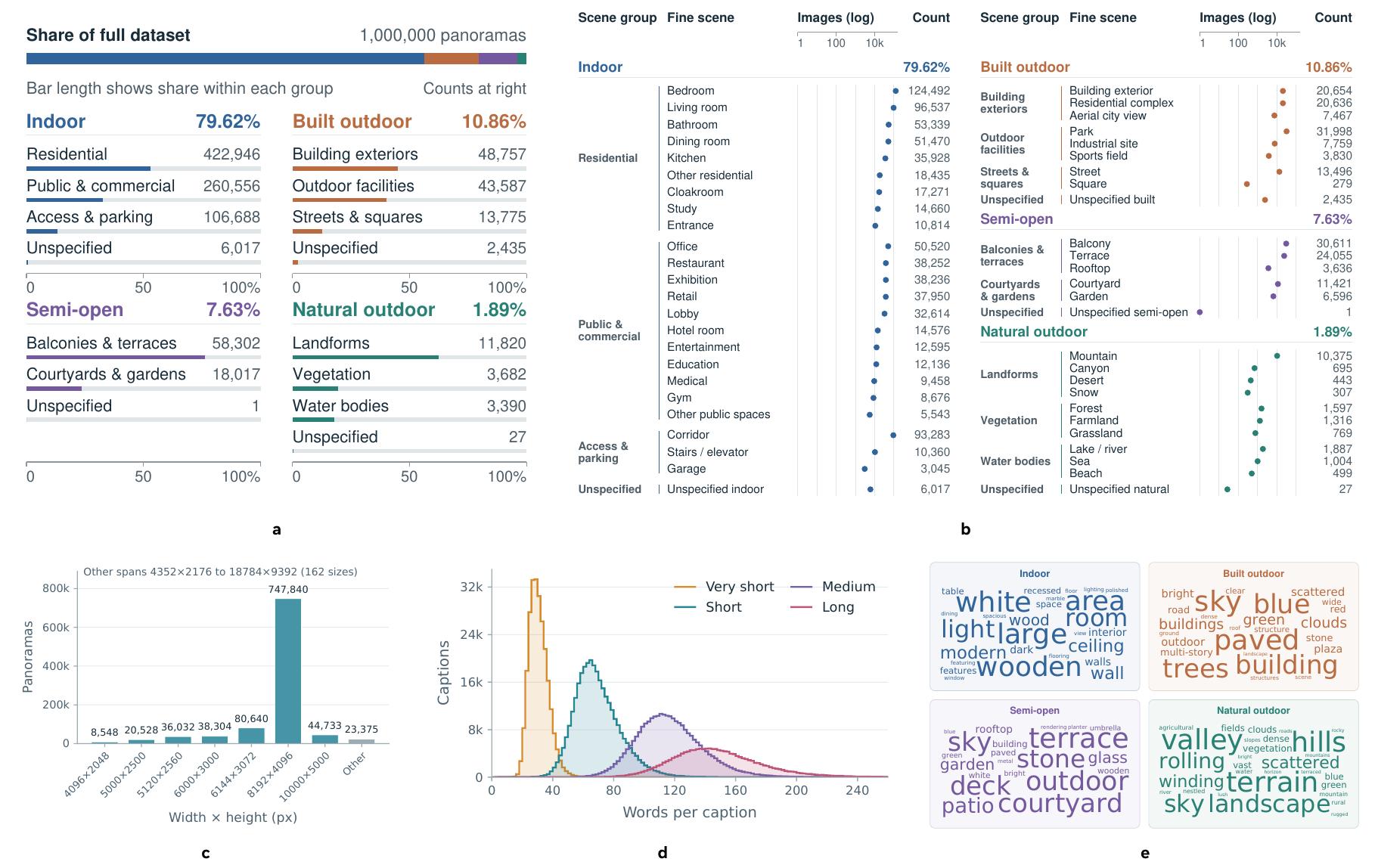}
\caption{\textbf{Dataset statistics and semantic characteristics of Panova 1.0: (a--b) scene distribution, (c) resolution distribution, (d) caption-length distribution, and (e) scene-wise TF-IDF word clouds.}}
\label{fig:stats}
\end{figure}

\textbf{Dataset Distribution and Semantic Characteristics.} As shown in Figure~\ref{fig:stats}, the Panova 1.0 training dataset covers four major categories---indoor, man-made outdoor, semi-open spaces, and natural outdoor---as well as 50 fine-grained scene categories. This extensive scene coverage provides a diverse data foundation for learning different spatial layouts and environmental characteristics (a--b). All panoramas have an original resolution of at least 4K, with a substantial proportion reaching 8K or higher, providing high-quality spatial supervision for high-resolution panoramic generation and local visual detail learning (c). The captions exhibit a broad length distribution, covering different levels of semantic detail from concise scene summaries to fine-grained visual descriptions (d). Scene-wise TF-IDF word clouds further reveal semantic differences in spatial structures, object compositions, and environmental characteristics across different scene categories (e). Such rich textual supervision helps the model learn image-text correspondences at different levels of granularity, supporting diverse text-conditioned generation.

\section{ERP-aware and Detail-preserving Post-training}
\label{sec:posttrain}

\begin{figure}[t]
\centering
\includegraphics[width=\textwidth]{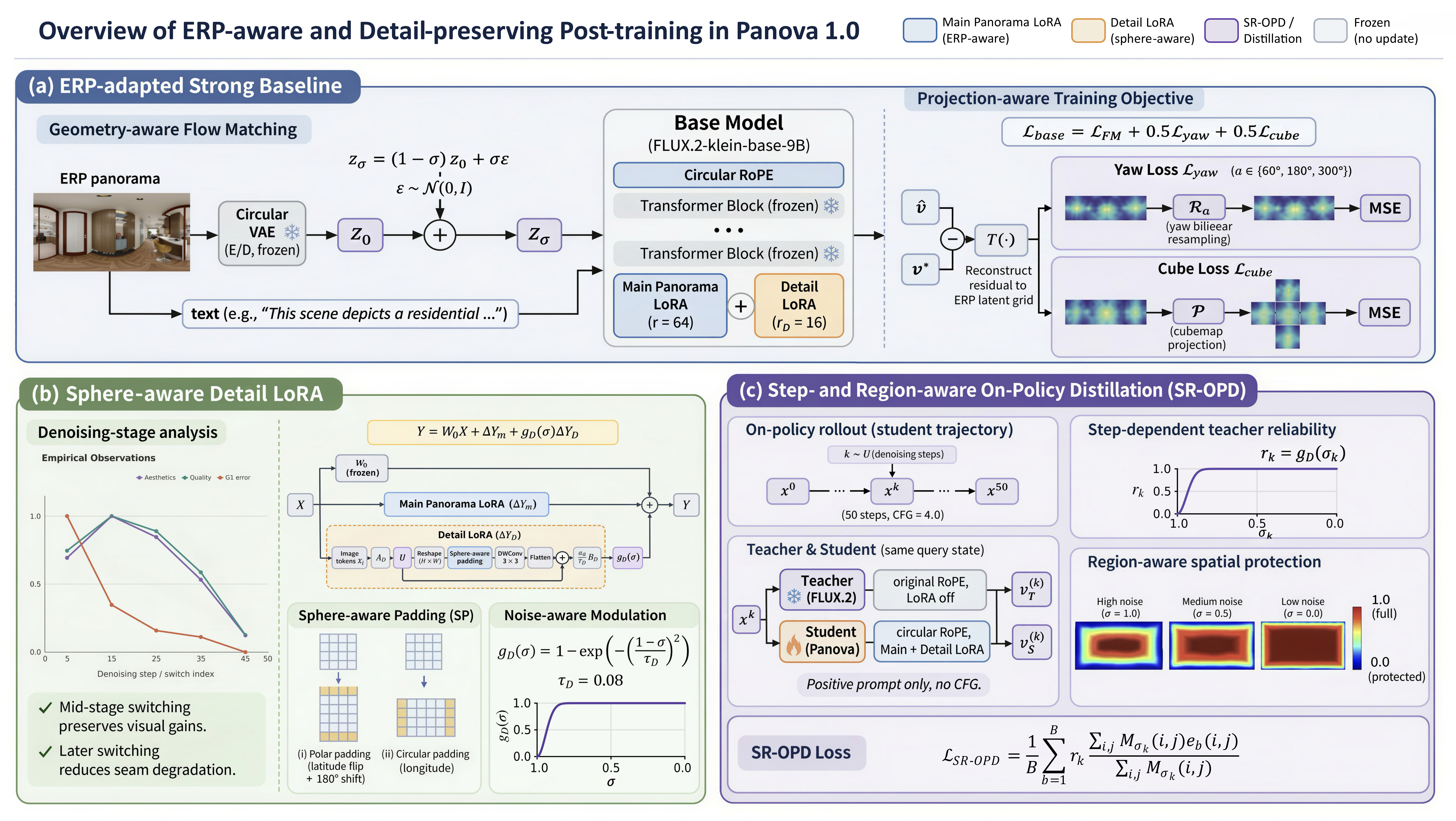}
\caption{\textbf{Overview of the proposed post-training framework: (a) ERP-adapted strong baseline with circular positional encoding, circular VAE, and projection-aware supervision; (b) Sphere-aware Detail LoRA with spherical local feature modeling and noise-aware modulation; (c) SR-OPD with step-dependent teacher reliability and region-aware spatial protection.}}
\label{fig:posttrain}
\end{figure}

Building upon the large-scale panoramic training dataset constructed in \Cref{sec:data}, this section investigates how to balance spherical geometric consistency with the visual generation capabilities of pretrained models during panoramic adaptation. We first integrate existing panoramic-adaptation strategies to establish a strong baseline, and conduct controlled experiments across denoising stages to analyze the relationship between spherical consistency and local visual fidelity. Based on these findings, we propose two complementary post-training methods: Sphere-aware Detail LoRA, which enhances sphere-aware local detail modeling, and Step- and Region-aware On-Policy Distillation (SR-OPD), which enables the selective transfer of pretrained visual knowledge. An overview of the proposed post-training framework is shown in Figure~\ref{fig:posttrain}.

\subsection{ERP-adapted Strong Baseline}
\label{sec:baseline}

Pretrained image-generation models are primarily designed for conventional images and do not explicitly account for the longitude periodicity or latitude-dependent projection distortions of ERP images. To address this limitation, we integrate effective strategies from existing studies and introduce ERP projection-aware constraints at both the model-architecture and training-supervision levels, establishing a strong baseline for panoramic generation.

\subsubsection{Pretrained Backbone and Parameter-efficient Adaptation}

We adopt FLUX.2-klein-base-9B \citep{blackforest2026flux2klein} as the pretrained generative backbone, retaining its Transformer architecture and linear Flow Matching formulation \citep{lipman2023flowmatching}. To fully leverage pretrained visual priors while controlling the cost of parameter updates, we employ Low-Rank Adaptation (LoRA) \citep{hu2022lora} for parameter-efficient adaptation.

Specifically, we adapt the image-attention query (Q), key (K), value (V), and output projections in the Double-stream Transformer blocks, as well as the fused QKV--MLP input projection and output projection in the Single-stream Transformer blocks. During training, the pretrained Transformer weights, VAE, and text encoder remain frozen, and only the LoRA parameters are optimized. The LoRA rank and scaling factor are both set to $r=\alpha=64$, with a dropout rate of 0.05.

\subsubsection{Periodicity-aware Structural Adaptation}

The left and right boundaries of an ERP image are adjacent on the sphere, whereas conventional positional encoding does not explicitly account for this periodic relationship. In addition, standard VAE encoding and decoding lack neighborhood information across the horizontal boundaries. We therefore introduce circular continuity constraints into both Transformer positional encoding and VAE encoding and decoding.

\textbf{Circular RoPE.} To adapt positional encoding to the longitude periodicity of ERP images, we draw on PanoWorld \citep{jia2026panoworld} and SHERPA \citep{kang2026sherpa} by adjusting the rotational frequencies along the longitude direction, such that the phase of selected rotational components changes by an integer multiple of $2\pi$ across one token-grid width. Let $W$ denote the width of the packed image-token grid and $\omega_j$ the original rotational frequency. The adjusted frequency is defined as:

\begin{equation}
m_j=\max\left(1,\operatorname{round}\left(\frac{\omega_j W}{2\pi}\right)\right),
\qquad
\widetilde{\omega}_j=\frac{2\pi m_j}{W}
\tag{1}
\end{equation}

Here, $m_j$ is the positive integer closest to the original number of rotational periods. This adjustment ensures that $\widetilde{\omega}_j W=2\pi m_j$, thereby achieving phase closure along the longitude direction. To balance longitude periodicity with the positional-encoding priors of the pretrained model, following the SHERPA configuration \citep{kang2026sherpa}, we modify only the first eight high-frequency rotational pairs among the 16 rotational pairs along the longitude direction, leaving the remaining rotational components and other positional axes unchanged.

\textbf{Circular Latent Encoding and Decoding.} To prevent seam artifacts caused by the lack of cross-boundary neighborhood information during VAE encoding and decoding, we draw on 360Anything \citep{wu2026360anything} and introduce horizontal circular padding into the encoding and decoding processes. During training, content from the opposite side of the ERP image is appended to both horizontal boundaries, with a width equal to one-eighth of the original image width. After VAE encoding, the corresponding latent regions are cropped. During inference, circular padding is applied in the latent space, and the corresponding pixel regions are cropped after VAE decoding. This approach provides cross-boundary neighborhood context along the longitude direction while preserving the original input and output dimensions.

\subsubsection{Projection-aware Training Objective}
\label{sec:projobj}

The structural circular adaptation primarily addresses the longitude periodicity of ERP images, but does not explicitly account for prediction errors under different spherical representations or latitude-dependent projection distortions. Therefore, while retaining the original Flow Matching objective, we further draw on the Yaw Loss and Cube Loss introduced in DiT360 \citep{feng2026dit360}, incorporating consistency supervision under yaw transformations and cubemap projections into the latent-space velocity prediction process of FLUX.2.

\textbf{Flow Matching Loss.} Given a panorama, we obtain its clean latent representation $\mathbf{z}_0$ through circular VAE encoding, $2\times2$ patch packing, and channel-wise normalization using the Batch Normalization (BN) running statistics of the pretrained VAE. Given Gaussian noise $\boldsymbol{\epsilon}\sim\mathcal{N}(\mathbf{0},\mathbf{I})$ and a noise level $\sigma\in[0,1]$, the linear noising path and target velocity field are defined as:

\begin{equation}
\begin{aligned}
\mathbf{z}_{\sigma}
&=(1-\sigma)\mathbf{z}_0+\sigma\boldsymbol{\epsilon},\\
\mathbf{v}^{*}
&=\boldsymbol{\epsilon}-\mathbf{z}_0.
\end{aligned}
\tag{2}
\end{equation}

Let $\widehat{\mathbf{v}}$ denote the velocity field predicted by the model given the noisy state, noise level, and text condition. The Flow Matching loss is defined as:

\begin{equation}
\mathcal{L}_{\mathrm{FM}}=
\mathbb{E}\left[
\frac{1}{|\Omega_{\mathrm{FM}}|}
\left\|\widehat{\mathbf{v}}-\mathbf{v}^{*}\right\|_2^2
\right]
\tag{3}
\end{equation}

Here, $\Omega_{\mathrm{FM}}$ indexes all elements of the velocity field for a single sample. Throughout this section, $\|\cdot\|_2^2$ denotes the sum of squares over all elements of its argument.

\textbf{Projection-aware Supervision.} To measure velocity prediction errors under projection transformations in the original VAE latent grid, we reuse the velocity prediction from the same Transformer forward pass and define a velocity-field reconstruction operator:

\begin{equation}
\mathcal{T}(\mathbf{v})=
\operatorname{Unpatch}_{2\times2}
\left(\mathbf{s}_{\mathrm{BN}}\odot\mathbf{v}\right)
\tag{4}
\end{equation}

Here, $\mathbf{s}_{\mathrm{BN}}$ denotes the standard deviation used for channel-wise normalization, and $\odot$ denotes channel-wise multiplication. Since the velocity field describes the rate of change of latent variables, the reconstruction only requires restoring the channel scale, without restoring the mean term used in normalization.

Based on this operator, the Yaw Loss reconstructs the velocity prediction residual from the same forward pass into the ERP latent grid and applies bilinear resampling with a randomly sampled yaw angle, measuring the mean squared error of the resampled residual. The Cube Loss projects the same residual onto six cubemap faces and computes the mean squared error in the perspective representation space. The two losses are defined as:

\begin{equation}
\begin{aligned}
\mathcal{L}_{\mathrm{yaw}}
&=
\mathbb{E}\left[
\frac{1}{|\Omega_{\mathrm{yaw}}|}
\left\|
\mathcal{R}_{a}
\left(
\mathcal{T}(\widehat{\mathbf{v}}-\mathbf{v}^{*})
\right)
\right\|_2^2
\right],\\
\mathcal{L}_{\mathrm{cube}}
&=
\mathbb{E}\left[
\frac{1}{|\Omega_{\mathrm{cube}}|}
\left\|
\mathcal{P}
\left(
\mathcal{T}(\widehat{\mathbf{v}}-\mathbf{v}^{*})
\right)
\right\|_2^2
\right].
\end{aligned}
\tag{5}
\end{equation}

Here, $\mathcal{R}_{a}$ denotes the ERP bilinear resampling operator with a yaw angle of $a$. During training, the yaw angle is uniformly sampled from $\{60^\circ,180^\circ,300^\circ\}$. $\mathcal{P}$ denotes the joint bilinear projection operator from the ERP latent space to the six cubemap faces. $\Omega_{\mathrm{yaw}}$ and $\Omega_{\mathrm{cube}}$ denote all elements in the yaw-resampled output and the jointly projected six-face output, respectively.

\textbf{Overall Training Objective.} The overall training objective of the ERP-adapted baseline is:

\begin{equation}
\mathcal{L}_{\mathrm{base}}=
\mathcal{L}_{\mathrm{FM}}
+\lambda_{\mathrm{yaw}}\mathcal{L}_{\mathrm{yaw}}
+\lambda_{\mathrm{cube}}\mathcal{L}_{\mathrm{cube}}
\tag{6}
\end{equation}

Both $\lambda_{\mathrm{yaw}}$ and $\lambda_{\mathrm{cube}}$ are set to 0.5.

\subsection{Empirical Motivation: Balancing Spherical Consistency and Visual Fidelity}
\label{sec:motivation}

\subsubsection{Limitations of the ERP-adapted Baseline}

The above strategies introduce ERP projection-aware constraints at both the model-architecture and training-supervision levels, establishing a strong panoramic-generation baseline. However, ERP adaptation does not necessarily preserve the original visual generation capabilities of the pretrained model. We observe that some baseline outputs still have room for improvement in local object structures, texture details, and overall visual appearance.

Given the rich visual priors of the original pretrained model, we further investigate two questions: Can the visual priors of the original model improve the visual quality of panoramic generation, and in which aspects are these improvements manifested? How can these visual priors be effectively leveraged while maintaining the existing spherical geometric consistency?

\subsubsection{Recovering Pretrained Visual Priors: A Denoising-step Analysis}

To investigate the role of pretrained visual priors in panoramic generation, we design a model-switching experiment across different denoising stages. With the text condition, initial noise, and total number of denoising steps kept identical, we first use the ERP-adapted baseline for the first $K$ denoising steps, and then switch to the original FLUX.2-klein-base-9B for the remaining denoising process. The total number of denoising steps is 50, with switching positions set to steps 5, 15, 25, 35, and 45. The results obtained by using the ERP-adapted baseline throughout the entire denoising process serve as the reference.

The experiments are conducted at 1K resolution (1024 $\times$ 512), using 100 text prompts covering both style-generation and quality-and-aesthetics evaluation sets. Q-ReAlign-Lite and HPSv3++ are applied to horizontal perspective viewports to evaluate visual quality and aesthetic performance, respectively, while G1, the Cyclic-DS seam metric defined in \Cref{sec:metrics}, is used to evaluate longitude-seam continuity. The experiments reveal three key findings.

\textbf{Transferability of Pretrained Visual Priors and Its Dependence on Denoising Steps.} As shown in Table~\ref{tab:switch}, all tested switching strategies improve the average quality and aesthetic scores. Switching at step 15 achieves the highest quality score (0.7629), while switching at step 15 also achieves the highest aesthetic score (12.328). In contrast, switching either too early or too late yields relatively limited visual improvements. These results indicate that the original pretrained model retains valuable visual priors that can be further exploited, and that the benefits of transferring these priors depend on the denoising stage.

\begin{table}[t]
\centering
\small
\caption{\textbf{Denoising-step switching results.}}
\label{tab:switch}
\begin{tabular}{lcccc}
\toprule
Setting & ERP-adapted Baseline / Original FLUX.2 Steps & Quality $\uparrow$ & Aesthetics $\uparrow$ & G1 $\downarrow$ \\
\midrule
Baseline & 50 / 0 & 0.7295 & 10.985 & 0.9498 \\
Switch 5 & 5 / 45 & 0.7544 & 11.916 & 1.3763 \\
Switch 15 & 15 / 35 & 0.7629 & 12.328 & 1.0922 \\
Switch 25 & 25 / 25 & 0.7592 & 12.121 & 1.0100 \\
Switch 35 & 35 / 15 & 0.7491 & 11.700 & 0.9894 \\
Switch 45 & 45 / 5 & 0.7337 & 11.151 & 0.9410 \\
\bottomrule
\end{tabular}
\end{table}

\textbf{Analysis of Local Visual Attributes.} To further investigate changes in local image characteristics accompanying the visual improvements, we measure local contrast, mid-frequency RMS, high-frequency RMS, and Laplacian variance on the same horizontal perspective viewports. The results are summarized in Table~\ref{tab:localattr}. Compared with the ERP-adapted baseline, all tested switching strategies yield positive changes in both high-frequency RMS and Laplacian variance (Table~\ref{tab:localattr}). Although the magnitude of improvements in local attributes does not fully align with the overall gains in visual quality and aesthetics, the consistent enhancement of high-frequency responses and local sharpness suggests that local detail representation is a promising direction for further improving the ERP-adapted baseline.

\begin{table}[t]
\centering
\small
\caption{\textbf{Baseline Values and Changes in Local Visual Attributes under Different Switching Strategies.}}
\label{tab:localattr}
\resizebox{\textwidth}{!}{%
\begin{tabular}{lcccccc}
\toprule
Metric & Baseline & Switch 5 & Switch 15 & Switch 25 & Switch 35 & Switch 45 \\
\midrule
Local Contrast & 0.05843 & +0.00147 & +0.00002 & +0.00108 & +0.00160 & +0.00087 \\
Mid-frequency RMS & 0.07356 & +0.00079 & +0.00028 & +0.00114 & +0.00163 & +0.00099 \\
High-frequency RMS & 0.03428 & +0.00167 & +0.00072 & +0.00114 & +0.00112 & +0.00039 \\
Laplacian Variance & 0.10878 & +0.01663 & +0.00868 & +0.00994 & +0.00790 & +0.00244 \\
\bottomrule
\end{tabular}
}
\end{table}

\begin{figure}[t]
\centering
\includegraphics[width=\textwidth]{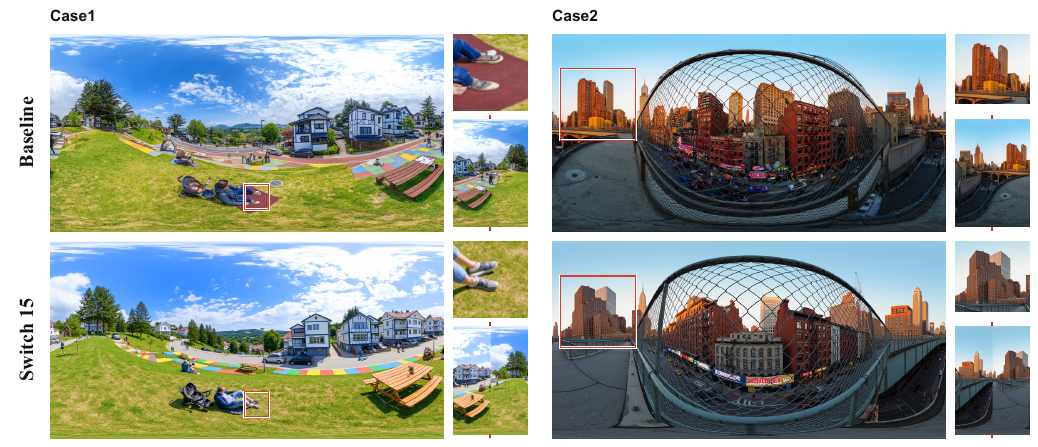}
\caption{\textbf{Qualitative comparisons before and after model switching, including full panoramas, local viewports, and longitude-seam regions.}}
\label{fig:switch}
\end{figure}

\textbf{Trade-off Between Visual Gains and Spherical Geometric Consistency. }Figure~\ref{fig:switch} presents qualitative comparisons between the Baseline and Switch 15 across two representative cases. In Case 1, the Baseline exhibits hallucinated content in a local region, which is effectively corrected after switching. In Case 2, the switched result produces noticeably clearer architectural details. However, the longitude seams become more visible in both cases after switching. The quantitative results further corroborate this observation: while Switch 15 achieves the highest visual quality and aesthetic scores, G1 increases from 0.9498 to 1.0922, indicating degraded seam continuity. These results suggest that directly incorporating the original model can improve local visual fidelity, but makes it difficult to preserve the existing spherical geometric consistency.

\subsubsection{Implications for Post-training Design}

Based on the above findings, we further improve the panoramic-generation model along two complementary directions:

\begin{itemize}
\item \textbf{Sphere-aware Detail LoRA:} To address the limitations of local detail representation in the baseline, we introduce local feature modeling that respects spherical neighborhood relationships within the low-rank adaptation space, enhancing the model's intrinsic detail representation capability.
\item \textbf{Step- and Region-aware On-Policy Distillation (SR-OPD):} To address the denoising-step-dependent benefits of pretrained visual priors and their potential conflict with spherical geometric consistency, we selectively transfer pretrained visual knowledge through denoising-step-aware teacher reliability modulation and region-aware spatial protection.
\end{itemize}

\subsection{Sphere-aware Detail LoRA}

\subsubsection{Module Design}

The experiments in \Cref{sec:motivation} show that the visual improvements brought by the original pretrained model are accompanied by enhanced local high-frequency responses and sharpness. This motivates us to further investigate the local feature modeling capabilities of panoramic-generation models.

Standard LoRA applies low-rank feature transformations independently to individual tokens, without explicitly modeling spatial neighborhood relationships. Considering the correlation between local visual details and neighboring features, as well as the distinctive spherical adjacency of ERP images, we propose Sphere-aware Detail LoRA. It introduces local convolution in the low-rank feature space and adopts boundary padding that respects spherical adjacency. Implemented as an independent parallel branch, it complements the feature updates provided by the main panorama LoRA.

Given the input features $\mathbf{X}$ of a Transformer linear projection layer, its output consists of the frozen pretrained linear mapping, the main panorama LoRA, and the Detail LoRA:

\begin{equation}
\mathbf{Y}
=
\mathbf{W}_0\mathbf{X}
+\Delta\mathbf{Y}_m
+g_D(\sigma)\Delta\mathbf{Y}_D
\tag{7}
\end{equation}

Here, $\mathbf{W}_0$ denotes the frozen pretrained weights, while $\Delta\mathbf{Y}_m$ and $\Delta\mathbf{Y}_D$ denote the feature increments from the main panorama LoRA and Detail LoRA, respectively. $g_D(\sigma)$ is the noise-aware detail modulation weight. Both branches share the same input and are fused through residual addition in the output space, with the main panorama LoRA following the standard low-rank adaptation formulation.

We introduce Detail LoRA into the same 80 Transformer projection layers as the main panorama LoRA, and jointly optimize both LoRA branches while keeping the pretrained backbone frozen.

\subsubsection{Local Feature Modeling with Sphere-aware Padding}

\textbf{Low-rank Local Feature Modeling.} To control the computational and parameter overhead of local feature modeling, we introduce depthwise convolution in the low-rank space. Let the image-token features be $\mathbf{X}_I\in\mathbb{R}^{d_{\mathrm{in}}\times N}$, where $N=HW$, and $H$ and $W$ denote the height and width of the packed image-token grid, respectively. Detail LoRA first projects the input features into a lower-dimensional space and reshapes them into a 2D grid. It then models local neighborhoods through sphere-aware padding and a $3\times3$ Depthwise Convolution (DWConv), followed by residual fusion and an up-projection to obtain the feature increment:

\begin{equation}
\begin{aligned}
\mathbf{U}
&=\mathbf{A}_D\left(\operatorname{Dropout}_D(\mathbf{X}_I)\right),\\
\mathbf{U}_D
&=\mathbf{U}+\operatorname{Flatten}\left(
\operatorname{DWConv}_{3\times3}\left(
\operatorname{Pad}_{\mathrm{ERP}}\left(
\operatorname{Grid}(\mathbf{U})
\right)\right)\right),\\
\Delta\mathbf{Y}_D
&=\mathcal{S}_I\left(
\frac{\alpha_D}{r_D}\mathbf{B}_D\mathbf{U}_D
\right).
\end{aligned}
\tag{8}
\end{equation}

Here, $\mathbf{A}_D\in\mathbb{R}^{r_D\times d_{\mathrm{in}}}$ and $\mathbf{B}_D\in\mathbb{R}^{d_{\mathrm{out}}\times r_D}$ denote the down-projection and up-projection matrices, respectively. $r_D$ and $\alpha_D$ denote the low-rank dimension and scaling factor. $\operatorname{Grid}$ and $\operatorname{Flatten}$ represent the reshaping operations between token sequences and 2D grids. $\operatorname{Pad}_{\mathrm{ERP}}$ denotes Sphere-aware Padding, and $\mathcal{S}_I$ writes the feature increments back to the image-token positions in the original sequence, with zero increments at text-token positions. We set $r_D=\alpha_D=16$, with a dropout rate of 0.05.

\textbf{Sphere-aware Padding.} The ERP grid exhibits periodicity along the longitude direction, while neighborhoods crossing the north and south poles require latitude flipping and a $180^\circ$ longitude shift. Conventional convolution padding cannot correctly handle these spherical adjacency relationships. We therefore retain standard 2D depthwise convolution and adapt only its boundary-padding scheme.

Let the low-rank feature grid be $\mathbf{F}\in\mathbb{R}^{r_D\times H\times W}$. We apply circular padding along the longitude direction and latitude flipping combined with a half-width longitude shift at the polar boundaries. For the single-layer boundary padding required by a $3\times3$ convolution, the spatial indexing relationship is defined as:

\begin{equation}
\overline{\mathbf{F}}_{i,j}=
\begin{cases}
\mathbf{F}_{0,(j+W/2)\bmod W},&i=-1,\\
\mathbf{F}_{i,j\bmod W},&0\leq i\leq H-1,\\
\mathbf{F}_{H-1,(j+W/2)\bmod W},&i=H.
\end{cases}
\tag{9}
\end{equation}

Here, the channel index is omitted, $i\in\{-1,\ldots,H\}$, $j\in\{-1,\ldots,W\}$, and $W$ is assumed to be even. In practice, we first apply padding at the upper and lower polar boundaries, followed by circular padding along the left and right boundaries, ensuring that both boundary regions and corner positions conform to spherical adjacency.

\subsubsection{Noise-aware Detail Modulation}
\label{sec:noisemod}

To analyze the visual improvements and seam degradation associated with incorporating the original model at different denoising stages, we report the changes in quality, aesthetic, and seam metrics from the model-switching experiments in \Cref{sec:motivation}, as shown in Table~\ref{tab:switch}. We observe that delaying the involvement of the original model progressively alleviates seam degradation while still yielding substantial visual improvements when switching at intermediate stages. This motivates us to prioritize ERP adaptation during early denoising and progressively enhance local detail modeling as denoising proceeds.

To this end, we introduce a noise-aware detail modulation weight:

\begin{equation}
g_D(\sigma)=1-\exp\left[
-\left(\frac{1-\sigma}{\tau_D}\right)^2
\right]
\tag{10}
\label{eq:detail-mod}
\end{equation}

Here, $$\sigma\in[0,1]$$ denotes the noise level, and $$\tau_D$$ controls the transition width of the noise-dependent modulation. We set $$\tau_D=0.08$$, suppressing the Detail LoRA contribution at high noise levels and rapidly increasing its contribution as denoising progresses (Equation~\ref{eq:detail-mod}).

\subsection{Step- and Region-aware On-Policy Distillation}
\label{sec:sropd}

The experiments in \Cref{sec:motivation} show that the original pretrained model contains valuable visual priors that can be further exploited, but the benefits of transferring these priors depend on the denoising stage. Directly incorporating the original model may also compromise longitude-seam continuity. To address these issues, we propose Step- and Region-aware On-Policy Distillation (SR-OPD), which performs knowledge distillation along the student's own generation trajectory and selectively modulates teacher supervision from two perspectives: denoising steps and spatial regions.

\subsubsection{On-policy Distillation Framework}

We use the original FLUX.2-klein-base-9B as the teacher model and the generation model incorporating ERP adaptation strategies and Sphere-aware Detail LoRA as the student model. Both models share the frozen pretrained backbone and text encoder. However, the teacher uses the original RoPE and disables both LoRA branches, whereas the student adopts Circular RoPE and enables the main panorama LoRA and Detail LoRA.

Unlike distillation performed on noised real-image states or pre-generated teacher trajectories, we construct distillation samples along the current generation trajectory of the student model, ensuring that teacher supervision is applied to latent states actually visited during the student's generation process.

Given a text condition $c$ and initial Gaussian noise $\mathbf{x}^{(0)}\sim\mathcal{N}(\mathbf{0},\mathbf{I})$, the student model generates intermediate latent states along an Euler sampling schedule containing $L=50$ denoising steps:

\begin{equation}
\mathbf{x}^{(k+1)}
=
\mathbf{x}^{(k)}
+(\sigma_{k+1}-\sigma_k)
\mathbf{v}_S^{\mathrm{cfg}}(\mathbf{x}^{(k)},\sigma_k,c)
\tag{11}
\end{equation}

Here, $\sigma_k$ denotes the noise level at the $k$-th denoising position, and $\mathbf{v}_S^{\mathrm{cfg}}$ denotes the student velocity prediction with Classifier-free Guidance (CFG) \citep{ho2022cfg}, using a guidance scale of 4.0.

For each distillation training iteration, we uniformly sample a query position $k$ from the candidate set $\mathcal{K}=\{1,\ldots,L-1\}$. The current student model then performs the first $k$ Euler updates without gradient computation to obtain the intermediate state $\mathbf{x}^{(k)}$. Subsequently, the teacher and student independently predict velocity fields from the same latent state, noise level, and text condition:

\begin{equation}
\begin{aligned}
\widehat{\mathbf{v}}_T
&=\operatorname{sg}\left[
\mathbf{v}_T(\mathbf{x}^{(k)},\sigma_k,c)
\right],\\
\widehat{\mathbf{v}}_S
&=\mathbf{v}_S(\mathbf{x}^{(k)},\sigma_k,c).
\end{aligned}
\tag{12}
\end{equation}

Here, $\operatorname{sg}[\cdot]$ denotes stop-gradient. Unlike the student trajectory generation stage, the distillation query uses velocity predictions conditioned only on the positive text prompt, without additional CFG.

\subsubsection{Step-dependent Teacher Reliability}
\label{sec:stepweight}

The experiments in \Cref{sec:motivation} show that introducing the original model too early leads to more pronounced seam degradation. Considering that the overall panoramic structure has not yet been fully established during the high-noise stages, teacher supervision from a model without ERP adaptation may interfere with the formation of spherical structures.

Therefore, we reuse the modulation function $g_D(\sigma)$ introduced in \Cref{sec:noisemod} to construct a denoising-step-aware teacher-supervision weight:

\begin{equation*}
r_k=g_D(\sigma_k)
\end{equation*}

This weight suppresses teacher supervision during early denoising stages and progressively increases its contribution as denoising proceeds.

Unlike the feature modulation in Detail LoRA, this weight is applied only to the distillation loss. It does not participate in forward feature modulation or the inference process. Meanwhile, the uniform sampling distribution over denoising query positions is retained.

\subsubsection{Region-aware Spatial Protection and Distillation Objective}
\label{sec:region}

The longitude seams and upper and lower polar regions of ERP images exhibit neighborhood relationships and projection characteristics that differ from those of conventional images. Directly introducing teacher supervision from a model without ERP adaptation may therefore compromise geometric consistency in these regions. To address this issue, we spatially weight teacher supervision according to the distances between image tokens and the longitude and polar boundaries.

Let the packed image-token grid have dimensions $H\times W$. The minimum grid distances from position $(i,j)$ to the longitude boundaries and polar boundaries are defined as:

\begin{equation}
\begin{aligned}
d_s(j)&=\min(j,W-1-j),\\
d_p(i)&=\min(i,H-1-i).
\end{aligned}
\tag{13}
\end{equation}

Here, $i\in\{0,\ldots,H-1\}$ and $j\in\{0,\ldots,W-1\}$.

Considering that panoramic structures gradually emerge during denoising, we adopt larger protection regions at high noise levels and progressively release teacher supervision in non-boundary regions as the noise level decreases. Specifically, dynamic protection scales are defined through quadratic interpolation with respect to the noise level:

\begin{equation}
b_q(\sigma)=b_q^{\min}
+\left(b_q^{\max}-b_q^{\min}\right)\sigma^2,
\qquad q\in\{s,p\}
\tag{14}
\end{equation}

Here, $s$ and $p$ denote the longitude seams and polar regions, respectively. $b_q^{\min}$ and $b_q^{\max}$ are the corresponding minimum and maximum protection scales, measured in token-grid distances. A larger protection scale suppresses teacher supervision over a wider region near the corresponding boundaries.

Based on these distances and protection scales, we construct the region-aware spatial supervision weight:

\begin{equation}
M_\sigma(i,j)=
\left(1-\exp\left[
-\frac{d_s(j)^2}{2b_s(\sigma)^2}
\right]\right)
\left(1-\exp\left[
-\frac{d_p(i)^2}{2b_p(\sigma)^2}
\right]\right)
\tag{15}
\end{equation}

This weight suppresses direct teacher supervision at the outermost tokens along the longitude seams and polar boundaries at all noise levels, and smoothly approaches 1 as the distance from these boundaries increases. As denoising progresses, the protection scales gradually decrease, allowing more non-boundary regions to receive higher weights for teacher supervision.

Combining denoising-step-aware and region-aware supervision weights, we construct a jointly weighted velocity-field distillation objective. Let the per-token mean squared error between teacher and student velocity predictions be:

\begin{equation}
e_b(i,j)=\frac{1}{C}\sum_{h=1}^{C}
\left(
\widehat{v}_{S,b,h}(i,j)
-\widehat{v}_{T,b,h}(i,j)
\right)^2
\tag{16}
\end{equation}

Here, $b$ and $h$ denote the sample and channel indices, respectively, and $C=128$ is the number of channels in the packed latent representation. The complete SR-OPD distillation objective is defined as:

\begin{equation}
\mathcal{L}_{\mathrm{SR\text{-}OPD}}
=
\frac{1}{B}\sum_{b=1}^{B}
r_k
\frac{
\sum_{i,j}M_{\sigma_k}(i,j)e_b(i,j)
}{
\sum_{i,j}M_{\sigma_k}(i,j)
}
\tag{17}
\end{equation}

Here, $B$ denotes the batch size, $r_k$ is the denoising-step-aware teacher-supervision weight defined in \Cref{sec:stepweight}, and $M_{\sigma_k}$ is the region-aware spatial supervision weight. These two weights independently regulate the supervision strength across different denoising stages and the spatial distribution of teacher supervision, enabling the selective transfer of pretrained visual knowledge.

\subsection{Joint Post-training and Optimization}
\label{sec:joint}

\textbf{Joint Post-training Objective.} To achieve both panoramic domain adaptation and the transfer of pretrained visual knowledge, we adopt a probabilistic mixture-based post-training strategy that combines projection-aware Flow Matching on real panoramic data with SR-OPD along the student's generation trajectory. During mixed training, the sampling probability of SR-OPD increases linearly as training progresses:

\begin{equation}
p_s=p_{\max}\frac{s}{S-1},
\qquad s\in\{0,\ldots,S-1\}
\tag{18}
\end{equation}

Here, $S$ denotes the planned number of optimization steps in the current training stage, $s$ is the optimization-step index, and $p_{\max}$ is the maximum sampling probability of SR-OPD, which is set to 0.1 in this work.

At each optimization step, a training branch is selected according to $\xi_s\sim\operatorname{Bernoulli}(p_s)$. The corresponding optimization objective is:

\begin{equation}
\mathcal{L}_s=
\begin{cases}
\mathcal{L}_{\mathrm{base}},&\xi_s=0,\\
\mathcal{L}_{\mathrm{SR\text{-}OPD}},&\xi_s=1.
\end{cases}
\tag{19}
\end{equation}

Here, $\mathcal{L}_{\mathrm{base}}$ and $\mathcal{L}_{\mathrm{SR\text{-}OPD}}$ denote the training objectives defined in \Cref{sec:projobj,sec:region}, respectively. Both training branches share the trainable parameters of the student model and the same optimizer. This strategy progressively introduces pretrained visual knowledge while retaining real panoramic data supervision as the primary training signal.

\textbf{Progressive Resolution Training.} We adopt a progressive-resolution training strategy, increasing the training resolution from 1K to 2K, then 4K, and finally 8K. We first jointly train the main panorama LoRA and Detail LoRA using projection-aware Flow Matching at 1K resolution. SR-OPD is subsequently introduced in the 2K, 4K, and 8K training stages, while retaining a certain proportion of lower-resolution training samples to support multi-resolution panoramic generation. Throughout the post-training process, the pretrained Transformer, VAE, and text encoder remain frozen, and only the two LoRA branches are optimized. Detailed training configurations are provided in the Implementation Details section.

Ultimately, Panova 1.0 integrates ERP adaptation, local detail modeling, and pretrained visual knowledge transfer into a single generation model, without requiring additional teacher predictions or model switching during inference.

\section{Panobench: Comprehensive and Diagnostic Evaluation}
\label{sec:panobench}

Evaluating panoramic generation requires more than measuring text-prompt adherence, perceptual quality, aesthetic appeal, and generation diversity; it must also account for the influence of spherical geometry on evaluation results. ERP projection distortion may interfere with evaluator judgments, changes in the longitude origin may introduce additional score variations, and a limited number of perspective viewports may fail to capture local defects \citep{wang2026clip360,yang2026odibench,wang2026panoworld}. Therefore, evaluation resources, viewing protocols, and metrics need to be designed according to their respective evaluation objectives.

To address these challenges, we construct Panobench, a multidimensional evaluation benchmark and metric-diagnostic framework for text-to-panorama generation.

\subsection{Panobench Benchmark Design}
\label{sec:bench}

Panobench evaluates panoramic-generation models along eight dimensions: global image-text alignment, fine-grained visual question answering (QA), target-style adherence, perceptual quality, aesthetic performance, seam continuity, cross-seed diversity, and real-world distribution comparison.

\subsubsection{Prompt Sets and QA Benchmark}

The scale, generation settings, and descriptive coverage of the six prompt sets are summarized in Table~\ref{tab:prompts}. All models use identical random seeds for the same prompt.

\begin{table}[t]
\centering
\small
\caption{\textbf{Statistics of the six prompt sets, generation settings, and descriptive coverage. Average word counts are calculated using whitespace-based tokenization. Description-category counts are computed per prompt, with brackets indicating the 25th and 75th percentiles. The co-occurrence rate represents the proportion of prompts that simultaneously describe color, material, and spatial relationships, using the number of prompts in each set as the denominator. Four generations use random seeds 42, 123, 2024, and 3407; target-style evaluation, real-world distribution comparison, and fine-grained QA use results generated with seed 42.}}
\label{tab:prompts}
\resizebox{\textwidth}{!}{%
\begin{tabular}{lcccccc}
\toprule
Prompt Set & \# Prompts & Avg. Words & Images per Prompt (per Model) & Mean \# Description Categories & Median [P25, P75] & Color, Material, and Spatial Relation Co-occurrence \\
\midrule
General Scene & 473 & 117.2 & 4 & 9.53 & 10 [9, 10] & 93.0\% \\
Style & 311 & 50.1 & 4 & 9.41 & 9 [9, 10] & 89.7\% \\
Dedicated Quality and Aesthetics & 100 & 156.0 & 4 & 9.93 & 10 [9, 10] & 97.0\% \\
Short & 100 & 20.9 & 4 & 6.21 & 6 [5, 7] & 22.0\% \\
Real-world Reference & 1,092 & 42.4 & 1 & 7.47 & 8 [7, 8] & 84.2\% \\
Fine-grained QA & 185 & 112.8 & 1 & 9.92 & 10 [9, 10] & 97.3\% \\
\bottomrule
\end{tabular}
}
\end{table}

The General Scene prompt set covers 15 scene categories across indoor, natural outdoor, man-made outdoor, and semi-open environments. The Style prompt set specifies 11 photographic, rendering, and artistic styles. Both sets retain the correspondence between prompts and their source images for image-text alignment and seam-continuity evaluation, while the Style set is additionally used for target-style evaluation. The Dedicated Quality and Aesthetics set is rewritten from source-image descriptions with a unified natural documentary photography requirement to minimize interference from explicit style constraints. The Short set reduces object-attribute and layout specifications while retaining basic scene descriptions, enabling comparisons of generation variations across random seeds. Each Real-world Reference prompt corresponds one-to-one with a reference panorama from the Matterport3D test set \citep{chang2017matterport3d}, ensuring consistent scene-description conditions between generated and real-world reference image collections.

The 185 prompts in the Fine-grained QA set are used both for image generation and for constructing 543 multiple-choice questions. These questions comprise 200 questions about scenes, environments, and object existence; 215 questions about attributes and quantities, including 86 color questions, 52 shape questions, 51 visibility-state questions, and 26 exact-counting questions; and 128 questions about spatial relationships. Language models assist in question generation and review. Each question is grounded in the complete prompt, with supporting answer evidence recorded and the relevant objects, scopes, and quantifiers explicitly specified. Through answer-blinded review, counterexample inspection, and iterative rewriting and verification, questions that cannot be assigned a unique answer based on the original description are excluded.

We further annotate all 2,261 prompts across 12 descriptive categories: scenes, entities, colors, materials, shapes and scales, surfaces and states, quantities, spatial relationships, actions and interactions, environments, styles, and text and symbols. Each category is counted at most once per prompt. As shown in Table~\ref{tab:prompts}, the median number of description categories in the General Scene, Style, Dedicated Quality and Aesthetics, and Fine-grained QA sets ranges from 9 to 10, with approximately 90\% or more of their prompts simultaneously describing colors, materials, and spatial relationships. The Short set has a median of six categories, with a co-occurrence rate of 22.0\% for these three types of information. Nevertheless, all prompts contain scene and entity descriptions, consistent with the design objective of reducing detailed constraints.

\subsubsection{Evaluation Inputs for Panoramic Images}
\label{sec:inputs}

Equirectangular projection (ERP) unfolds a spherical panorama into a 2D image with a 2:1 aspect ratio, preserving information from all viewing directions. However, ERP images exhibit substantial stretching near the poles, and their left and right boundaries are adjacent on the sphere. Therefore, we use full ERP images for evaluations that require global panoramic content or direct measurement of longitude-seam continuity, while perspective viewports are adopted for evaluations that require local visual inspection under a consistent field of view. According to the evaluation objectives and observation coverage, Panobench defines four input protocols.

\textbf{Full ERP.} Uses the complete ERP image. The specific input resolution is determined by the corresponding evaluation metric in \Cref{sec:metrics}.

\textbf{Random20.} Extracts 20 perspective viewports from multiple directions on the sphere, covering both ground-level and upper regions. The viewing directions are determined by random seed 20261010 and remain identical across all models and panoramic images. Each viewport has a resolution of $576\times576$, with both horizontal and vertical fields of view set to $90^\circ$.

\textbf{Horizon8.} Uniformly extracts eight perspective viewports along the horizontal direction. The pitch angle is fixed at $0^\circ$, while the yaw angles range from $0^\circ$ to $315^\circ$ at intervals of $45^\circ$. Each viewport has a resolution of $576\times576$ and a horizontal field of view of $90^\circ$.

\textbf{Horizon4.} Uses four wide-field perspective viewports to cover the horizontal direction. The pitch angle is fixed at $0^\circ$, with yaw angles of $0^\circ$, $90^\circ$, $180^\circ$, and $270^\circ$. Each viewport has a resolution of $1024\times576$, a horizontal field of view of $120^\circ$, and a vertical field of view of approximately $88.51^\circ$. Adjacent viewports overlap by $30^\circ$ at the equator to preserve compositional and lighting cues across viewport boundaries.

The three perspective-viewport protocols are projected and then downsampled to the target resolution using Lanczos filtering.

\subsubsection{Evaluation Methods}
\label{sec:metrics}

Following established image-text embedding and visual question-answering evaluation protocols \citep{hu2023tifa,cho2024dsg,qwen2026embedding}, we combine style, image quality, preference, seam, and distribution metrics to establish the evaluation suite summarized in Table~\ref{tab:metrics}. The rationale for metric selection is provided in \Cref{sec:validation}. For per-image evaluations involving four generations, we first average the scores of the four images generated from the same prompt, and then compute an equally weighted average across prompts. Target-style and QA evaluations use results generated with seed 42. Set-level and cross-seed metrics are aggregated according to the definitions below.

\begin{table}[t]
\centering
\small
\caption{\textbf{Evaluation metrics, input protocols, and corresponding prompt sets. $\uparrow$ and $\downarrow$ indicate that higher and lower values, respectively, better satisfy the corresponding evaluation objective. For diversity, $\uparrow$ indicates a larger measured difference between generated images.}}
\label{tab:metrics}
{\setlength{\tabcolsep}{4.5pt}%
\renewcommand{\arraystretch}{1.08}%
\renewcommand{\tabularxcolumn}[1]{m{#1}}%
\begin{tabularx}{\textwidth}{@{}>{\raggedright\arraybackslash}m{3.15cm}>{\raggedright\arraybackslash}X>{\centering\arraybackslash}m{2.55cm}>{\centering\arraybackslash}m{3.15cm}>{\centering\arraybackslash}m{1.85cm}@{}}
\toprule
Evaluation Dimension & Metric & Image Input & Prompt Set & Direction \\
\midrule
Global Image-text Alignment & Qwen3-VL-Embedding-2B cosine similarity & Full ERP & General Scene, Style & $\uparrow$ \\
Fine-grained QA & QA accuracy & Full ERP & Fine-grained QA & $\uparrow$ \\
Target-style Adherence & Style Control mean score and compliance rate & Horizon4 & Style & $\uparrow$ \\
Visual Quality & Q-ReAlign-Lite-4B (primary), Q-Align (auxiliary) & Random20 & Dedicated Quality and Aesthetics & $\uparrow$ \\
Aesthetic Performance & HPSv3++ (text-conditioned preference proxy) & Horizon8 & Dedicated Quality and Aesthetics & $\uparrow$ \\
Seam Continuity & Cyclic-DS (primary), RGB-L1 (auxiliary) & ERP 1024 $\times$ 512 & General Scene, Style & $\downarrow$ \\
Cross-seed Diversity & DINOv2 distance, Panorama IS & Random20 & Short & $\uparrow$ \\
Real-world Distribution Comparison & Horizon8-FID & Horizon8 & Real-world Reference & $\downarrow$ \\
\bottomrule
\end{tabularx}}
\end{table}

\paragraph{Global Image-text Alignment}

We employ Qwen3-VL-Embedding-2B \citep{qwen2026embedding} to measure the semantic similarity between each panoramic image and its corresponding prompt. RGB images are first resized to $2048\times1024$, followed by aspect-ratio-preserving resizing to $1920\times960$ to satisfy the encoder's pixel limit. Let $I$ denote a panoramic image and $p$ its corresponding prompt. We extract the final sequence embeddings of the image and text, respectively, and apply $\ell_2$ normalization to obtain $\widehat{\mathbf e}_I$ and $\widehat{\mathbf e}_p$. Their cosine similarity is used as the image-text alignment score:

\begin{equation*}
S_{\mathrm{align}}(I,p)=\widehat{\mathbf e}_I^{\mathsf T}\widehat{\mathbf e}_p.
\end{equation*}

\paragraph{Fine-grained QA}

We employ the vision-language model gpt-6.1-sol to perform fixed-choice visual question answering on complete ERP images at a resolution of $2048\times1024$. The model receives only the panoramic image, question, answer choices, and corresponding answering instructions. It returns the selected option together with a brief visual justification, without access to the generation prompt or textual reference answer.

The final human-reviewed answer is matched exactly against the textual reference option. An exact match is assigned a score of 1, while all other answers are assigned 0. Uncertain responses (U) are counted as incorrect when calculating accuracy, and their proportion is reported separately. Since different prompts may correspond to different numbers of questions, we report both item-weighted accuracy and prompt-weighted accuracy. The former reflects the proportion of correctly answered questions across the entire question set, while the latter assigns equal weight to each prompt.

Let $n_p$ denote the number of questions associated with prompt $p$, $c_p$ the number of correctly answered questions, and $P$ the total number of prompts. The two accuracy measures are defined as:

\begin{equation*}
A_{\mathrm{item}}=\frac{\sum_p c_p}{\sum_p n_p},
\qquad
A_{\mathrm{prompt}}=\frac{1}{P}\sum_p\frac{c_p}{n_p}.
\end{equation*}

\paragraph{Target-style Adherence}

We adopt the Style Control evaluation protocol from Qwen-Image-Bench \citep{qwen2026imagebench}, using fixed target-style descriptions, evaluation checklists, and answering instructions to assess the four Horizon4 viewports. Evidence of the target style in each viewport is categorized into three levels: absent, recognizable, and sufficient, corresponding to scores of 0, 60, and 100, respectively.

Let $v_k(I)$ denote the $k$-th viewport of panoramic image $I$, and let $g(v_k(I),t)$ denote the score assigned to target style $t$ in that viewport. When all four viewport evaluations are valid, the panoramic style score is defined as:

\begin{equation*}
S_{\mathrm{style}}(I,t)=\max_{k=0,\ldots,3}g(v_k(I),t).
\end{equation*}

For valid panoramic images generated with seed 42, we report the mean panoramic style score and the style compliance rate, defined as the proportion of images with scores no lower than 60. Reaching this threshold indicates that the target style is recognizable in at least one evaluated viewport.

\paragraph{Visual Quality}

We adopt Q-ReAlign-Lite-4B \citep{qfuture2026qrealign} as the primary visual-quality metric and Q-Align \citep{wu2024qalign} as an auxiliary metric.

Q-ReAlign-Lite-4B predicts the probabilities of five quality levels for each Random20 viewport. The five levels, ordered from highest to lowest quality, are mapped to scores of 1, 0.75, 0.5, 0.25, and 0. The predicted probabilities are then used as weights to calculate the expected quality score of each viewport.

Let $p_{jk}$ denote the probability that viewport $j$ belongs to quality level $k$, and $w_k$ the corresponding score for that level. The panoramic quality score is defined as:

\begin{equation*}
S_{\mathrm{quality}}(I)=\frac{1}{20}\sum_{j=1}^{20}\sum_{k=1}^{5}p_{jk}w_k.
\end{equation*}

Q-Align evaluates the same 20 viewports, and its original scores on the 1-to-5 scale are averaged. The two metrics are reported independently. A panoramic score is calculated only when all 20 viewport evaluations for the corresponding metric are valid.

\paragraph{Aesthetic Performance}

Aesthetic performance is evaluated using HPSv3++ \citep{liu2026hpsv3pp} as a text-conditioned proxy for aesthetic preference. For each Horizon8 viewport, iter\_step is fixed to 0, and the mean value $\mu$ output by HPSv3++ is used as the model-estimated viewport preference score. Let p denote the prompt actually used to generate image I, and h(v\_j(I), p) denote the $\mu$ score of the j-th viewport. When all eight viewport scores are valid, the panoramic aesthetic score is defined as:

\begin{equation*}
S_{\mathrm{aesthetics}}(I,p)=\frac{1}{8}\sum_{j=1}^{8}h(v_j(I),p).
\end{equation*}

This score reflects image preference under the given prompt condition, rather than a purely image-based aesthetic score independent of the text condition.

\paragraph{Seam Continuity}

The original ERP image is resampled to $W\times H=1024\times512$ using longitude-circular Lanczos filtering, preserving the longitude origin. RGB values are normalized to $[0,1]$. Let $I_c(y,x)$ denote the channel value at the corresponding spatial position. The luminance image and horizontal Scharr response magnitude are defined as:

\begin{equation*}
Y=0.299R+0.587G+0.114B,\qquad
G_x=\lvert K_x\ast Y\rvert,\qquad
K_x=\begin{bmatrix}
-3&0&3\\
-10&0&10\\
-3&0&3
\end{bmatrix}.
\end{equation*}

The primary metric, Cyclic-DS (Scharr1, $c=0.1$), follows the principle of neighborhood-gradient comparison \citep{christensen2024geometry}. The three columns on each side of the longitude seam are concatenated in cyclic order. An unscaled first-order Scharr kernel is applied with circular padding horizontally and zero padding vertically. The cross-seam responses are compared against their neighboring internal responses, with a stabilization constant of 0.1 added to the denominator:

\begin{equation*}
S_{\mathrm{grad}}(I)=\frac{1}{2H}\sum_{y=0}^{H-1}
\left(
\frac{G_x(y,W-1)}{G_x(y,W-2)+0.1}
+\frac{G_x(y,0)}{G_x(y,1)+0.1}
\right).
\end{equation*}

The auxiliary metric RGB-L1 compares the first and last columns to capture color discontinuities that may occur even when their luminance values are similar:

\begin{equation*}
S_{\mathrm{RGB}}(I)=\frac{1}{3H}\sum_{y=0}^{H-1}
\sum_{c\in\{R,G,B\}}
\lvert I_c(y,0)-I_c(y,W-1)\rvert.
\end{equation*}

The two metrics independently measure luminance-gradient changes relative to neighboring regions and RGB differences between the first and last columns, respectively. Lower values indicate smaller boundary variations. RGB-L1 is reported independently, is not combined with the primary metric, and is not used alone for model ranking.

\paragraph{Cross-seed Diversity}

We use 100 short prompts with four generations per prompt. Random20 viewports are first aggregated at the panorama level, after which DINOv2 distance and Panorama IS are calculated independently. The two metrics are not combined into a single score.

For the $s$-th generation of prompt $p$, we average the original CLS features extracted by DINOv2-base \citep{oquab2023dinov2} across the 20 viewports and apply $\ell_2$ normalization to obtain $\mathbf z_{p,s}$. The diversity score is calculated as the mean cosine distance across all six pairs of the four generated images:

\begin{equation*}
D(p)=\frac{1}{6}\sum_{1\leq s<t\leq4}
\left(1-\mathbf z_{p,s}^{\mathsf T}\mathbf z_{p,t}\right).
\end{equation*}

Following the Inception Score \citep{salimans2016is}, Panorama IS uses the 1,000-class probability distribution predicted by Inception-v3. Each viewport is resized to $299\times299$ using bilinear interpolation and classified after standard ImageNet preprocessing.

Let $\mathbf q_{p,s}$ denote the mean class-probability distribution across the 20 viewports of the $s$-th panorama, and let $\bar{\mathbf q}_p=\tfrac14\sum_{s=1}^{4}\mathbf q_{p,s}$ denote the average distribution across the four generated images:

\begin{equation*}
\mathrm{IS}(p)=\exp\left(\frac{1}{4}\sum_{s=1}^{4}
D_{\mathrm{KL}}\bigl(\mathbf q_{p,s}\Vert\bar{\mathbf q}_p\bigr)\right).
\end{equation*}

DINOv2 distance measures differences in continuous visual representations, whereas Panorama IS measures differences in aggregated category distributions and is also influenced by their concentration. When all four generated images are identical, the two metrics yield 0 and 1, respectively. Under this setting, the theoretical range of IS is 1 to 4. Both metrics are averaged equally across the 100 prompts and reported independently.

\paragraph{Real-world Distribution Comparison}

We adopt an FID-style metric \citep{heusel2017fid}, computed on Horizon8 viewports (Horizon8-FID), to measure the feature-distribution difference between generated panoramas and real-world reference panoramas in horizontal perspective viewports.

For both the generated and real-world reference image collections, we extract eight Horizon8 viewports from each panorama and compute the 2,048-dimensional Inception-v3 pool3 feature for each viewport. Each collection contains 1,092 panoramas, resulting in 8,736 viewport features per collection. The mean and covariance are estimated using all viewport features in the corresponding collection.

Let $(\mu_g,\Sigma_g)$ and $(\mu_r,\Sigma_r)$ denote the feature means and sample covariance matrices of the generated and real-world reference collections, respectively. Horizon8-FID is defined as the Fr\'echet distance between the two feature distributions:

\begin{equation*}
\mathrm{FID}=\lVert\mu_g-\mu_r\rVert_2^2
+\operatorname{tr}\left(
\Sigma_g+\Sigma_r
-2\left(\Sigma_g^{1/2}\Sigma_r\Sigma_g^{1/2}\right)^{1/2}
\right).
\end{equation*}

Horizon8-FID produces one set-level score for each generation model. A lower value indicates that the horizontal-view feature distribution of the generated collection is closer to that of the real-world reference collection. Since the eight viewports extracted from the same panorama are correlated, panorama images, rather than individual viewports, are used as the sampling units in experiments involving subsets of the image collections.

\subsection{Empirical Validation of Evaluation Metrics and Input Protocols}
\label{sec:validation}

This section presents controlled experiments covering text conditioning, visual performance, and generation distributions. These experiments analyze the measurement characteristics of candidate evaluation metrics and panoramic input protocols, providing empirical evidence for the evaluation methodology defined in \Cref{sec:bench}.

\subsubsection{Text-conditioning Metrics}

\paragraph{Image-text Alignment: Semantic Discrimination and Orientation Perturbation}

We compare CLIP \citep{radford2021clip} and Qwen3-VL-Embedding \citep{qwen2026embedding} under three input configurations each, examining their semantic discrimination capabilities and stability under changes to the ERP longitude origin.

For CLIP, we evaluate three configurations: full ERP without cropping or padding, resized to $224\times224$ using bicubic interpolation; ERP divided into four horizontal sections, each resized to $224\times224$; and Horizon8, with each $576\times576$ viewport resized to $224\times224$. For the latter two configurations, each image region is encoded independently, and the corresponding similarity scores are averaged.

For Qwen, we evaluate full ERP without cropping, resized proportionally to $1920\times960$ according to the pixel limit; the mean similarity across eight independently encoded $576\times576$ Horizon8 viewports; and joint encoding of all eight viewports after individually resizing them to $512\times512$.

Each image is paired with three text descriptions: its original description, a negative description in which only the first explicit color term is replaced, and an unrelated description of another scene. Images and texts are encoded independently. A sample is considered correctly discriminated if the cosine similarity of the original description is higher than that of the corresponding negative descriptions.

As shown in Table~\ref{tab:align}, Qwen with full ERP achieves the highest color-discrimination accuracy on both datasets, while all three Qwen configurations achieve 100\% discrimination accuracy against unrelated descriptions. On the held-out set, CLIP with Horizon8 performs better than directly resizing full ERP for both color and unrelated-text discrimination, but remains inferior to Qwen with full ERP.

Horizon8 samples viewports at intervals of $45^\circ$. Integer multiples of $45^\circ$ in longitude shifts only cyclically permute the viewport set. Therefore, orientation perturbation experiments use shifts of $0^\circ$, $30^\circ$, and $60^\circ$. CLIP with Horizon8 achieves the lowest standard deviation and range of positive-pair similarities. Among the Qwen configurations, full ERP exhibits smaller variations in both measures than the other two configurations. Considering both semantic discrimination and orientation stability, we select Qwen with full ERP for the final evaluation protocol.

\begin{table}[t]
\centering
\small
\caption{\textbf{Semantic discrimination and orientation-perturbation results for six image-text alignment configurations. The validation and held-out sets each contain 100 images. The color/unrelated columns report the proportion of cases in which the original description receives a higher score than the corresponding negative description. The orientation columns are calculated on the validation set by first computing the standard deviation and range of each image's positive-pair similarity across $0^\circ$, $30^\circ$, and $60^\circ$ longitude shifts, and then averaging across images.}}
\label{tab:align}
{\setlength{\tabcolsep}{4.5pt}%
\renewcommand{\arraystretch}{1.08}%
\renewcommand{\tabularxcolumn}[1]{m{#1}}%
\begin{tabularx}{\textwidth}{@{}>{\raggedright\arraybackslash}X>{\centering\arraybackslash}m{3.15cm}>{\centering\arraybackslash}m{3.05cm}>{\centering\arraybackslash}m{3.35cm}@{}}
\toprule
Encoder and Input Configuration & Validation: Color / Unrelated & Held-out: Color / Unrelated & Positive Similarity: Std. / Range \\
\midrule
CLIP Full ERP (Direct Resize) & 77\% / 87\% & 80\% / 81\% & 0.007610 / 0.017849 \\
CLIP Four-way ERP Split (Mean) & 84\% / 84\% & 86\% / 85\% & 0.004531 / 0.010633 \\
CLIP Horizon8 (Mean) & 75\% / 91\% & 87\% / 93\% & 0.002585 / 0.006049 \\
Qwen Full ERP & 96\% / 100\% & 93\% / 100\% & 0.004766 / 0.011220 \\
Qwen Horizon8 (Mean) & 90\% / 100\% & 87\% / 100\% & 0.007544 / 0.017609 \\
Qwen Horizon8 (Joint Encoding) & 92\% / 100\% & 90\% / 100\% & 0.007288 / 0.016824 \\
\bottomrule
\end{tabularx}}
\end{table}

\paragraph{Fine-grained QA: Visual Evidence Constraints and Human Verification}

To address the periodic boundaries and projection distortions of ERP images, the answering instructions specify three categories of visual reasoning rules.

For scene and object recognition, the model is required to inspect the complete panorama, including the connected left and right boundaries, and integrate information from different viewing directions. Determining that an object is absent requires sufficient observation coverage and cannot rely solely on its absence from a local viewport.

For attribute and quantity questions, the evaluation is restricted to the object group specified in the question. The model must distinguish projection-induced stretching from actual object geometry, count each physical entity only once, merge the same object appearing across the longitude seam, and avoid counting mirror reflections as separate instances.

For spatial-relation questions, judgments must be based on the actual scene layout rather than the horizontal positions in the unfolded ERP image. Objects crossing the longitude seam may be adjacent on the sphere, while visual proximity in the image does not necessarily establish the specific spatial relationship requested by the question.

The gpt-6.1-sol model answers questions following the protocol in \Cref{sec:metrics}. Across 543 questions associated with 185 panoramas, manual verification of the original responses yields an acceptance rate of 98.90\% (537/543), indicating that 537 answers require no modification. Final QA accuracy is obtained by locally matching the human-reviewed selected options against the frozen textual reference answers.

\paragraph{Style Adherence: Semantic Criteria and Panoramic View Selection}

Style criteria focus on visual appearance. Photography requires a photographic look. Cinematic style is assessed through lighting, color, composition, and atmosphere, while allowing dark regions, silhouettes, and foreground occlusions. Anime backgrounds may contain detailed textures, realistic perspective, and 3D-assisted production. Ink-wash style is evaluated based on ink tones, diffusion, and brushwork. Scene content, production medium, and text or geometric defects do not independently determine whether a style is successfully realized.

Among 217 manually annotated positive reference images covering 11 style categories, 213 meet the compliance threshold, yielding an overall compliance rate of 98.16\% (Table~\ref{tab:styleval}). The four cases below the threshold involve confusion between 3D rendering and photography, watermark interference, and boundary cases of steampunk style.

Direct evaluation on ERP images may interpret projection distortions in cinematic examples as compositional defects. In cyberpunk examples, although the overall style is recognized, garbled signage and distorted architecture may still lead to failure. Therefore, final style evaluation adopts perspective viewports to align the observation format with that used for reference-image validation.

Comparisons on the same panoramic images under horizontal fields of view of $90^\circ$, $110^\circ$, and $120^\circ$, together with manual inspection, support the adoption of a $120^\circ$ field of view for Horizon4. A wider field of view preserves more scene context but reduces local texture pixel density and increases edge stretching. Overlapping viewports preserve layout and lighting cues while reducing the truncation of style-related elements. All models and styles are evaluated using identical fields of view, resolutions, and viewing directions. Manual inspection further indicates that explicit evidence of a target style may only appear in certain directions. Therefore, we use the maximum score across the four viewports to prevent weaker visual evidence in other directions from suppressing an otherwise valid style realization.

\begin{table}[t]
\centering
\small
\caption{\textbf{Validation of style criteria on manually annotated positive perspective-view references. A score of 60 or higher is considered compliant. Overall statistics are calculated with equal weight per image.}}
\label{tab:styleval}
\begin{tabular}{lcccc}
\toprule
Target Style & \# Reference Images & \# Compliant & Compliance Rate (\%) & Mean Style Score \\
\midrule
Photography & 15 & 15 & 100.00 & 62.67 \\
Cinematic & 18 & 18 & 100.00 & 77.78 \\
3D Rendering & 39 & 38 & 97.44 & 70.77 \\
Anime Background & 16 & 16 & 100.00 & 85.00 \\
Oil Painting & 28 & 28 & 100.00 & 92.86 \\
Watercolor / Colored Pencil & 21 & 20 & 95.24 & 89.52 \\
Concept Art & 13 & 13 & 100.00 & 87.69 \\
Ink Wash Painting & 14 & 14 & 100.00 & 100.00 \\
Cyberpunk & 18 & 18 & 100.00 & 88.89 \\
Steampunk & 20 & 18 & 90.00 & 86.00 \\
Xianxia & 15 & 15 & 100.00 & 84.00 \\
Overall & 217 & 213 & 98.16 & 83.23 \\
\bottomrule
\end{tabular}
\end{table}

\subsubsection{Visual Performance Metrics}

\paragraph{Visual Quality: Artifact Sensitivity, Degradation-level Ranking, and Spatial Coverage}

To select the visual-quality evaluator and input protocol, we compare Q-ReAlign-Lite-4B, Q-Align, NIQE, and BRISQUE \citep{qfuture2026qrealign,wu2024qalign,mittal2013niqe,mittal2012brisque} using Random20. We further compare three input protocols for Q-ReAlign-Lite-4B: six cubemap faces, two horizontal ERP sections, and Random20.

JPEG compression is used to examine the response to general image-quality degradation. Polar blur, seam brightness discontinuity, and seam misalignment target the loss of polar details and anomalies at the periodic boundaries. Local spherical-cap noise is used to investigate whether localized damage can be reflected in the overall panoramic score after multi-viewport aggregation.

As shown in Table~\ref{tab:quality}, under Random20, the two learning-based evaluators achieve higher response rates and lower rank-reversal rates than NIQE and BRISQUE for seam brightness discontinuities, seam misalignment, and local noise. BRISQUE achieves the best degradation-level ranking for polar blur. All four evaluators exhibit relatively high responses to severe JPEG compression, with Q-ReAlign-Lite-4B achieving the lowest rank-reversal rate.

The two learning-based evaluators exhibit complementary strengths. Q-ReAlign-Lite-4B achieves a 92\% response rate to seam brightness discontinuities, higher than the 79\% achieved by Q-Align, and exhibits lower rank-reversal rates for seam brightness discontinuities and JPEG compression. Q-Align performs better in polar-blur response and local-noise degradation-level ranking.

For Q-ReAlign-Lite-4B, the six-cubemap-face protocol performs better than Random20 in polar-blur response and ranking, and in JPEG degradation ranking. For seam misalignment, both protocols achieve the same response rate, while the six-cubemap-face protocol yields a lower rank-reversal rate. Random20 performs better in seam-brightness response and ranking, as well as local-noise response and ranking. Compared with both protocols, the two-section horizontal ERP input yields lower response rates and higher rank-reversal rates for seam brightness discontinuities, seam misalignment, and JPEG compression.

Considering the combined performance of the evaluators and input protocols, we select Q-ReAlign-Lite-4B as the primary visual-quality metric and Q-Align as the auxiliary metric, with Random20 adopted as the unified input protocol.

\begin{table}[t]
\centering
\small
\caption{\textbf{Comparison of visual-quality evaluators and input protocols. Each entry reports the maximum-severity degradation response rate / adjacent-severity rank-reversal rate (\%). The response rate compares 100 original images with their maximum-severity degraded versions, with higher values indicating better sensitivity. The rank-reversal rate is calculated over 300 adjacent-severity comparisons, where a more severely degraded image being assigned a better score is counted as a reversal; ties are excluded. Lower rank-reversal rates are preferred. Polar blur, seam brightness discontinuity, seam misalignment, and JPEG compression are evaluated at four levels: original, mild, moderate, and severe. For local noise, the noise standard deviation is fixed at $\sigma=20$, while the affected spherical-cap radius increases from $5^\circ$ to $10^\circ$ and $20^\circ$. The response rate compares the original images with the $20^\circ$ degradation level. Each of the 100 images has at least one Random20 viewport covering the corrupted region.}}
\label{tab:quality}
{\setlength{\tabcolsep}{3pt}%
\renewcommand{\arraystretch}{1.08}%
\begin{tabular}{@{}>{\raggedright\arraybackslash}m{2.35cm}>{\centering\arraybackslash}m{2.15cm}*{5}{>{\centering\arraybackslash}m{2.12cm}}@{}}
\toprule
Evaluator & Input Protocol & Polar Blur (Response / Reversal) & Seam Brightness (Response / Reversal) & Seam Misalignment (Response / Reversal) & JPEG Compression (Response / Reversal) & Local Noise (Response / Reversal) \\
\midrule
Q-ReAlign-Lite-4B & Random20 & 99\% / 14.0\% & 92\% / 22.7\% & 95\% / 16.7\% & 100\% / 8.7\% & 100\% / 2.0\% \\
Q-Align & Random20 & 100\% / 12.3\% & 79\% / 23.7\% & 94\% / 16.0\% & 100\% / 26.0\% & 100\% / 0.3\% \\
NIQE & Random20 & 59\% / 40.0\% & 47\% / 53.0\% & 26\% / 61.0\% & 99\% / 37.7\% & 0\% / 94.3\% \\
BRISQUE & Random20 & 98\% / 2.3\% & 32\% / 59.3\% & 24\% / 66.0\% & 100\% / 29.0\% & 5\% / 93.0\% \\
Q-ReAlign-Lite-4B & Six Cubemap Faces & 100\% / 8.3\% & 78\% / 24.7\% & 95\% / 14.7\% & 100\% / 7.0\% & 98\% / 7.7\% \\
Q-ReAlign-Lite-4B & Two Horizontal ERP Sections & 92\% / 15.3\% & 59\% / 43.7\% & 66\% / 40.7\% & 81\% / 30.7\% & 96\% / 15.0\% \\
\bottomrule
\end{tabular}}
\end{table}

\paragraph{Aesthetic Preference: Evaluator Comparison Using Multi-rater Consensus}

Aesthetic evaluation focuses on overall visual appeal arising from composition, lighting, color, and visual organization. To compare the agreement between six automatic metrics and human preferences \citep{kirstain2023pickapic,wiles2025gecko}, five evaluators independently judge 50 pairs of panoramas generated by models A and B using identical prompts and random seeds, resulting in 250 judgments. The evaluators can rotate the viewing direction through an interactive panoramic interface and select A, B, equivalent, or unable to judge. Model identities, prompts, and automatic evaluation scores are hidden from the interface.

For each image pair, the consensus label is determined by the uniquely highest number of votes. A tie for the highest number of votes is labeled as equivalent, without requiring a majority threshold. The final consensus labels consist of 23 preferences for A, 17 preferences for B, and 10 equivalent pairs.

The strict match rate requires an evaluator's choice to exactly match the consensus label. The non-conflict rate considers all 10 pairs labeled as equivalent by the consensus to be compliant, while the remaining 40 pairs must agree with the consensus preference. Since all evaluators' votes contribute to the construction of the consensus labels, the human-evaluator results in Table~\ref{tab:aesthetic} measure agreement with the consensus labels rather than accuracy on an independent held-out human evaluation set.

\begin{table}[t]
\centering
\small
\caption{\textbf{Agreement rates of human evaluators and automatic aesthetic metrics with the consensus labels. Both agreement rates use 50 image pairs as the denominator. Six automatic metrics are evaluated on the same 100 images, comprising 800 horizontal viewports. The eight viewport scores are first averaged for each image, followed by pairwise comparison. The image with the higher score is considered preferred, while equal scores are treated as equivalent. HPSv3, HPSv3++, and the Qwen color-harmony subscore use the generation prompt as text input. Aesthetic Predictor v2.5 uses only the image, while Q-Align and Q-ReAlign-Lite use a fixed aesthetic-evaluation question.}}
\label{tab:aesthetic}
\begin{tabular}{lcc}
\toprule
Evaluator / Candidate & Non-conflict Agreement & Strict Match \\
\midrule
Human Evaluator 1 & 34/50 (68\%) & 24/50 (48\%) \\
Human Evaluator 2 & 38/50 (76\%) & 33/50 (66\%) \\
Human Evaluator 3 & 43/50 (86\%) & 34/50 (68\%) \\
Human Evaluator 4 & 32/50 (64\%) & 24/50 (48\%) \\
Human Evaluator 5 & 40/50 (80\%) & 34/50 (68\%) \\
HPSv3++ & 40/50 (80\%) & 30/50 (60\%) \\
HPSv3 & 37/50 (74\%) & 27/50 (54\%) \\
Aesthetic Predictor v2.5 & 33/50 (66\%) & 23/50 (46\%) \\
Qwen Color-harmony Subscore & 24/50 (48\%) & 15/50 (30\%) \\
Q-Align (Aesthetic Task) & 32/50 (64\%) & 22/50 (44\%) \\
Q-ReAlign-Lite (Aesthetic Task) & 32/50 (64\%) & 22/50 (44\%) \\
\bottomrule
\end{tabular}
\end{table}

HPSv3++ \citep{liu2026hpsv3pp} achieves non-conflict and strict-match rates of 80\% and 60\%, respectively, ranking first among the six automatic metrics. HPSv3 \citep{ma2025hpsv3} ranks second. Both metrics fall within the corresponding performance ranges of the five human evaluators. Therefore, we select HPSv3++ as the aesthetic-preference proxy for panoramic evaluation.

\paragraph{Seam Continuity: Metric Validation under Controlled Perturbations}

Seam anomalies in ERP images may appear as abrupt boundary discontinuities or broad, gradual color bands near the longitude seam. To investigate whether additional measurements are needed for broad-band anomalies, we compare Cyclic-DS, RGB-L1, and a candidate multi-scale broad-band metric, MS-Band. MS-Band divides the ERP image vertically into RGB column signals and compares smoothed differences at multiple scales, using regions away from the seam as references.

We apply three levels of boundary brightness discontinuity, vertical misalignment, and content mixing from different images to 25 real-world panoramas and 25 generated panoramas, producing 450 perturbed variants. The same interventions are also applied to the central regions of the images as positional controls.

Additionally, for the 50 source images and their three types of severely degraded variants, we flatten 8, 16, or 32 columns on each side of the longitude seam, producing 600 states in total. This experiment examines how texture removal affects the evaluation scores.

\begin{table}[t]
\centering
\small
\caption{\textbf{Seam-metric performance under controlled perturbations. "Degradation Response" counts the number of perturbed variants among 450 whose scores are higher than those of their corresponding original images. "Strictly Monotonic across Severity Levels" counts the number of sequences among 150 source-image $\times$ defect-type combinations in which the score increases at every degradation level. "Maximum Score Change under Central Intervention" reports the maximum absolute score difference between centrally perturbed images and their original counterparts across 450 pairs. "Score Decrease after Flattening" counts the number of 600 states whose scores are lower than those of their respective base images; higher values indicate more frequent score decreases.}}
\label{tab:seam}
{\setlength{\tabcolsep}{4pt}%
\renewcommand{\arraystretch}{1.08}%
\renewcommand{\tabularxcolumn}[1]{m{#1}}%
\begin{tabularx}{\textwidth}{@{}>{\raggedright\arraybackslash}X>{\centering\arraybackslash}m{2.45cm}>{\centering\arraybackslash}m{3.15cm}>{\centering\arraybackslash}m{3.45cm}>{\centering\arraybackslash}m{2.75cm}@{}}
\toprule
Metric & Degradation Response & Strictly Monotonic across Severity Levels & Maximum Score Change under Central Intervention & Score Decrease after Flattening \\
\midrule
Cyclic-DS & 450/450 & 150/150 & 0.0000 & 600/600 \\
RGB-L1 & 450/450 & 150/150 & 0.0000 & 600/600 \\
MS-Band (Multi-scale Broad-band Candidate) & 348/450 & 93/150 & 1.1553 & 518/600 \\
\bottomrule
\end{tabularx}}
\end{table}

Cyclic-DS and RGB-L1 respond to all boundary perturbations and increase strictly with degradation severity, while central interventions have no effect on their scores. MS-Band exhibits weaker degradation sensitivity and ranking consistency, and is affected by central interventions.

After flattening, Cyclic-DS and RGB-L1 produce lower scores in all 600 states, while MS-Band produces lower scores in 518 states. This indicates that removing texture variations can also reduce seam scores; therefore, a lower score does not necessarily imply improved visual quality in the seam region.

In the broad-band experiments, MS-Band also responds to natural shadows, illumination gradients, and vertical structures. In some cases, weaker artificial degradations counteract the original responses and cause the scores to decrease. Therefore, MS-Band is excluded from the final evaluation suite. Cyclic-DS is adopted as the primary seam-continuity metric, with RGB-L1 as the auxiliary metric.

\subsubsection{Generation Distribution Metrics}

\paragraph{Cross-seed Diversity: Representation Comparison and Panorama-level Aggregation}

To distinguish content variations from interference caused by orientation and image-quality changes, we conduct controlled comparisons using Random20 on 800 panoramas generated by two models with the same 100 prompts and four random seeds.

\textbf{Representation Comparison.} Following \Cref{sec:metrics}, we aggregate DINOv2-base CLS features \citep{oquab2023dinov2} and Inception-v3 class probabilities. For DINOv2, viewport features are averaged and then $\ell_2$-normalized. For Inception-v3, viewport class probabilities are averaged. We subsequently calculate the mean cosine distance and Panorama IS, respectively. Panorama IS follows the Inception Score \citep{salimans2016is}.

The two metrics produce inconsistent rankings of the model-level averages, indicating that continuous visual representations and categorical probability distributions respond differently to generation variations. Therefore, both metrics are reported independently.

\textbf{Panorama-level Aggregation.} We apply horizontal cyclic shifts to the same panoramas. Computing diversity independently for each viewport may incorrectly attribute changes in viewport content caused by shifts in the longitude origin to generation diversity.

Compared with per-viewport computation, aggregating viewport representations at the panorama level before metric calculation reduces orientation-induced responses by approximately 90\% for DINOv2 distance and 88\% for IS, using IS - 1 as the response measure. After controlling for image counts and random-seed composition, cross-prompt responses of both metrics are higher than their corresponding same-prompt responses across all tested groups. These results indicate that panorama-level aggregation reduces orientation interference while preserving content-discrimination capability.

\textbf{Image-quality Perturbations.} We further apply noise, blur, compression, brightness changes, and seam misalignment to panoramic images. Except for blur, the responses of both metrics to these perturbations are less than 10\% of the actual cross-seed responses. Blur has the largest impact, but its response remains substantially lower than that caused by actual cross-seed generation variations.

Based on these controlled comparisons, the final evaluation first aggregates the features or class probabilities of Random20 viewports at the panorama level, and then calculates DINOv2 distance and Panorama IS independently.

\paragraph{Real-world Distribution Comparison: Polar-region Adaptation and Representation Stability}

\begin{figure}[t]
\centering
\includegraphics[width=\textwidth]{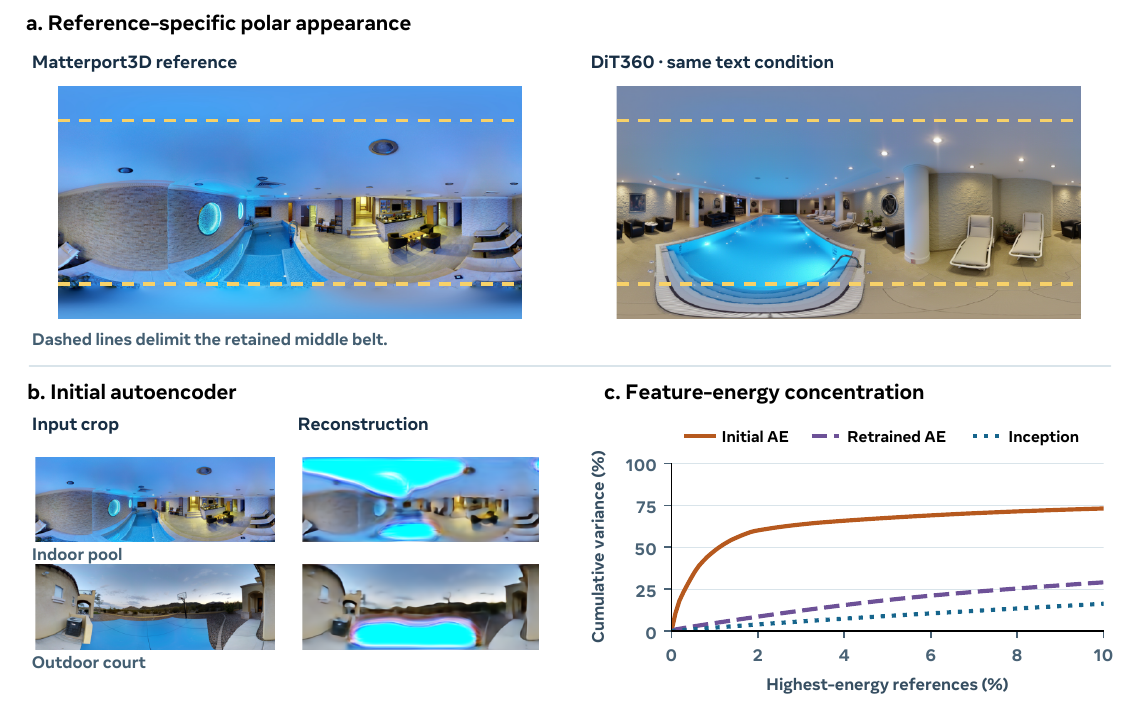}
\caption{\textbf{Polar-region discrepancies in reference data and AE representation diagnosis. (a) Polar-region differences between reference and generated panoramas, with dashed lines indicating the retained cropping region; (b) AE reconstructions of representative high-impact samples using the initial model; (c) cumulative variance contributions of the top 10\% of reference samples ranked by centered feature energy under different representations.}}
\label{fig:polar}
\end{figure}

\textbf{Polar-region Adaptation.} The Matterport3D \citep{chang2017matterport3d} reference panoramas contain blur in their upper and lower polar regions, whereas the generated images do not exhibit the same preprocessing artifacts (Figure~\ref{fig:polar}(a)). To reduce the influence of this discrepancy, we restrict the evaluation to non-polar regions and compare two approaches: cropping the central region of ERP images and training an autoencoder (AE) to calculate the Fr\'echet distance using latent features (FAED), or extracting horizontal perspective viewports and calculating FID using pretrained Inception features \citep{heusel2017fid}.

\textbf{AE Representation Diagnosis.} We rank reference samples according to their individual influence on evaluation results and select high-impact samples. Using the same ERP cropping regions, we compare the variance contributions of the same samples under different feature representations.

Samples accounting for only 2.75\% of the reference set contribute 55.84\% of the total variance in the initial AE feature representation, compared with only 3.96\% in the Inception feature representation. After synchronously removing the corresponding text-associated samples from each source, the model ranking based on FAED is reversed, whereas the ranking based on Inception feature-distribution distance remains unchanged. In addition, AE reconstructions of some samples exhibit excessive color saturation and loss of visual details (Figure~\ref{fig:polar}(b)).

To address the inconsistency between the initial AE training resolution and the actual evaluation resolution, we retrain the AE at the actual evaluation resolution of $1440\times512$. This reduces the variance contribution of the same reference samples to 6.96\% (Figure~\ref{fig:polar}(c)). However, in cross-model comparisons, 11 high-impact samples still contribute 16.92\% of the total feature variance in the corresponding generated image collections. After synchronously removing the corresponding text-associated samples, the FAED ranking is reversed again, whereas three random removals of the same number of samples do not change the ranking.

These results indicate that retraining mitigates variance concentration, but the distribution-distance ranking obtained using the current AE representation remains sensitive to a small number of high-impact samples.

\textbf{Horizontal-view FID.} We adopt Horizon8 (\Cref{sec:inputs}) and aggregate the 2,048-dimensional Inception features from all viewports to calculate FID. On matched subsets containing 128, 256, and 546 panoramas, the model rankings remain consistent with the full-set evaluation across all nine experiments, demonstrating ranking stability under the tested subset sizes and compositions.

Therefore, the final evaluation uses a fixed set of 1,092 real-world reference panoramas and an equal number of generated panoramas, adopting Horizon8-FID to compare their feature distributions within the horizontal field of view.

\section{Extended Generation Capabilities}

\begin{figure}[t]
\centering
\includegraphics[width=\textwidth]{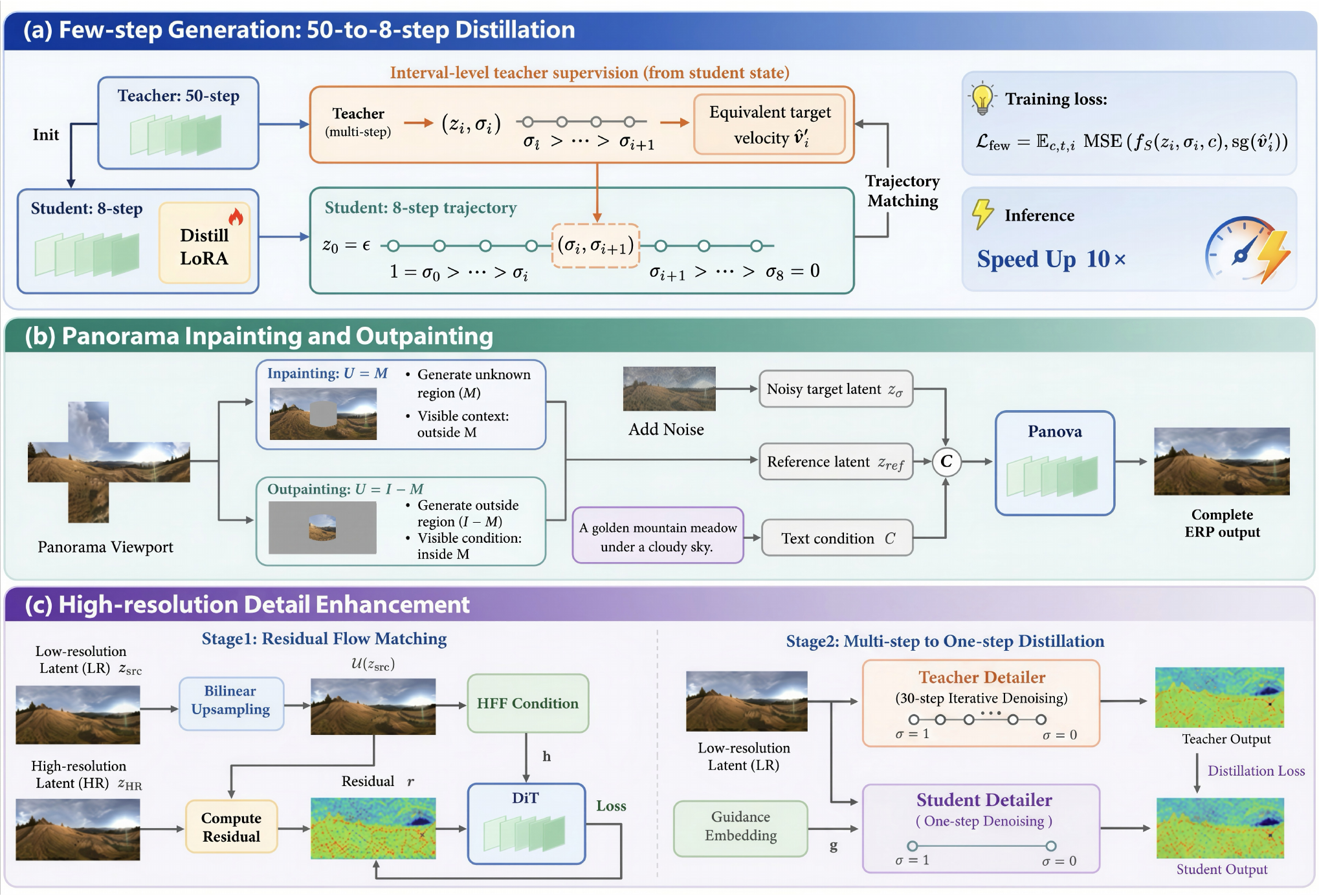}
\caption{\textbf{Extended generation capabilities: 50-to-8-step distillation, panorama inpainting and outpainting, and high-resolution detail enhancement.}}
\label{fig:extend}
\end{figure}

\Cref{sec:posttrain} established the Panova generation model for full ERP panoramas and incorporated spherical geometric constraints and local detail modeling into the post-training process. In practical applications, interactive previews require shorter sampling processes, creative editing based on existing scenes requires support for panorama inpainting and outpainting, and immersive viewing requires local textures to be rendered at higher output resolutions. To address these requirements, we further extend the existing panoramic model through few-step distillation, image-conditioned panoramic editing, and single-step high-resolution detail enhancement using a dedicated Detailer. These extensions enable 8-step text-to-image generation, panorama inpainting and outpainting, and high-resolution detail enhancement. An overview of these extended generation capabilities is provided in Figure~\ref{fig:extend}.

\subsection{Few-step Generation: 50-to-8-step Distillation}

Panova's standard panoramic generation uses 50 denoising steps, leaving room for further reductions in inference cost. To this end, we draw on the On-Policy Distillation (OPD) method implemented by DiffSynth-Studio for FLUX.2, compressing the 50-step generation process into 8 steps. Unlike \Cref{sec:sropd}, which transfers visual priors from the original pretrained model, this section uses the Panova model after panoramic post-training as the teacher. Through interval-level multi-step supervision, the student learns to preserve the original panoramic generation capabilities with fewer denoising steps.

\textbf{On-policy Distillation Framework.} We adopt the Panova model after 4K joint post-training in \Cref{sec:joint} as the teacher. The teacher and student share the frozen FLUX.2-klein-base-9B backbone, the main panorama LoRA, and Sphere-aware Detail LoRA. The student additionally introduces a distillation LoRA with both rank and scaling factor set to 32 ($r=\alpha=32$). The student and teacher forward passes are implemented by enabling or disabling this branch, respectively. The additional branch uses zero-residual initialization. During training, the pretrained backbone and the two existing panoramic LoRA branches remain frozen, and only the distillation LoRA parameters are optimized.

Unlike constructing distillation samples from noised real-image states or pre-generated teacher trajectories, we perform online distillation along the student's own few-step generation trajectory. The student adopts an 8-step Euler schedule:

\begin{equation*}
1=\sigma_0>\sigma_1>\cdots>\sigma_8=0.
\end{equation*}

Given a text condition $c$ and initial Gaussian noise $\mathbf{z}_0=\boldsymbol{\epsilon}\sim\mathcal{N}(\mathbf{0},\mathbf{I})$, the student performs a complete sampling process without gradient computation using CFG 1.0, generating a sequence of latent states:

\begin{equation}
\mathbf{z}_{i+1}
=
\mathbf{z}_i+
(\sigma_{i+1}-\sigma_i)
f_S(\mathbf{z}_i,\sigma_i,c),
\qquad i=0,\ldots,7.
\tag{20}
\end{equation}

Here, $f_S$ denotes the student's velocity prediction function. In each distillation training iteration, one interval index $i$ is uniformly sampled from the eight denoising intervals, and the student state reached at the beginning of that interval, $(\mathbf{z}_i,\sigma_i)$, is used to construct teacher supervision.

\textbf{Interval-level Teacher Supervision.} Since the teacher adopts a 50-step schedule while the student uses only an 8-step schedule, their denoising nodes generally do not coincide. To align teacher supervision with the endpoint of the student's single-step update, the teacher starts from the same student latent state and predicts velocities at the interval's starting point and at teacher time nodes strictly inside the interval. The latent state is then advanced through multiple Euler updates. The teacher uses CFG 4.0 at each substep.

Let $\mathbf{z}_{\mathrm{T},0}^{(i)}$ denote the latent state obtained by extrapolating the teacher's final velocity prediction to zero noise, and let $\mathbf{v}_{\mathrm{T,last}}^{(i)}$ denote the final teacher velocity prediction. Using this velocity to align the endpoint along the final Euler segment, the teacher latent state corresponding to the endpoint of the student's interval is obtained as:

\begin{equation*}
\widehat{\mathbf{z}}_{\mathrm{T},i+1}
=
\mathbf{z}_{\mathrm{T},0}^{(i)}
+
\sigma_{i+1}\mathbf{v}_{\mathrm{T,last}}^{(i)}.
\end{equation*}

Accordingly, the cumulative teacher displacement over the entire interval is converted into an equivalent target velocity for the student's single-step update:

\begin{equation}
\mathbf{v}_i^\star
=
\frac{
\widehat{\mathbf{z}}_{\mathrm{T},i+1}-\mathbf{z}_i
}{
\sigma_{i+1}-\sigma_i
}.
\tag{21}
\end{equation}

The student then performs a new conditional forward pass with gradients enabled at the interval's starting point, predicts the velocity using CFG 1.0, and regresses toward the equivalent target velocity constructed by the teacher. The distillation objective is defined as:

\begin{equation}
\mathcal{L}_{\mathrm{few}}
=
\mathbb{E}_{c,\boldsymbol{\epsilon},i}
\left[
\operatorname{MSE}
\left(
f_S(\mathbf{z}_i,\sigma_i,c),
\operatorname{sg}(\mathbf{v}_i^\star)
\right)
\right].
\tag{22}
\end{equation}

Here, $\operatorname{sg}(\cdot)$ denotes the stop-gradient operation, and MSE is averaged over all elements of the latent-space velocity tensor. This objective enables the student to approximate the teacher's multi-step update over the corresponding interval through a single-step velocity prediction, with distillation supervision applied directly to latent states visited along the student's own generation trajectory.

During inference, the distillation LoRA is loaded together with the existing panoramic LoRA branches to generate a complete ERP panorama using 8-step sampling. Panova's spherical positional encoding and circular VAE decoding mechanisms are retained.

\subsection{Panorama Inpainting and Outpainting}

To support panoramic creation based on existing scene content, we extend Panova from text-to-panorama generation to panorama inpainting and outpainting. Drawing on the panoramic completion method of Canvas360 \citep{feng2026canvas360}, training uses partially visible ERP images as conditions and complete ERP images as generation targets. Two editing tasks are constructed using complementary region masks and incorporated into a unified multi-task training framework.

\textbf{Unified Panorama Editing.} For each editing sample, one of the four horizontal cubemap faces---front, right, rear, and left---is uniformly selected at random. Its spherical coverage is mapped onto the ERP plane to construct a binary mask $\mathbf{M}$, where the selected viewport corresponds to values of 1 and all remaining regions correspond to values of 0. Let $\mathbf{U}$ denote the mask of the region to be generated. The two tasks are unified as:

\begin{equation}
\mathbf{U}=
\begin{cases}
\mathbf{M}, & \text{Inpainting},\\
\mathbf{1}-\mathbf{M}, & \text{Outpainting}.
\end{cases}
\tag{23}
\end{equation}

A mask value of 1 indicates a region to be generated. Inpainting uses the visible regions outside the selected viewport to complete that viewport, whereas Outpainting uses the selected viewport as the visible condition to generate the remaining panoramic regions. Both tasks use a complete $2:1$ ERP as the output target. During training, T2I, Inpainting, and Outpainting tasks are sampled at probabilities of 40\%, 30\%, and 30\%, respectively, at each optimization step. For editing samples, the horizontal cubemap face is selected independently and uniformly at random.

\textbf{Reference Image Conditioning.} Let $\mathbf{I}$ denote the complete ERP image. According to the region-to-be-generated mask $\mathbf{U}$, the known region and the region to be generated are defined as $\mathbf{K}=\mathbf{1}-\mathbf{U}$ and $\mathbf{G}=\mathbf{U}$, respectively. The reference image retains only the known region, while all other positions are filled with a fixed gray value $\boldsymbol{\rho}=(128,128,128)$:

\begin{equation}
\mathbf{I}_{\mathrm{ref}}
=
\mathbf{K}\odot\mathbf{I}
+
\mathbf{G}\odot\boldsymbol{\rho}.
\tag{24}
\end{equation}

Here, $\odot$ denotes element-wise multiplication, and $\mathbf{I}_{\mathrm{ref}}$ is the constructed reference image. Gray-value filling is first performed in pixel space so that the reference image contains only the original image content from the known region. The complete target image and reference image are then encoded separately using the circular VAE. The target latent is noised following the Flow Matching path defined in \Cref{sec:projobj}, while the reference latent remains unnoised. Subsequently, the two sets of image tokens are concatenated along the sequence dimension, and the first axis $T$ of the image positional IDs is used to distinguish the target and reference images.

Let $\mathbf z_\sigma$ and $\mathbf z_{\mathrm{ref}}$ denote the noised target latent and unnoised reference latent, respectively, $\sigma$ the current noise level, $c$ the text condition, and $\Vert$ concatenation along the sequence dimension. Using the velocity prediction function defined in \Cref{sec:projobj}, the target and reference image tokens are concatenated and fed into the model, producing velocity predictions corresponding to the target image tokens:

\begin{equation}
\widehat{\mathbf v}_{\mathrm{tgt}}
=
\left[
f_{\theta,\phi}
\left(
[\mathbf z_\sigma\Vert\mathbf z_{\mathrm{ref}}],
\sigma,c
\right)
\right]_{\mathrm{tgt}}.
\tag{25}
\end{equation}

Here, $f_{\theta,\phi}$ denotes the velocity prediction function composed of the frozen pretrained Transformer with parameters $\theta$ and trainable LoRA parameters $\phi$. The subscript $\mathrm{tgt}$ indicates that only the velocity predictions corresponding to the target image tokens are extracted from the model output, while the reference image tokens participate in the joint computation as conditioning inputs.

\textbf{Training Objective.} The proportions of known and generated regions differ substantially between Inpainting and Outpainting. Directly averaging prediction errors over the complete ERP effectively assigns loss weights according to the number of tokens in each region, causing the larger region to contribute more heavily to the total loss. To address this issue, we separately calculate the average Flow Matching loss within the known region and the region to be generated, and aggregate them with equal weights to provide balanced training supervision for both regions. For the T2I task, the Flow Matching, Yaw Loss, and Cube Loss defined in \Cref{sec:projobj} are retained.

During inference, the complete target latent is initialized from Gaussian noise, and a complete ERP panorama is generated under the reference-image condition.

\subsection{High-resolution Detail Enhancement}
\label{sec:detailer}

To enhance local textures and edge representations in high-resolution panoramas, we introduce a Detailer based on Steppe-Flux.2 \citep{steppe2026}. Given an existing high-resolution ERP panorama as a structural condition, the method generates complementary high-resolution details through latent-space residual generation.

\textbf{Detailer Architecture and Residual Modeling.} We adopt the FluxUpscalerTransformer provided by Steppe-Flux.2 \citep{steppe2026} as the main Detailer architecture. The model extracts low-resolution latent features through a SourceEncoder and uses a window-attention Transformer to predict the residual velocity field. Meanwhile, a High-Frequency Feature (HFF) is introduced as an additional condition. HFF is computed based on the Immerkaer high-frequency response \citep{immerkaer1996fast} to characterize the detail richness of the target image, and participates in network modulation through conditional embedding.

Let $\mathbf{z}_{\mathrm{src}}$ and $\mathbf{z}_{\mathrm{HR}}$ denote the latents corresponding to the low-resolution input and high-resolution target, respectively. Let $\mathcal{U}(\cdot)$ denote bilinear upsampling and $s_{\mathrm{res}}$ the residual normalization scale. The high-resolution generation target is represented as a normalized residual:

\begin{equation}
\mathbf{r}
=
\frac{
\mathbf{z}_{\mathrm{HR}}
-
\mathcal{U}(\mathbf{z}_{\mathrm{src}})
}{
s_{\mathrm{res}}
}.
\tag{26}
\end{equation}

This representation enables the model to focus on learning the high-frequency details missing from the upsampled result. Panoramic latents are encoded using a circular VAE. During encoding, circular padding is applied at the left and right image boundaries, and the corresponding latent columns are cropped after encoding so that the padded regions are not fed into the Transformer.

\textbf{Multi-step Residual Flow Matching.} Stage 1 trains a multi-step Detailer using Residual Flow Matching. Corresponding low-resolution inputs are constructed through downsampling and degradation. Linear noising is applied to the normalized residual to obtain intermediate states and their velocity supervision targets:

\begin{equation*}
\mathbf{r}_{\sigma}
=
(1-\sigma)\mathbf{r}
+
\sigma\boldsymbol{\epsilon},
\qquad
\mathbf{v}^{\star}
=
\boldsymbol{\epsilon}-\mathbf{r},
\end{equation*}

where $\sigma$ denotes the noise level and $\boldsymbol{\epsilon}$ denotes Gaussian noise. The Detailer takes the noised residual as input, with the low-resolution latent and HFF as conditions, and predicts the residual velocity. It is optimized using the mean squared error:

\begin{equation}
\mathcal{L}_{\mathrm{RF}}
=
\mathbb{E}
\left[
\operatorname{MSE}
\left(
f_{\theta}
\left(
\mathbf{r}_{\sigma},
\sigma,
\mathbf{z}_{\mathrm{src}},
h
\right),
\mathbf{v}^{\star}
\right)
\right].
\tag{27}
\end{equation}

Here, $f_{\theta}$ denotes the velocity prediction function of the Detailer, and $h$ denotes the HFF condition. Through multi-step denoising, the model progressively generates high-resolution detail residuals.

\textbf{One-step Detailer Distillation.} To reduce inference cost, we further perform one-step distillation based on the multi-step model obtained in Stage 1. The Teacher uses 30-step Euler sampling together with Classifier-free Guidance (CFG) to generate high-resolution results. The Student is initialized from the Teacher and additionally incorporates a guidance embedding, whose final layer is initialized to zero. During training, the Teacher and Student use the same low-resolution input and initial noise. The Student is fixed at $\sigma=1$ and directly learns the Teacher's final generated result, rather than fitting its intermediate denoising trajectory.

Let $\mathbf{z}_{\mathrm{T}}$ denote the high-resolution latent generated by the Teacher. The corresponding normalized residual and target velocity are:

\begin{equation*}
\mathbf{r}_{\mathrm{T}}
=
\frac{
\mathbf{z}_{\mathrm{T}}
-
\mathcal{U}(\mathbf{z}_{\mathrm{src}})
}{
s_{\mathrm{res}}
},
\qquad
\mathbf{v}_{\mathrm{T}}^{\star}
=
\boldsymbol{\epsilon}-\mathbf{r}_{\mathrm{T}}.
\end{equation*}

The Student regresses toward the Teacher's target velocity at the fixed noise level, with the distillation loss defined as:

\begin{equation}
\mathcal{L}_{\mathrm{distill}}
=
\mathbb{E}
\left[
\operatorname{MSE}
\left(
f_{\mathrm{S}}
\left(
\boldsymbol{\epsilon},
1,
\mathbf{z}_{\mathrm{src}},
h,
g
\right),
\operatorname{sg}
\left(
\mathbf{v}_{\mathrm{T}}^{\star}
\right)
\right)
\right].
\tag{28}
\end{equation}

Here, $f_{\mathrm{S}}$ denotes the Student's velocity prediction function, $g$ denotes the guidance condition, and $\operatorname{sg}(\cdot)$ denotes the stop-gradient operation. This process compresses the Teacher's multi-step residual generation process into a single-step prediction by the Student.

During inference, the Student performs a single velocity prediction at $\sigma=1$ and obtains the final high-resolution latent through a single Euler update:

\begin{equation}
\widehat{\mathbf{z}}_{\mathrm{HR}}
=
\mathcal{U}(\mathbf{z}_{\mathrm{src}})
+
s_{\mathrm{res}}
\left[
\boldsymbol{\epsilon}
-
f_{\mathrm{S}}
\left(
\boldsymbol{\epsilon},
1,
\mathbf{z}_{\mathrm{src}},
h,
g
\right)
\right].
\tag{29}
\end{equation}

\section{Experiments}

\subsection{Panobench Evaluation}

\subsubsection{Implementation Details and Comparison Settings}
\label{sec:exp-impl}

\textbf{Panova.} Panova is built upon the pretrained FLUX.2-klein-base-9B model. With the pretrained Transformer, VAE, and text encoder frozen, two groups of adaptation parameters are trained: the main panorama LoRA (rank=64, $\alpha$=64) and Sphere-aware Detail LoRA (rank=16, $\alpha$=16), with a dropout rate of 0.05 for both. The modulation rate parameter in Noise-aware Detail Modulation is set to $\tau_D=0.08$. In addition, Step- and Region-aware On-Policy Distillation (SR-OPD) is incorporated during training. Its activation probability increases linearly with training iterations, from 0 to 0.10, corresponding to an expected activation rate of approximately 5\% over the entire training process. The spatial protection scales for the seam and polar regions in SR-OPD are defined as:

\begin{equation*}
b_s(\sigma)=1+4\sigma^2,\qquad
b_p(\sigma)=1.5+4.5\sigma^2
\end{equation*}

That is, $b_s^{\min}=1$, $b_s^{\max}=5$, $b_p^{\min}=1.5$, and $b_p^{\max}=6$.

The model adopts a progressive multi-resolution training strategy, proceeding through 1K, 2K, 4K, and 8K resolution stages, corresponding to ERP image resolutions of 1024$\times$512, 2048$\times$1024, 4096$\times$2048, and 8192$\times$4096, respectively. Except for the 1K stage, subsequent training stages adopt mixed-resolution sampling, retaining lower-resolution samples while training at the current resolution. For example, during the 4K training stage, the sampling proportions for 1K, 2K, and 4K resolutions are 20\%, 20\%, and 60\%, respectively. The training data consist of the one-million-image Panova 1.0 panorama dataset constructed in \Cref{sec:data}, together with the Matterport3D panoramic training set \citep{chang2017matterport3d}. Training is performed in parallel on 32 H200 GPUs with a global batch size of 128. AdamW is used as the optimizer with a learning rate of $4\times10^{-5}$. BF16 mixed precision is adopted, and the model is trained for one epoch.

During inference, the same set of trained weights supports panoramic image generation at 1K, 2K, 4K, and 8K resolutions by adjusting the latent-space dimensions. The main experiments consistently use the native 4K ERP resolution (4096$\times$2048), with 50-step Euler sampling and Classifier-Free Guidance (CFG) set to 4.0.

\textbf{Comparison Methods.} To comprehensively evaluate Panova's panoramic generation capabilities, we select the panorama generation pipeline of HunyuanWorld-1.0 \citep{hunyuan2025world}, DiT360 \citep{feng2026dit360}, PAR \citep{wang2025par}, SMGD \citep{sun2025smgd}, and Text2PanoImage from Matrix3D \citep{yang2025matrix3d} as comparison methods. All comparison methods use their respective publicly available pretrained models and default inference configurations to generate results.

\textbf{Evaluation Protocol.} All methods are evaluated on the same Panobench test tasks and prompts. Considering that different methods may have different native generation resolutions and output formats, we do not enforce a unified generation resolution across models. Instead, during metric computation, all generated results are processed strictly according to the evaluation protocols defined in \Cref{sec:panobench}, including necessary resolution adjustments, viewport extraction, and crop-size alignment, ensuring that different methods are compared under the same observation ranges and input dimensions.

\subsubsection{Quantitative Comparison}
\label{sec:quant}

\begin{table}[t]
\centering
\small
\caption{\textbf{Quantitative comparison on Panobench against HunyuanWorld, DiT360, PAR, SMGD, and Matrix3D.}}
\label{tab:main}
\resizebox{\textwidth}{!}{%
\begin{tabular}{lccccccc}
\toprule
Evaluation Objective & Metric (Direction) & HunyuanWorld & DiT360 & PAR & SMGD & Matrix3D & Panova \\
\midrule
Global text-image alignment & Qwen-T-ERP $\uparrow$ & 0.6914 & 0.7033 & 0.7061 & 0.3542 & 0.6845 & \textbf{0.7394} \\
Spherical continuity & G1 Cyclic-DS $\downarrow$ & 0.8706 & 2.2666 & \textbf{0.6807} & 0.6989 & 0.8682 & 0.8337 \\
Spherical continuity & G2 RGB-L1 $\downarrow$ & 0.0222 & 0.0593 & \textbf{0.0152} & 0.0196 & 0.0227 & 0.0225 \\
Target style adherence & Style Control $\uparrow$ & 42.06 & 58.01 & 12.48 & 0 & 24.24 & \textbf{85.40} \\
Visual quality & Q-ReAlign-Lite $\uparrow$ & 0.9066 & 0.8764 & 0.5403 & 0.5153 & 0.6526 & \textbf{0.9183} \\
Visual quality & Q-Align $\uparrow$ & 4.4238 & 4.3361 & 2.6319 & 2.5838 & 3.1615 & \textbf{4.5413} \\
Aesthetic performance & HPSv3++ $\uparrow$ & 12.4545 & 12.5686 & 5.1918 & 4.2155 & 10.1507 & \textbf{12.5789} \\
Cross-seed diversity & DINO $\uparrow$ & 0.2357 & 0.2139 & 0.1271 & 0.2441 & 0.2249 & 0.1425 \\
Cross-seed diversity & IS $\uparrow$ & 1.3008 & 1.2655 & 1.2325 & \textbf{1.3452} & 1.2705 & 1.2207 \\
Real-image distribution similarity & Horizon8-FID $\downarrow$ & 41.97 & \textbf{17.37} & 17.63 & 22.54 & 17.57 & 24.21 \\
Fine-grained instruction following & VQA $\uparrow$ & 87.71\% & 90.48\% & 90.71\% & 49.87\% & 85.13\% & \textbf{92.63\%} \\
\bottomrule
\end{tabular}
}
\end{table}

Table~\ref{tab:main} presents a quantitative comparison of Panova against HunyuanWorld-1.0, DiT360, PAR, SMGD, and Matrix3D (Text2PanoImage) across the complete Panobench benchmark. The evaluation covers global text-image alignment, spherical boundary continuity, style adherence, visual quality, aesthetic performance, cross-seed diversity, similarity to real-image distributions, and fine-grained instruction following. Overall, Panova achieves leading performance across multiple dimensions, including semantic understanding and instruction following, visual quality and aesthetic performance, and target style control, while maintaining competitive spherical continuity, demonstrating balanced and strong overall performance.

\textbf{Text Alignment and Fine-grained Instruction Following.} In terms of global text-image alignment, Panova achieves a Qwen-T-ERP score of 0.7394 (corresponding to Qwen3-VL-Embedding in \Cref{sec:panobench}), the highest among all comparison methods, indicating strong overall semantic consistency between generated results and text descriptions. For fine-grained instruction following, Panova achieves a VQA accuracy of 92.63\%, also ranking first. These results demonstrate that the model can not only understand global scene semantics but also effectively follow fine-grained textual constraints concerning object attributes, scene content, and spatial relationships.

\textbf{Visual Quality and Aesthetic Performance.} In terms of visual quality, Panova achieves Q-ReAlign-Lite and Q-Align scores of 0.9183 and 4.5413, respectively, both the highest among all comparison methods. For aesthetic evaluation, its HPSv3++ score reaches 12.5789, also ranking first and slightly exceeding DiT360 (12.5686). These results indicate that Panova can generate panoramas with high visual quality and aesthetic performance while maintaining strong semantic alignment.

\textbf{Target Style Adherence.} Panova achieves a Style Control score of 85.40, substantially higher than DiT360 (58.01) and all other comparison methods, demonstrating strong text-conditioned style control. This indicates that the model can not only generate panoramic content consistent with scene semantics but also effectively adjust the overall visual appearance of a scene according to text-specified style requirements.

\textbf{Spherical Boundary Continuity.} In terms of longitude seam continuity, Panova achieves G1 Cyclic-DS and G2 RGB-L1 scores of 0.8337 and 0.0225, ranking third and fourth, respectively, among the six methods and maintaining competitive overall performance. To further analyze the internal gradient characteristics of the generated content, we measure the mean absolute gradient response over the remaining 1020 columns and all 512 rows after excluding the seam region, using the same 1024$\times$512 canvas and horizontal Scharr operator as G1. The internal Scharr responses of PAR, SMGD, HunyuanWorld, DiT360, and Matrix3D are 0.3328, 0.3784, 0.3668, 0.4123, and 0.4194, respectively, while Panova achieves 0.4386, the highest among all six methods. This indicates stronger internal edge and gradient responses in its non-seam regions. Combined with the seam visualizations in the following section, Panova exhibits no obvious boundary discontinuities, abrupt color differences, or structural misalignments in the presented indoor and natural scenes. The seams are visually imperceptible in these examples and do not introduce noticeable interference with continuous panoramic viewing or downstream immersive browsing.

\textbf{Similarity to Real-image Distributions.} On the Horizon8-FID metric, Panova achieves a score of 24.21, outperforming HunyuanWorld-1.0 (41.97) but remaining higher than the other four comparison methods. It is worth noting that this metric uses real captured panoramas from the Matterport3D test set as the reference collection to measure the similarity between generated results and the real-scene distribution of this dataset. Methods such as DiT360 and PAR, which achieve better FID scores, use Matterport3D \citep{chang2017matterport3d} as a core training data source. In contrast, Panova is primarily trained on the million-scale multi-source panorama dataset constructed in \Cref{sec:data}, with Matterport3D accounting for only a very small proportion of the overall training data. Therefore, differences in training data distributions also affect the degree of matching with the Matterport3D reference collection.

\textbf{Cross-seed Generation Diversity.} In terms of cross-seed diversity, Panova still has room for improvement in stochastic generation diversity under the same text condition. However, as illustrated by the multi-seed visualizations in the following section, Panova can still generate panoramic results with different scene layouts, object compositions, and visual appearances under different random seeds, demonstrating a certain degree of scene generation diversity. Furthermore, Panova's strong text adherence also enables more precise control over scene content, spatial layout, and visual attributes through more detailed text descriptions, allowing different scene variants to be generated according to specific requirements.

Overall, Panova achieves comprehensive advantages in core dimensions, including global semantic alignment, fine-grained instruction following, visual quality, aesthetic performance, and style control, while maintaining competitive spherical boundary continuity. Further improvements remain possible in matching specific real-world data distributions and enhancing stochastic diversity across seeds. The overall results demonstrate that Panova achieves a favorable balance across multiple dimensions of panoramic generation capability.

\subsubsection{Qualitative Comparison}

\begin{figure}[t]
\centering
\includegraphics[width=\textwidth]{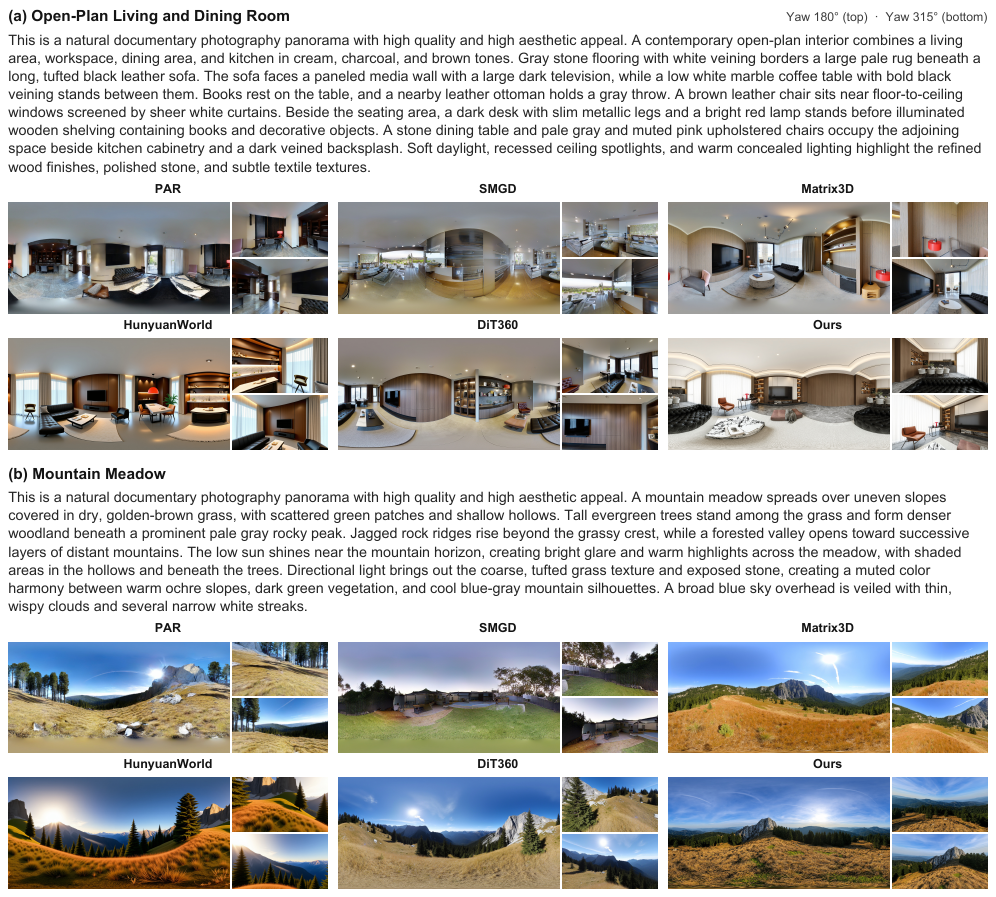}
\caption{\textbf{Qualitative comparison of visual quality and aesthetics on an indoor living and dining scene and a mountain meadow.}}
\label{fig:qual-quality}
\end{figure}

\begin{figure}[t]
\centering
\includegraphics[width=\textwidth]{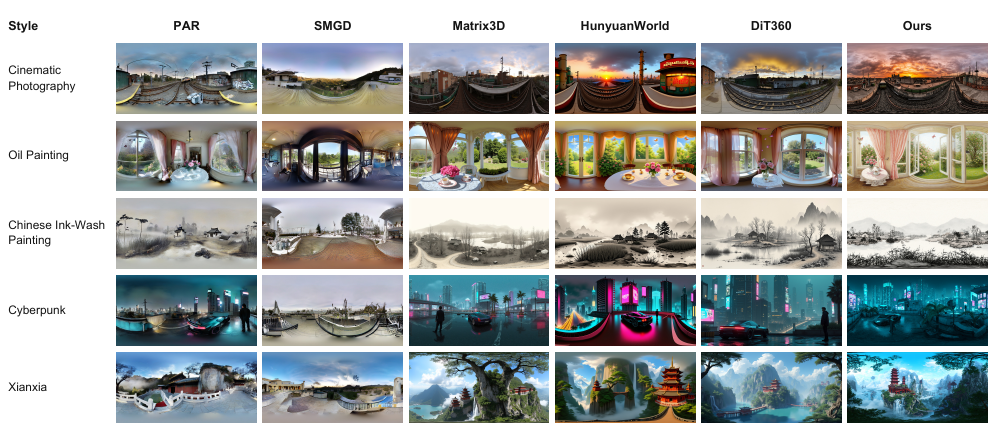}
\caption{\textbf{Qualitative comparison of style control under cinematic photography, oil painting, Chinese ink painting, cyberpunk, and xianxia.}}
\label{fig:qual-style}
\end{figure}

\begin{figure}[t]
\centering
\includegraphics[width=\textwidth]{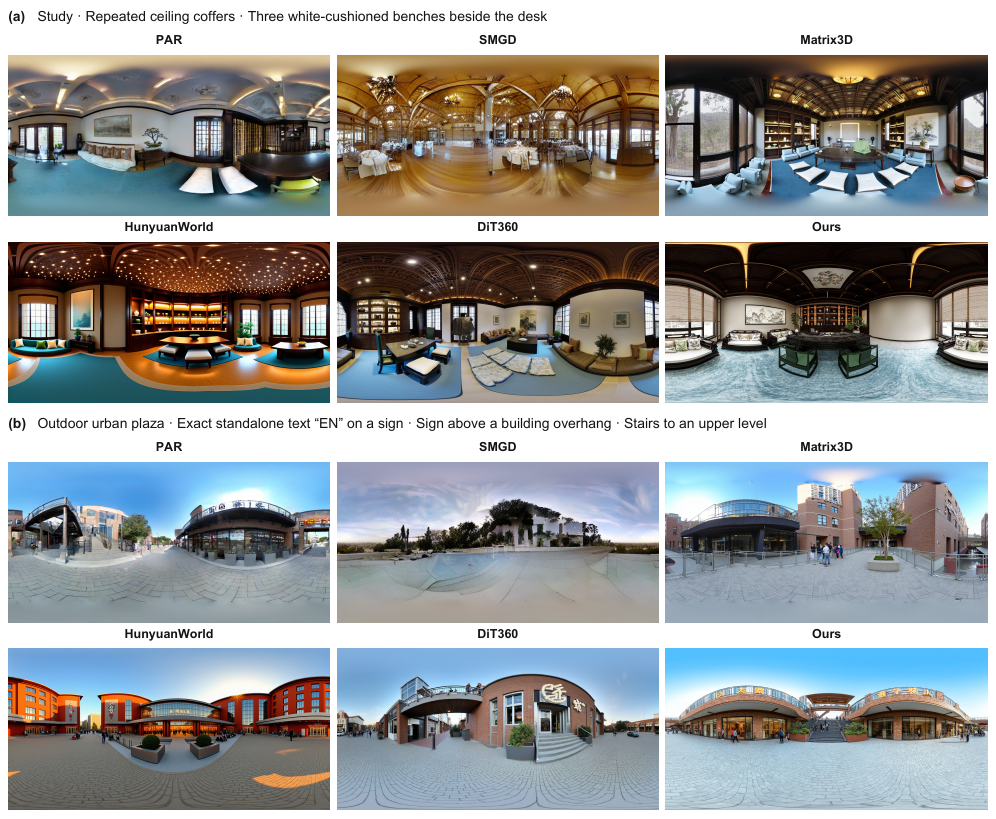}
\caption{\textbf{Qualitative comparison of fine-grained instruction following on the Study and Outdoor Urban Plaza cases.}}
\label{fig:qual-text}
\end{figure}

\begin{figure}[t]
\centering
\includegraphics[width=\textwidth]{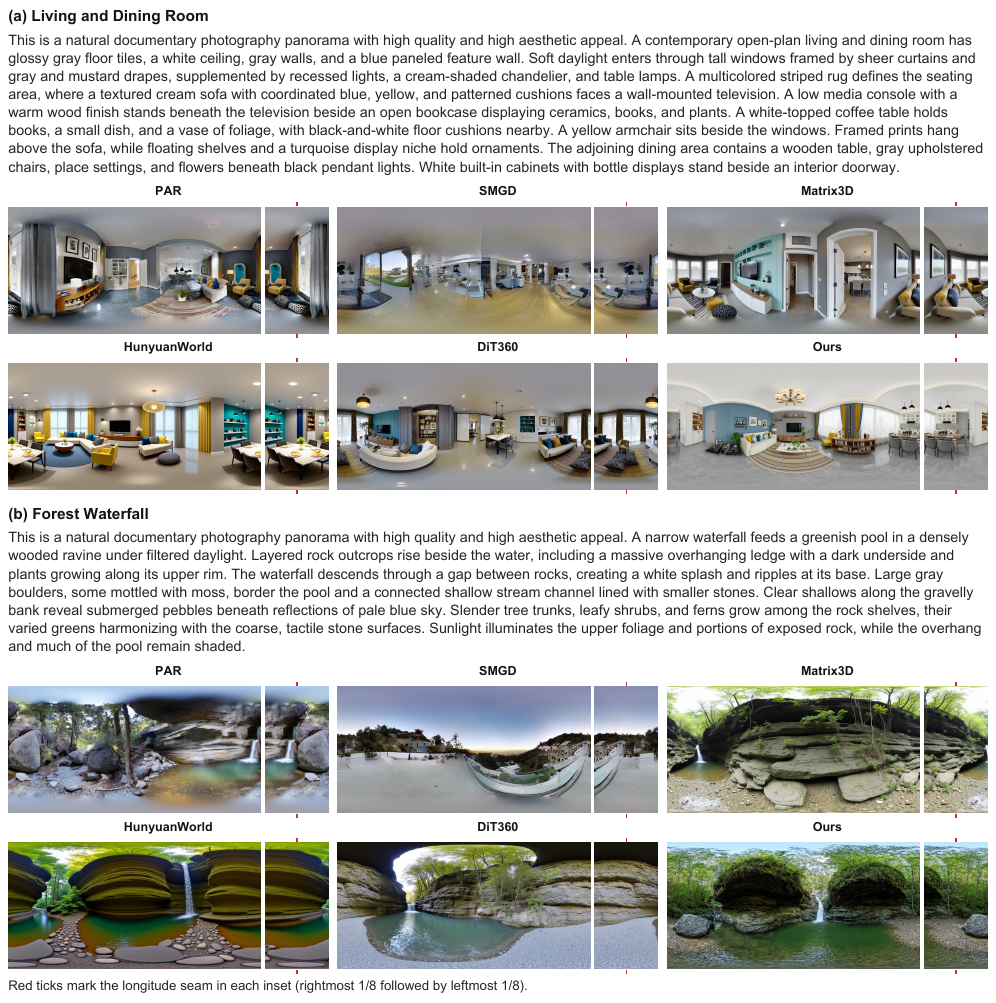}
\caption{\textbf{Longitude-seam comparison on an indoor living and dining scene and a forest waterfall.}}
\label{fig:qual-seam}
\end{figure}

\begin{figure}[t]
\centering
\includegraphics[width=\textwidth]{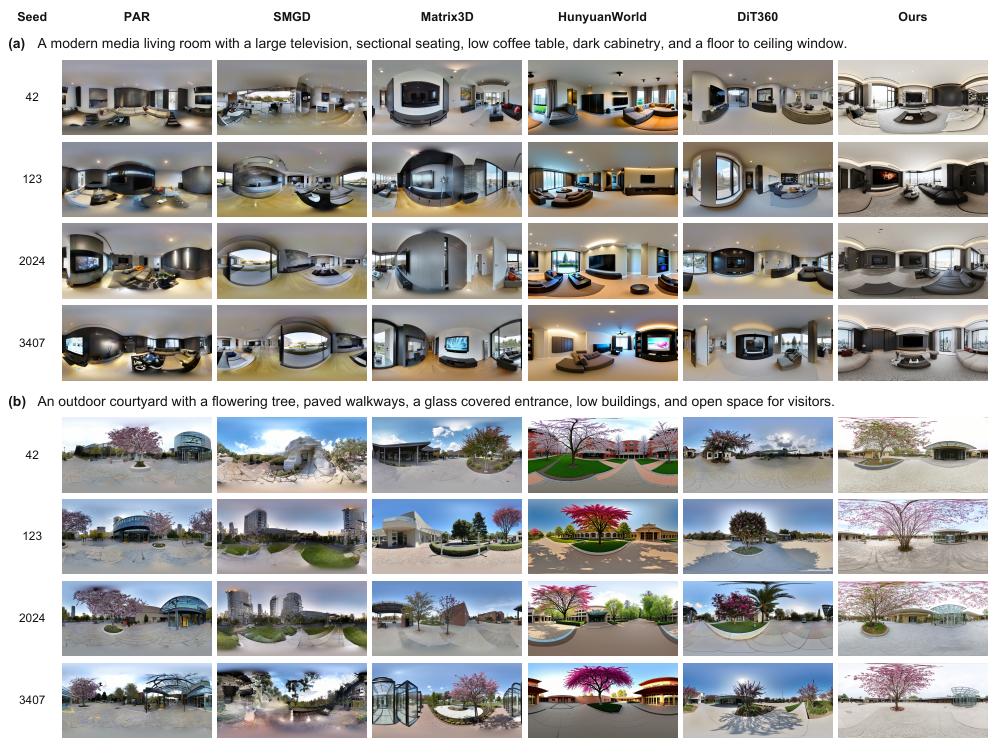}
\caption{\textbf{Cross-seed diversity under seeds 42, 123, 2024, and 3407 for a modern media living room and an outdoor courtyard.}}
\label{fig:qual-diversity}
\end{figure}

To further compare the actual generation quality of different methods, Figures~\ref{fig:qual-quality}--\ref{fig:qual-diversity} present panoramic generation results from the six methods under identical text conditions across five aspects: visual quality and aesthetics, style control, text alignment and fine-grained instruction following, seam continuity, and cross-seed diversity.

\textbf{Visual Quality \& Aesthetics.} Figure~\ref{fig:qual-quality} presents generation results for two scenes: an open-plan indoor living and dining area, and a mountain meadow. Enlarged local viewports are used to compare differences among methods in terms of details, materials, and overall visual appearance.

In the indoor scene, PAR and SMGD exhibit relatively softened local textures, with less distinct furniture contours and material details. Matrix3D, DiT360, and HunyuanWorld produce relatively rich details in furniture and indoor structures. In comparison, Panova preserves clearer textures across different materials, including sofa leather, stone countertops, and wooden furniture, while achieving a more harmonious visual appearance in terms of spatial layout, materials, and lighting. By contrast, HunyuanWorld exhibits a more pronounced warm color tone and stylized lighting throughout the scene.

In the mountain meadow scene, PAR preserves some textures in the grass and rocks, but the details remain relatively simple. The grass and vegetation surfaces generated by SMGD appear smoother, with insufficient textural hierarchy. Matrix3D, DiT360, and HunyuanWorld exhibit varying degrees of natural textural detail. Panova preserves richer local textures in the grass, rocks, and vegetation, while achieving a more harmonious color hierarchy among the golden grass slopes, dark green vegetation, distant mountains, and blue sky. By contrast, PAR exhibits stronger light-dark contrast, while HunyuanWorld presents a more pronounced warm color tone and dramatic lighting. Across both examples, Panova demonstrates strong overall performance in local details and material representation, as well as overall color and lighting consistency, corroborating the quantitative visual quality and aesthetic evaluation results presented above.

\textbf{Style Controllability.} Figure~\ref{fig:qual-style} presents generation results under five different target styles, including cinematic photography, oil painting, Chinese ink painting, cyberpunk, and xianxia, to examine the responsiveness of different methods to diverse style conditions and their ability to maintain panoramic representation under style variations. Noticeable differences exist among methods in how the target styles are expressed. For example, under the cyberpunk style, SMGD still produces predominantly ordinary urban landscapes, lacking distinctive neon colors and futuristic metropolitan characteristics. Under the Chinese ink painting and xianxia styles, some methods retain strong visual characteristics of realistic architecture or courtyards, failing to fully capture the ink-brush aesthetics or Eastern fantasy atmosphere required by the target styles. In addition, some methods exhibit degradation in panoramic representation under specific style conditions, producing results that resemble a single perspective view rather than fully preserving the wraparound spatial characteristics of ERP.

In comparison, Panova presents distinctly different visual appearances under all five style conditions: atmospheric lighting and color in cinematic photography, painterly visual effects in oil painting, monochromatic brushstrokes and landscape imagery in Chinese ink painting, neon-lit cities in cyberpunk, and misty mountains and Eastern architecture in xianxia. More importantly, while achieving diverse style expressions, Panova maintains the horizontal wraparound field of view and spatial organization of ERP panoramas, without degrading into ordinary perspective images as the style changes. This demonstrates that Panova not only supports rich panoramic style expression but also preserves the panoramic generation format under diverse style conditions, consistent with the quantitative Style Control results presented above.

\textbf{Text Alignment \& Fine-grained Instruction Following.} Figure~\ref{fig:qual-text} presents two generation cases, Study and Outdoor Urban Plaza, both containing multiple visual constraints, to examine how different methods follow fine-grained requirements concerning object attributes, quantities, specified text, and spatial relationships.

In the Study case, the prompt requires not only a study scene but also repeated ceiling decorative structures and three benches with white cushions beside the desk. These requirements involve scene structure, object quantity, appearance attributes, and spatial positions. The comparison results show that although all methods can generate study rooms with interior decorations and furniture layouts, they differ in their representation of the specified furniture, its attributes, quantity, and relative positions. Panova successfully captures the repeated ceiling decorations and presents the benches with white cushions beside the desk, satisfying the above fine-grained constraints more completely.

The Outdoor Urban Plaza case further examines the joint adherence to textual requirements and architectural spatial relationships. The prompt requires a building sign containing the specified text "EN", positioned above the building's eaves, as well as a staircase leading to an upper level. All methods generate scenes featuring architecture and an open plaza, but differ in their representation of the sign text, its relative position, and specific structures such as the staircase. In comparison, Panova generates a building sign containing "EN" and better captures its relative position with respect to the building's eaves, as well as the staircase leading to the upper level.

These examples demonstrate that Panova can not only generate panoramas consistent with overall scene descriptions but also effectively respond to multiple fine-grained constraints involving object quantities, attributes, specified text, and spatial relationships, corroborating the quantitative Qwen-T-ERP and VQA evaluation results.

\textbf{Seam Continuity.} Figure~\ref{fig:qual-seam} presents complete ERP images and local longitude-seam comparisons for two scenes: an indoor living and dining area, and a forest waterfall. The local views are constructed by concatenating the rightmost one-eighth and leftmost one-eighth of the panorama in sequence, with the seam location indicated in red. The two cases represent an artificial scene with regular indoor structures and a natural scene containing complex rock, vegetation, and water textures, respectively.

In the indoor living and dining scene, PAR, SMGD, Matrix3D, HunyuanWorld, and Panova exhibit no obvious boundary discontinuities, whereas DiT360 shows more noticeable stitching artifacts at the seam. In the forest waterfall scene, PAR, SMGD, Matrix3D, and Panova maintain relatively natural transitions between the left and right boundaries, while HunyuanWorld and DiT360 exhibit slight seam artifacts. Panova shows no obvious boundary discontinuities, abrupt color changes, or structural misalignments in either scene, indicating good longitude continuity under both regular structural conditions and complex natural textures.

This observation is consistent with the quantitative results in \Cref{sec:quant}, where Panova achieves competitive performance on the seam continuity metrics. Furthermore, internal Scharr statistics show that Panova achieves the highest average horizontal gradient response in non-seam regions among the six methods, indicating stronger internal edge and texture responses in its generated results. Taken together, the quantitative metrics and local visualizations demonstrate that Panova achieves competitive longitude boundary continuity while preserving rich scene structures and textural details, without exhibiting obvious seam artifacts that affect the panoramic visual experience in the presented examples.

\textbf{Cross-seed Diversity.} Figure~\ref{fig:qual-diversity} presents generation results for two scene prompts under four different random seeds (42, 123, 2024, and 3407), corresponding to a modern media living room and an outdoor courtyard. All six methods use the same random seeds for generation to compare their responses to random initialization and the resulting variations in generated outputs.

In the modern media living room scene, Panova generates results with different spatial compositions and furniture arrangements across random seeds, with variations in the layouts and overall color appearances of the TV wall, sofa, windows, and surrounding furniture. In the outdoor courtyard scene, the positions and shapes of flowering trees, the relative arrangements of the architecture and glass entrance, and the overall composition of the paved areas also exhibit certain variations. Meanwhile, different results retain the core scene characteristics of a modern media living room and an outdoor courtyard, demonstrating a degree of cross-seed generation variation and textual semantic stability. Overall, Panova exhibits a certain level of stochastic generation diversity under the same text condition, although the magnitude of variation across different seeds remains relatively restrained, leaving room for further improvement in cross-seed diversity. This is consistent with the preceding quantitative evaluation results.

\subsection{Ablation Study}
\label{sec:ablation}

\subsubsection{Implementation Details}
\label{sec:ablation-impl}

\textbf{Training Setup.} To verify the effectiveness of Sphere-aware Detail LoRA, Step- and Region-aware On-Policy Distillation (SR-OPD), and their key designs, we randomly sample 50,000 images from the million-scale panorama dataset constructed in \Cref{sec:data} to build a unified training subset for ablation experiments. All experiments are conducted at an ERP resolution of 1024$\times$512 for 10 epochs, using 8 A100 GPUs in parallel with a global batch size of 80. AdamW is used as the optimizer with a learning rate of $5\times10^{-5}$, and BF16 mixed precision is adopted. The LoRA and SR-OPD hyperparameters follow the settings in \Cref{sec:exp-impl}.

\textbf{Ablation Variants.} Based on the Geometry-adapted Strong Baseline constructed in \Cref{sec:baseline}, we design six experimental configurations to evaluate the individual contributions and combined effects of Sphere-aware Detail LoRA and SR-OPD. In addition, we remove the 3$\times$3 depthwise convolution from Detail LoRA to verify the effectiveness of spherical local convolution under an approximately identical number of trainable parameters. We also construct a standard OPD baseline by removing the step-aware weighting and region-protection strategies from SR-OPD while keeping all other training settings unchanged, thereby evaluating the effectiveness of the proposed selective knowledge distillation strategy.

\textbf{Evaluation Protocol.} We extract 160 prompts from the complete Panobench benchmark. Text alignment and seam continuity are evaluated using 60 prompts with two random seeds each. Visual quality and aesthetics are evaluated using another 60 prompts with two random seeds each. Cross-seed diversity is evaluated using the remaining 40 prompts with four random seeds. Each experimental configuration therefore generates 400 panoramic images. All experiments use the same prompts, random seeds, and inference configurations, with 50-step Euler sampling at a resolution of 1024$\times$512, CFG set to 4.0, and LoRA scale set to 1.0. Six metrics are used for evaluation: Qwen-T-ERP, G1 Cyclic-DS, G2 RGB-L1, Q-ReAlign-Lite, HPSv3++, and IS. Metric computation follows the evaluation protocols defined in \Cref{sec:panobench}.

\subsubsection{Ablation Results and Analysis}

Table~\ref{tab:ablation} presents the ablation results under different post-training configurations. Overall, both Sphere-aware Detail LoRA and SR-OPD improve the visual performance and seam continuity of the Strong Baseline. Their combined use achieves the best visual quality and aesthetic performance.

\begin{table}[t]
\centering
\small
\caption{\textbf{Ablation studies of the proposed post-training methods.}}
\label{tab:ablation}
\resizebox{\textwidth}{!}{%
\begin{tabular}{lcccccc}
\toprule
Configuration & Qwen-T-ERP $\uparrow$ & G1 $\downarrow$ & G2 $\downarrow$ & Q-ReAlign-Lite $\uparrow$ & HPSv3++ $\uparrow$ & IS $\uparrow$ \\
\midrule
Strong Baseline & 0.7739 & 0.7927 & 0.02160 & 0.7064 & 10.8190 & 1.2171 \\
+ Detail LoRA & 0.7738 & 0.7826 & 0.02090 & 0.7110 & 11.1540 & 1.1918 \\
+ Detail LoRA (w/o Conv) & 0.7729 & 0.7899 & 0.02093 & 0.7075 & 10.6842 & 1.2047 \\
+ SR-OPD & 0.7733 & 0.7670 & 0.02019 & 0.7088 & 11.0860 & 1.2069 \\
+ Detail LoRA + Standard OPD & 0.7723 & 0.7990 & 0.02100 & 0.7140 & 11.1475 & 1.1859 \\
+ Detail LoRA + SR-OPD & 0.7708 & 0.7845 & 0.02054 & 0.7140 & 11.1910 & 1.1948 \\
\bottomrule
\end{tabular}
}
\end{table}

\textbf{Effectiveness of Sphere-aware Detail LoRA.} Compared with the Strong Baseline, introducing Sphere-aware Detail LoRA increases Q-ReAlign-Lite from 0.7064 to 0.7110 and HPSv3++ from 10.8190 to 11.1540. Meanwhile, both seam metrics improve, while global text-image alignment remains nearly unchanged. These results demonstrate that Sphere-aware Detail LoRA effectively improves the visual quality and aesthetic performance of panoramic images while preserving text semantics and spherical boundary continuity.

\textbf{Effectiveness of Spherical Local Convolution.} To further verify the role of spherical local convolution in Detail LoRA, we remove its 3$\times$3 depthwise convolution while keeping the remaining architecture and training settings unchanged. The numbers of trainable parameters with and without the convolution are 138.95M and 138.94M, respectively, differing by only 11,520 parameters. With approximately the same parameter count, introducing spherical local convolution increases Q-ReAlign-Lite from 0.7075 to 0.7110 and HPSv3++ from 10.6842 to 11.1540. Both seam metrics also improve. This indicates that the gains of Detail LoRA do not simply come from additional low-rank adaptation parameters; its spherical-aware local feature modeling design plays an important role in improving visual performance.

\textbf{Effectiveness of SR-OPD.} Introducing SR-OPD independently on top of the Strong Baseline improves both visual quality and aesthetic metrics. Meanwhile, G1 Cyclic-DS and G2 RGB-L1 decrease to 0.7670 and 0.02019, respectively, achieving the best results among all ablation configurations. These results indicate that SR-OPD can transfer pretrained visual knowledge while maintaining good longitude boundary continuity.

We further compare standard OPD and SR-OPD under the same setting with Detail LoRA enabled. Both achieve a Q-ReAlign-Lite score of 0.7140, while SR-OPD performs better in aesthetics, seam continuity, and cross-seed diversity. In particular, standard OPD increases G1 Cyclic-DS from 0.7826 to 0.7990, whereas SR-OPD controls it at 0.7845. This is consistent with the experimental observations in \Cref{sec:motivation}, indicating that directly transferring visual knowledge from the pretrained model may compromise panoramic boundary continuity, while the step-aware and region-protection strategies can alleviate this issue while preserving visual benefits.

\textbf{Joint Effectiveness.} With Sphere-aware Detail LoRA and SR-OPD jointly enabled, the model achieves Q-ReAlign-Lite and HPSv3++ scores of 0.7140 and 11.1910, respectively, delivering the best visual quality and aesthetic performance among all ablation configurations. Both seam metrics improve compared with the Strong Baseline, while global text-image alignment remains at a comparable level. Although cross-seed diversity decreases, the overall results indicate that the two methods provide complementary benefits through local feature modeling and pretrained visual knowledge transfer, improving visual performance while maintaining good spherical boundary continuity.

\subsection{Extended Capabilities}

\subsubsection{Few-step Generation}

To improve the inference efficiency of panoramic generation, we further adopt On-Policy Distillation (OPD) to distill the 50-step teacher model into an 8-step student model. This section evaluates the effectiveness of few-step distillation in terms of both generation quality and inference efficiency.

\textbf{Implementation Details.} We use the Panova model obtained in \Cref{sec:posttrain} as the teacher. The teacher and student share the frozen FLUX.2-klein-base-9B backbone, the main panorama LoRA, and Sphere-aware Detail LoRA. The student additionally introduces a Distillation LoRA with both rank and scaling factor set to 32. Only this branch is updated during distillation training. The branch is disabled during the teacher forward pass and enabled during the student forward pass.

Distillation training uses 100K prompt-only samples randomly drawn from the million-scale Panova 1.0 training dataset. Mixed-resolution sampling is adopted, with sampling proportions of 20\%, 20\%, and 60\% for 1K, 2K, and 4K resolutions, respectively. Training is performed in parallel on 32 H200 GPUs (4$\times$8), with a per-GPU batch size of 4 and a global batch size of 128, for one epoch. AdamW is used as the optimizer with a learning rate of $8\times10^{-6}$. BF16 mixed precision and gradient checkpointing are adopted.

During inference, we compare three configurations: the 50-step teacher model (Teacher-50), the undistilled teacher model directly sampled using 8 steps (Teacher-8), and the 8-step student model with the Distillation LoRA enabled (Student-8). Both Teacher-50 and Teacher-8 use CFG=4.0, while Student-8 uses CFG=1.0, learning the teacher's guided generation behavior through a single conditional prediction and thereby avoiding additional unconditional-branch computation during inference. All models generate native 4K ERP images (4096$\times$2048) and retain the panoramic inference configurations, including C-RoPE, ERP Detail Forward, width-direction Circular Padding, and Strip VAE Decode.

\textbf{Evaluation Protocol.} This section adopts the same Panobench evaluation subset, prompts, random seeds, and the same six evaluation metrics as in \Cref{sec:ablation-impl}, including Q-ReAlign-Lite, HPSv3++, Qwen-T-ERP, G1, RGB-L1, and IS. Considering that native 4K ERP generation is used in this section, viewport-based metrics are computed by directly extracting viewports from the 4K ERP results and adjusting their dimensions according to the input requirements of each evaluator. Other metrics follow their corresponding evaluation protocols for preprocessing.

\textbf{Quantitative Results.} Table~\ref{tab:fewstep} presents a comparison of generation quality under different sampling configurations. Directly reducing the teacher model's sampling steps from 50 to 8 causes noticeable degradation in visual quality and text alignment, with a decrease in the cross-seed diversity metric IS as well. After introducing OPD, Student-8 achieves Q-ReAlign-Lite, HPSv3++, Qwen-T-ERP, and IS scores of 0.8992, 11.901, 0.7478, and 1.255, respectively, representing improvements of 0.0907, 2.515, 0.0149, and 0.046 over the undistilled Teacher-8. Among these metrics, Student-8 achieves visual quality close to that of the 50-step teacher model, while its IS exceeds both teacher sampling configurations. These results demonstrate that interval-level distillation effectively recovers visual quality, text alignment, and cross-seed generation diversity under few-step sampling.

In terms of seam continuity, Student-8 achieves G1 and RGB-L1 scores of 0.8103 and 0.0216, respectively, outperforming the 50-step teacher model (0.9184 and 0.0272) but slightly underperforming the undistilled 8-step model (0.7554 and 0.0193). This indicates that generation trajectories under different sampling configurations affect boundary continuity. While the OPD student recovers the teacher model's major generation capabilities, it does not fully preserve the seam advantages of direct 8-step sampling. Therefore, few-step distillation achieves good recovery of visual quality, text alignment, and generation diversity, while seam continuity remains affected by the sampling configuration and its trajectory approximation strategy. It should be noted that Teacher-8 and Student-8 use different CFG settings, so their performance differences reflect the combined effects of their actual inference configurations.

\begin{table}[t]
\centering
\small
\caption{\textbf{Generation quality and 4K inference efficiency under different sampling configurations.}}
\label{tab:fewstep}
\resizebox{\textwidth}{!}{%
\begin{tabular}{lccccccccc}
\toprule
Method & Steps & CFG & Q-ReAlign-Lite $\uparrow$ & HPSv3++ $\uparrow$ & Qwen-T-ERP $\uparrow$ & G1 $\downarrow$ & RGB-L1 $\downarrow$ & IS $\uparrow$ & Latency (s) $\downarrow$ \\
\midrule
Teacher & 50 & 4.0 & 0.9033 & 12.521 & 0.7675 & 0.9184 & 0.0272 & 1.219 & 409.9 \\
Teacher & 8 & 4.0 & 0.8085 & 9.386 & 0.7329 & 0.7554 & 0.0193 & 1.209 & 68.5 \\
Student & 8 & 1.0 & 0.8992 & 11.901 & 0.7478 & 0.8103 & 0.0216 & 1.255 & 37.9 \\
\bottomrule
\end{tabular}
}
\end{table}

\emph{Note: The best results are shown in bold, and the second-best results are underlined. Latency = DiT + VAE Dec., excluding VAE Enc. Inference speed is measured on a single H200 GPU with a batch size of 1.}

\textbf{Inference Efficiency.} To evaluate the inference acceleration achieved by few-step distillation, we measure the inference time of the three configurations at 4K resolution on a single H200 GPU with a batch size of 1. Timing includes DiT denoising and VAE decoding. As shown in Table~\ref{tab:fewstep}, Teacher-50, Teacher-8, and Student-8 require 409.9 s, 68.5 s, and 37.9 s, respectively. Compared with the 50-step teacher model, the 8-step distilled model achieves approximately 10.8$\times$ acceleration. Compared with direct 8-step sampling, its inference time is further reduced by 44.7\%. The acceleration comes from the reduced number of denoising steps and the elimination of additional unconditional-branch computation through CFG=1.0 in the student model. Combined with the generation quality results, the 8-step distilled model substantially reduces inference costs while largely preserving the visual quality, text alignment, and generation diversity of the 50-step teacher model, providing a more efficient inference solution for high-resolution panoramic generation.

\subsubsection{Inpainting and Outpainting}

Building upon text-to-panorama generation, we further extend Panova's conditional generation capabilities, enabling the model to complete missing content based on given panoramic regions or generate complete spherical panoramas from local perspective views.

\textbf{Implementation Details.} We initialize the experiments using the Panova model trained in \Cref{sec:posttrain}, retaining both the main panorama LoRA and Sphere-aware Detail LoRA, with both LoRA branches participating in training. We randomly sample 200,000 examples from the million-scale Panova 1.0 training dataset and adopt mixed-task training, with sampling probabilities of 0.40, 0.30, and 0.30 for Text-to-Panorama, Inpainting, and Outpainting, respectively.

For both Inpainting and Outpainting, one face is randomly selected from the four horizontal Cubemap faces---front, right, rear, and left---to construct the conditional input. The selected region corresponds to a directional region on the sphere rather than a rectangular crop on the ERP plane. For Inpainting, the selected region is designated as the region to be generated, while the remaining regions are retained. For Outpainting, only the selected region is retained, while all remaining regions, including the other three horizontal faces and the upper and lower polar caps, are designated as regions to be generated. Unknown regions and invalid pixels are uniformly filled with RGB 128. Both tasks use text prompts describing the complete target scene.

Training is performed in parallel on 8 H200 GPUs, with a per-GPU batch size of 1, gradient accumulation of 10 steps, and a global batch size of 80, for one epoch. AdamW is used as the optimizer with a learning rate of $5\times10^{-5}$. A Constant with Warmup learning rate schedule is adopted, with 400 warmup steps, together with BF16 mixed precision.

During inference, the model generates native 4K ERP images (4096$\times$2048) using a 50-step FlowMatchEulerDiscreteScheduler with CFG set to 4.0.

\begin{table}[t]
\centering
\small
\caption{\textbf{Quantitative evaluation of panorama inpainting and outpainting.}}
\label{tab:edit}
\resizebox{\textwidth}{!}{%
\begin{tabular}{lcccccccc}
\toprule
Task & Q-ReAlign-Lite $\uparrow$ & HPSv3++ $\uparrow$ & Qwen-T-ERP $\uparrow$ & G1 $\downarrow$ & RGB-L1 $\downarrow$ & IS $\uparrow$ & PSNR $\uparrow$ & SSIM $\uparrow$ \\
\midrule
Inpainting & 0.9123 & 12.449 & 0.7685 & 0.9062 & 0.02564 & 1.213 & 35.541 & 0.9819 \\
Outpainting & 0.9110 & 12.323 & 0.7651 & 0.8027 & 0.02289 & 1.223 & 29.126 & 0.9507 \\
\bottomrule
\end{tabular}
}
\end{table}

\begin{figure}[t]
\centering
\includegraphics[width=\textwidth]{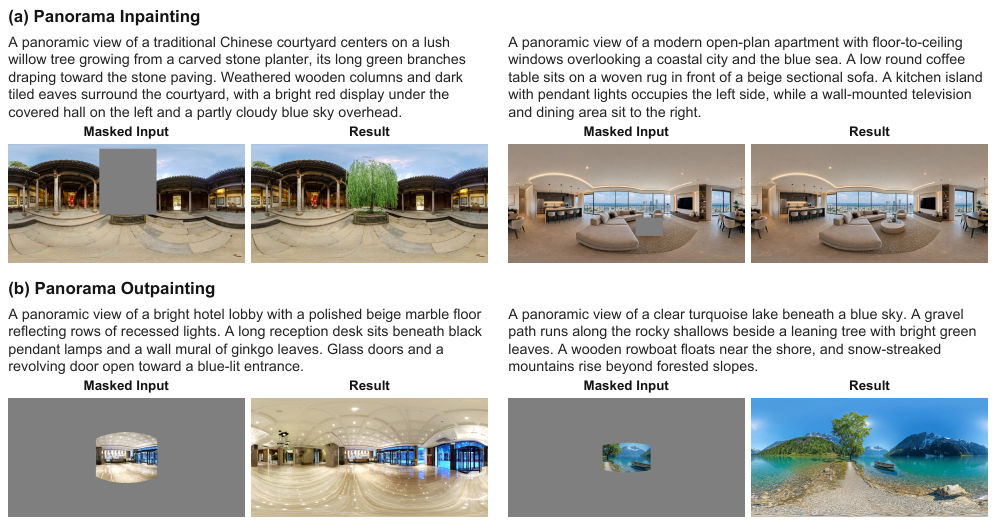}
\caption{\textbf{Qualitative results of panorama inpainting and outpainting. Inpainting examples demonstrate the completion of masked regions in full panoramas, while outpainting examples show the expansion from local perspective views to complete $360^\circ$ panoramas.}}
\label{fig:edit}
\end{figure}

\begin{figure}[t]
\centering
\includegraphics[width=\textwidth]{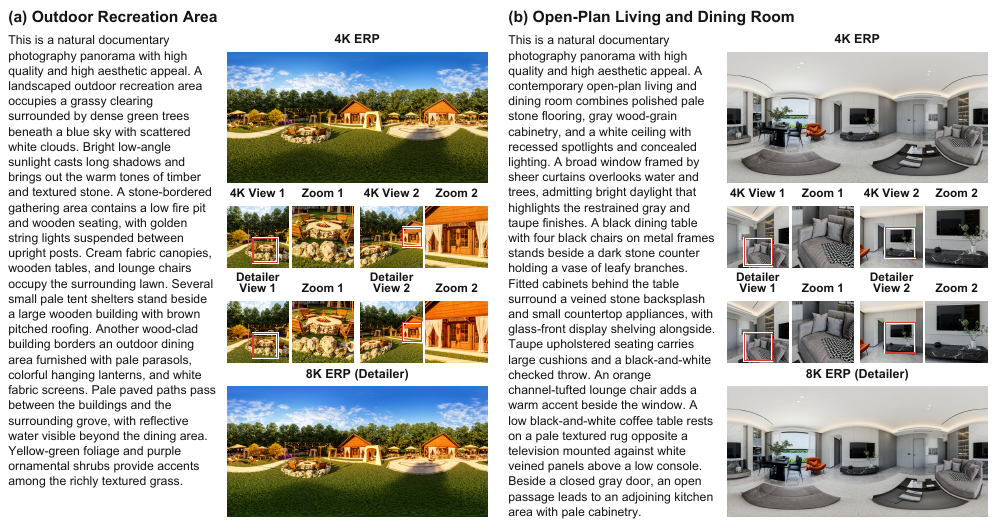}
\caption{\textbf{Qualitative results of high-resolution detail enhancement at 8K resolution. Each case shows the 4K input ERP, selected local views and zoomed-in crops, the corresponding Detailer-enhanced views, and the final 8K ERP output.}}
\label{fig:detail}
\end{figure}

\textbf{Evaluation Protocol.} This section adopts the same Panobench evaluation subset, prompts, random seeds, and the same six evaluation metrics as in \Cref{sec:ablation-impl}, including Q-ReAlign-Lite, HPSv3++, Qwen-T-ERP, G1, RGB-L1, and IS. The complete evaluation subset is used separately for Inpainting and Outpainting. In addition, PSNR and SSIM on the known regions are introduced for conditional generation tasks. These metrics are computed only over the known regions retained in the input, excluding the unknown regions generated by the model, to measure the model's ability to preserve the input conditions.

\textbf{Results.} Table~\ref{tab:edit} summarizes the quantitative evaluation results of Inpainting and Outpainting. Overall, Panova maintains comparable text alignment, visual quality, and cross-seed diversity across both conditional generation tasks, while preserving the known content in the input during the generation of unknown regions. The seam metrics reflect boundary continuity under different conditioning constructions, further validating the model's panoramic generation capabilities in both tasks. Since the extents of the known regions differ between the two tasks, PSNR and SSIM are primarily used to measure conditional preservation within each respective task.

Figure~\ref{fig:edit} presents representative generation examples for both tasks. For Inpainting, we apply local occlusions to internet-sourced panoramic images and provide prompts describing the complete scenes to guide the model in completing the missing regions. For Outpainting, we select internet-sourced perspective images, use AnyCalib \citep{tiradogarin2025anycalib} to estimate the pinhole camera intrinsics, and project the images to the center (forward-facing position) of a 4K ERP to construct partially observed conditional inputs. The model then generates the remaining regions. The visualizations demonstrate conditional generation capabilities in various scenes, including traditional Chinese courtyards, modern apartments, hotel lobbies, and lake-and-mountain landscapes, illustrating Panova's ability to extend from local region completion to a complete spherical field of view.

\subsubsection{High-resolution Detail Enhancement}

To further enhance local textures and edge representations in high-resolution panoramas, we introduce a Detailer based on Steppe-Flux.2 \citep{steppe2026} to perform high-resolution detail enhancement on existing panoramic results. The Detailer uses the panorama as a structural condition and generates complementary high-frequency details through latent-space residual generation. A two-stage training strategy is adopted to distill the multi-step generation model into a single-step model. The corresponding model architecture and training objectives are described in \Cref{sec:detailer}.

\begingroup
\setlength{\parskip}{3pt plus 1pt}
\setlength{\intextsep}{6pt plus 2pt minus 2pt}
\textbf{Implementation Details.} The Detailer adopts \texttt{FluxUpscalerTransformer} as its backbone, with approximately 192M parameters. Training consists of two stages. In the first stage, the model is initialized from \texttt{steppe\_flux\_2\_200M\_base} and fine-tuned using Residual Flow Matching on approximately 300K images from the ReLAION \citep{laion_relaion_high_resolution} and 4KLSDB \citep{zhu2026_4klsdb} datasets, together with 750K panoramic images. In the second stage, the model from the first stage serves as the teacher, and 5\% of the first-stage training data is sampled for One-step Rectified Flow Distillation, compressing the multi-step generation process into a single-step prediction. Both stages use the AdamW optimizer with $\beta=(0.9,0.95)$, a gradient clipping threshold of 1.0, and BF16 mixed-precision training.

During inference, the distilled single-step Detailer takes the latent representation of an existing ERP as the structural condition and predicts residuals conditioned on high-frequency features. The final high-resolution ERP at $8192\times4096$ is obtained through VAE decoding. The inference settings are fixed to HFF=0.7 and Guidance=1.0.

\textbf{Evaluation Protocol.} This section adopts the same Panobench evaluation subset, prompts, random seeds, and six evaluation metrics as \Cref{sec:ablation}, including Q-ReAlign-Lite, HPSv3++, Qwen-T-ERP, G1, RGB-L1, and IS. We compare 8K ERP results obtained through direct Lanczos resizing and Detailer enhancement. Since the output resolution is 8K ($8192\times4096$), the viewport size used for viewport-based metrics is increased from 576 to 1152. Other metrics follow their corresponding preprocessing protocols in \Cref{sec:panobench}.

\begin{table}[H]
\captionsetup{skip=6pt}
\centering
\small
\caption{\textbf{Quantitative evaluation of high-resolution detail enhancement.}}
\label{tab:detail}
\resizebox{\textwidth}{!}{%
\begin{tabular}{lcccccc}
\toprule
Method & Q-ReAlign-Lite $\uparrow$ & HPSv3++ $\uparrow$ & Qwen-T-ERP $\uparrow$ & G1 $\downarrow$ & RGB-L1 $\downarrow$ & IS $\uparrow$ \\
\midrule
Panova + Lanczos Resize & 0.95735 & 12.945 & 0.76788 & 0.917721 & 0.027195 & 1.21137 \\
Panova + Detailer Enhancement & 0.96786 & 13.03972 & 0.76755 & 0.91003 & 0.02716 & 1.21091 \\
\bottomrule
\end{tabular}
}
\end{table}

\textbf{Results.} Table~\ref{tab:detail} compares the quantitative results of Lanczos resizing and Detailer enhancement. Compared with direct Lanczos resizing, the Detailer improves Q-ReAlign-Lite from 0.95735 to 0.96786 and HPSv3++ from 12.945 to 13.03972. It also slightly improves seam continuity, reducing G1 from 0.917721 to 0.91003 and RGB-L1 from 0.027195 to 0.02716. Meanwhile, Qwen-T-ERP and IS exhibit only marginal decreases, from 0.76788 to 0.76755 and from 1.21137 to 1.21091, respectively, indicating that text alignment and cross-seed diversity are largely preserved.
\par\endgroup

Figure~\ref{fig:detail} presents representative detail enhancement results across different scenes. Each example includes the input panorama, selected local views and enlarged crops, the corresponding detail-enhanced results, and the final high-resolution ERP. The Detailer enriches local textures and edge details while preserving the overall panoramic layout and scene structure. In outdoor scenes, grass, trees, stone paving, and wooden components exhibit richer local textures. In indoor living and dining scenes, details such as sofa fabrics, furniture edges, and interior decorations are further refined.

\section{Conclusion}

Panova 1.0 establishes a comprehensive panoramic generation system covering data construction, model training, multi-dimensional evaluation, and capability extension. Starting from 12.2 million multi-source candidate images, we curate approximately one million high-quality panoramas. Based on FLUX.2-klein-base-9B, we improve panoramic visual quality and spherical consistency through spherical geometric adaptation, Sphere-aware Detail LoRA, and SR-OPD.

The Panobench comparison results demonstrate that Panova achieves leading performance in global semantic alignment, fine-grained instruction following, visual quality, aesthetic performance, and style control, while maintaining competitive seam continuity. Building upon these capabilities, we further implement 8-step generation (approximately 10.8$\times$ inference acceleration), panorama inpainting and outpainting, and single-step high-resolution detail enhancement, extending the model's generation efficiency and application capabilities.

Overall, Panova 1.0 establishes a comprehensive panoramic generation framework spanning data, models, evaluation, and applications. We will progressively open-source the technical outcomes of Panova 1.0, providing an open foundation for research in panoramic generation and fostering continued technological advances and the exploration of new applications.

\clearpage
\bibliographystyle{unsrtnat}
\bibliography{references}

\begin{thebibliography}{70}
\providecommand{\natexlab}[1]{#1}
\providecommand{\url}[1]{\texttt{#1}}
\expandafter\ifx\csname urlstyle\endcsname\relax
  \providecommand{\doi}[1]{doi: #1}\else
  \providecommand{\doi}{doi: \begingroup \urlstyle{rm}\Url}\fi

\bibitem[Xia et~al.(2024)Xia, Wang, Lv, Hao, and Shi]{xia2024vitcomer}
Chunlong Xia, Xinliang Wang, Feng Lv, Xin Hao, and Yifeng Shi.
\newblock {ViT-CoMer}: Vision transformer with convolutional multi-scale
  feature interaction for dense predictions.
\newblock In \emph{CVPR}, pages 5493--5502, 2024.
\newblock arXiv:2403.07392, \url{https://arxiv.org/abs/2403.07392}.

\bibitem[Lou et~al.(2025)Lou, Fan, Liu, Wu, and Wang]{lou2025llavasp}
Haoran Lou, Chunxiao Fan, Ziyan Liu, Yuexin Wu, and Xinliang Wang.
\newblock {LLaVA-SP}: Enhancing visual representation with visual spatial
  tokens for {MLLMs}.
\newblock In \emph{ICCV}, pages 22014--22024, 2025.
\newblock arXiv:2507.00505, \url{https://arxiv.org/abs/2507.00505}.

\bibitem[Xing et~al.(2027)Xing, Wang, and Shi]{xing2026star}
Mingwei Xing, Xinliang Wang, and Yifeng Shi.
\newblock {STAR}: A spatial-topology aware routing framework for generalizable
  {3D} scene understanding.
\newblock In \emph{WACV}, 2027.
\newblock arXiv:2608.11699, \url{https://arxiv.org/abs/2608.11699}.

\bibitem[Xing et~al.(2026)Xing, Wang, and Shi]{xing2026adaptsplat}
Mingwei Xing, Xinliang Wang, and Yifeng Shi.
\newblock {AdaptSplat}: Adapting vision foundation models for feed-forward {3D}
  gaussian splatting, 2026.
\newblock arXiv:2605.10239, \url{https://arxiv.org/abs/2605.10239}.

\bibitem[Xu et~al.(2025)Xu, Zhang, Li, Ye, Chen, Gao, Zheng, Song, Peng, Miao,
  Jia, Shi, Yi, Zhao, Tang, Li, Yu, and Zhao]{xu2025cruise}
Haoran Xu, Saining Zhang, Peishuo Li, Baijun Ye, Xiaoxue Chen, {Huan-Ang} Gao,
  Jv~Zheng, Xiaowei Song, Ziqiao Peng, Run Miao, Jinrang Jia, Yifeng Shi,
  Guangqi Yi, Hang Zhao, Hao Tang, Hongyang Li, Kaicheng Yu, and Hao Zhao.
\newblock {CRUISE}: Cooperative reconstruction and editing in {V2X} scenarios
  using gaussian splatting.
\newblock In \emph{IROS}, pages 12518--12525, 2025.
\newblock arXiv:2507.18473, \url{https://arxiv.org/abs/2507.18473}.

\bibitem[Jia et~al.(2026{\natexlab{a}})Jia, Li, and Shi]{jia2026yogo}
Jinrang Jia, Zhenjia Li, and Yifeng Shi.
\newblock You only gaussian once: Controllable {3D} gaussian splatting for
  ultra-densely sampled scenes, 2026{\natexlab{a}}.
\newblock arXiv:2604.21400, \url{https://arxiv.org/abs/2604.21400}.

\bibitem[Wang et~al.(2026{\natexlab{a}})Wang, Shi, and
  Wu]{wang2026artifactworld}
Xinliang Wang, Yifeng Shi, and Zhenyu Wu.
\newblock {ArtifactWorld}: Scaling {3D} gaussian splatting artifact restoration
  via video generation models.
\newblock In \emph{ACM Multimedia}, 2026{\natexlab{a}}.
\newblock arXiv:2604.12251, \url{https://arxiv.org/abs/2604.12251}.

\bibitem[Wang et~al.(2025{\natexlab{a}})Wang, Kang, Wu, and
  Shi]{wang2025sat2realcity}
Xinliang Wang, Yijie Kang, Zhenyu Wu, and Yifeng Shi.
\newblock {Sat2RealCity}: Geometry-aware and appearance-controllable {3D} urban
  generation from satellite imagery, 2025{\natexlab{a}}.
\newblock arXiv:2511.11470, \url{https://arxiv.org/abs/2511.11470}.

\bibitem[Jia et~al.(2026{\natexlab{b}})Jia, Li, Hu, and Shi]{jia2026panoworld}
Jinrang Jia, Zhenjia Li, Yijiang Hu, and Yifeng Shi.
\newblock {PanoWorld}: A generative spatial world model for consistent
  whole-house panorama synthesis.
\newblock In \emph{SIGGRAPH Asia}, 2026{\natexlab{b}}.
\newblock arXiv:2605.17916, \url{https://arxiv.org/abs/2605.17916}.

\bibitem[Li et~al.(2026)Li, Jia, and Shi]{li2026pano2world}
Zhenjia Li, Jinrang Jia, and Yifeng Shi.
\newblock {Pano2World}: End-to-end {3D} generation via unified multi-view
  sequences, 2026.
\newblock arXiv:2607.00832, \url{https://arxiv.org/abs/2607.00832}.

\bibitem[Shi et~al.(2026)Shi, Xing, Wang, Jia, and Li]{shi2026worldr0}
Yifeng Shi, Mingwei Xing, Xinliang Wang, Jinrang Jia, and Zhenjia Li.
\newblock {World-R0}: A unified representation for world modeling, 2026.
\newblock arXiv:2611.37003, \url{https://arxiv.org/abs/2611.37003}.

\bibitem[Chang et~al.(2017)]{chang2017matterport3d}
A.~Chang et~al.
\newblock {Matterport3D}: Learning from {RGB-D} data in indoor environments.
\newblock In \emph{3DV}, 2017.
\newblock \url{https://arxiv.org/abs/1709.06158}.

\bibitem[Zhang et~al.(2024)]{zhang2024panfusion}
C.~Zhang et~al.
\newblock Taming stable diffusion for text to 360 panorama image generation.
\newblock In \emph{CVPR}, pages 6347--6357, 2024.
\newblock
  \url{https://openaccess.thecvf.com/content/CVPR2024/html/Zhang_Taming_Stable_Diffusion_for_Text_to_360_Panorama_Image_Generation_CVPR_2024_paper.html}.

\bibitem[Feng et~al.(2026{\natexlab{a}})Feng, Zhang, Li, Du, and
  Qi]{feng2026dit360}
H.~Feng, D.~Zhang, X.~Li, B.~Du, and L.~Qi.
\newblock {DiT360}: High-fidelity panoramic image generation via hybrid
  training.
\newblock In \emph{CVPR}, 2026{\natexlab{a}}.
\newblock
  \url{https://openaccess.thecvf.com/content/CVPR2026/papers/Feng_DiT360_High-Fidelity_Panoramic_Image_Generation_via_Hybrid_Training_CVPR_2026_paper.pdf}.

\bibitem[{\c C}apuk et~al.(2025)]{capuk2025tandit}
H.~{\c C}apuk et~al.
\newblock {TanDiT}: Tangent-plane diffusion transformer for high-quality
  360{$^\circ$} panorama generation, 2025.
\newblock arXiv:2506.21681, \url{https://arxiv.org/abs/2506.21681}.

\bibitem[Ni et~al.(2025)Ni, Zhang, Zhang, and Zhang]{ni2025unipano}
J.~Ni, C.-B. Zhang, Q.~Zhang, and J.~Zhang.
\newblock What makes for text to 360-degree panorama generation with stable
  diffusion?
\newblock In \emph{ICCV}, 2025.
\newblock
  \url{https://openaccess.thecvf.com/content/ICCV2025/papers/Ni_What_Makes_for_Text_to_360-degree_Panorama_Generation_with_Stable_ICCV_2025_paper.pdf}.

\bibitem[Liu et~al.(2024)Liu, Yan, Huang, Fang, Wan, and Liu]{liu2024vriqajufe}
X.~Liu, J.~Yan, L.~Huang, Y.~Fang, Z.~Wan, and Y.~Liu.
\newblock Perceptual quality assessment of omnidirectional images: A benchmark
  and computational model.
\newblock \emph{ACM Transactions on Multimedia Computing, Communications, and
  Applications}, 20\penalty0 (6):\penalty0 175, 2024.
\newblock DOI: \url{https://doi.org/10.1145/3640344}.

\bibitem[Yang et~al.(2024)Yang, Duan, Teng, Zhu, Liu, Hu, Min, Zhai, and
  Callet]{yang2024aigcoiqa}
L.~Yang, H.~Duan, L.~Teng, Y.~Zhu, X.~Liu, M.~Hu, X.~Min, G.~Zhai, and P.~Le
  Callet.
\newblock {AIGCOIQA2024}: Perceptual quality assessment of {AI} generated
  omnidirectional images.
\newblock In \emph{IEEE International Conference on Image Processing (ICIP)},
  pages 1239--1245, 2024.
\newblock DOI: \url{https://doi.org/10.1109/ICIP51287.2024.10647885}.

\bibitem[Christensen et~al.(2024)]{christensen2024geometry}
A.~Christensen et~al.
\newblock Geometry fidelity for spherical images.
\newblock In \emph{ECCV}, 2024.
\newblock
  \url{https://www.ecva.net/papers/eccv_2024/papers_ECCV/papers/10383.pdf}.

\bibitem[{HunyuanWorld Team} et~al.(2025)]{hunyuan2025world}
{HunyuanWorld Team} et~al.
\newblock {HunyuanWorld 1.0}: Generating immersive, explorable, and interactive
  3d worlds from words or pixels, 2025.
\newblock arXiv:2507.21809, \url{https://arxiv.org/abs/2507.21809}.

\bibitem[Cao et~al.(2023)Cao, Mou, Yu, Wang, Zheng, Zhang, Dong, Li, Shan,
  Timofte, Sun, Li, Zhang, Sheng, Chen, Ma, Cheng, Zhao, Cui, Xu, Li, Bao, Sun,
  Huang, Zhou, Ai, He, Wu, Yang, Zhang, Zhang, Li, Chen, Ren, Zuo, Wang, Yang,
  Chen, Huang, Chen, Chiang, Chang, Chen, Hsieh, Kuo, Zhang, Zhang, Wang, Cui,
  Huang, Zhu, Tian, Yu, and Luo]{Cao_2023_CVPR}
Mingdeng Cao, Chong Mou, Fanghua Yu, Xintao Wang, Yinqiang Zheng, Jian Zhang,
  Chao Dong, Gen Li, Ying Shan, Radu Timofte, Xiaopeng Sun, Weiqi Li, Zhenyu
  Zhang, Xuhan Sheng, Bin Chen, Haoyu Ma, Ming Cheng, Shijie Zhao, Wanwan Cui,
  Tianyu Xu, Chunyang Li, Long Bao, Heng Sun, Huaibo Huang, Xiaoqiang Zhou,
  Yuang Ai, Ran He, Renlong Wu, Yi~Yang, Zhilu Zhang, Shuohao Zhang, Junyi Li,
  Yunjin Chen, Dongwei Ren, Wangmeng Zuo, Qian Wang, Hao-Hsiang Yang, Yi-Chung
  Chen, Zhi-Kai Huang, Wei-Ting Chen, Yuan-Chun Chiang, Hua-En Chang, I-Hsiang
  Chen, Chia-Hsuan Hsieh, Sy-Yen Kuo, Zebin Zhang, Jiaqi Zhang, Yuhui Wang,
  Shuhao Cui, Junshi Huang, Li~Zhu, Shuman Tian, Wei Yu, and Bingchun Luo.
\newblock {NTIRE} 2023 challenge on 360{$^\circ$} omnidirectional image and
  video super-resolution: Datasets, methods and results.
\newblock In \emph{Proceedings of the IEEE/CVF Conference on Computer Vision
  and Pattern Recognition (CVPR) Workshops}, pages 1731--1745, June 2023.

\bibitem[{Poly Haven}()]{polyhaven_hdris}
{Poly Haven}.
\newblock {HDRIs}.
\newblock \url{https://polyhaven.com/hdris}.
\newblock Accessed: 2026-12-15.

\bibitem[Feng et~al.(2026{\natexlab{b}})Feng, Zhang, Zhang, Zhang, and
  Qi]{feng2026canvas360}
Haoran Feng, Ruiyang Zhang, Longyi Zhang, Dizhe Zhang, and Lu~Qi.
\newblock Enhancing in-context panoramic generation via geometric-aware
  pretraining, 2026{\natexlab{b}}.
\newblock {Canvas360}, arXiv:2607.08765,
  \url{https://arxiv.org/abs/2607.08765}.

\bibitem[Huang et~al.(2026)Huang, Yu, Zhou, Wang, Wang, Wan, and
  Liu]{huang2025omnix}
Yukun Huang, Jiwen Yu, Yanning Zhou, Jianan Wang, Xintao Wang, Pengfei Wan, and
  Xihui Liu.
\newblock {OmniX}: From unified panoramic generation and perception to
  graphics-ready {3D} scenes.
\newblock In \emph{ECCV}, 2026.
\newblock arXiv:2510.26800, \url{https://arxiv.org/abs/2510.26800}.

\bibitem[Tang et~al.(2023)Tang, Zhang, Chen, Wang, and
  Furukawa]{tang2023mvdiffusion}
Shitao Tang, Fuyang Zhang, Jiacheng Chen, Peng Wang, and Yasutaka Furukawa.
\newblock {MVDiffusion}: Enabling holistic multi-view image generation with
  correspondence-aware diffusion.
\newblock In \emph{NeurIPS}, 2023.
\newblock arXiv:2307.01097, \url{https://arxiv.org/abs/2307.01097}.

\bibitem[Wang et~al.(2023)Wang, Chen, Ling, Xie, and Song]{wang2023panodiff}
Jionghao Wang, Ziyu Chen, Jun Ling, Rong Xie, and Li~Song.
\newblock 360-degree panorama generation from few unregistered {NFoV} images.
\newblock In \emph{ACM Multimedia}, 2023.
\newblock {PanoDiff}, arXiv:2308.14686, \url{https://arxiv.org/abs/2308.14686}.

\bibitem[Ye et~al.(2024)Ye, Ji, Chen, Gao, Huang, Zhang, Ouyang, He, Zhao, and
  Zhang]{ye2024diffpano}
Weicai Ye, Chenhao Ji, Zheng Chen, Junyao Gao, Xiaoshui Huang, Song-Hai Zhang,
  Wanli Ouyang, Tong He, Cairong Zhao, and Guofeng Zhang.
\newblock {DiffPano}: Scalable and consistent text to panorama generation with
  spherical epipolar-aware diffusion.
\newblock In \emph{NeurIPS}, 2024.
\newblock
  \url{https://proceedings.neurips.cc/paper_files/paper/2024/file/02c1d1d33dbfbaf03b3971bb542e72e2-Paper-Conference.pdf}.

\bibitem[Kalischek et~al.(2025)Kalischek, Oechsle, Manhardt, Henzler,
  Schindler, and Tombari]{kalischek2025cubediff}
Nikolai Kalischek, Michael Oechsle, Fabian Manhardt, Philipp Henzler, Konrad
  Schindler, and Federico Tombari.
\newblock {CubeDiff}: Repurposing diffusion-based image models for panorama
  generation.
\newblock In \emph{ICLR}, 2025.
\newblock arXiv:2501.17162, \url{https://arxiv.org/abs/2501.17162}.

\bibitem[Wu et~al.(2026)Wu, Watson, Tagliasacchi, Fleet, Brubaker, and
  Saxena]{wu2026360anything}
Ziyi Wu, Daniel Watson, Andrea Tagliasacchi, David~J. Fleet, Marcus~A.
  Brubaker, and Saurabh Saxena.
\newblock {360Anything}: Geometry-free lifting of images and videos to
  360{$^\circ$}.
\newblock In \emph{ECCV}, 2026.
\newblock arXiv:2601.16192, \url{https://arxiv.org/abs/2601.16192}.

\bibitem[Hirschorn et~al.(2026)Hirschorn, Olender, Alshan, Ideses, Fritz, and
  Benaim]{hirschorn2026spherope}
Or~Hirschorn, Aaron Olender, Eli Alshan, Ianir Ideses, Lior Fritz, and Sagie
  Benaim.
\newblock {SpheRoPE}: Zero-shot optimization-free 360 panorama generation with
  spherical {RoPE}, 2026.
\newblock arXiv:2606.32033, \url{https://arxiv.org/abs/2606.32033}.

\bibitem[Lee et~al.(2023)]{lee2023heim}
T.~Lee et~al.
\newblock Holistic evaluation of text-to-image models.
\newblock In \emph{Advances in Neural Information Processing Systems 36
  (NeurIPS 2023), Datasets and Benchmarks Track}, 2023.
\newblock
  \url{https://proceedings.neurips.cc/paper_files/paper/2023/hash/dd83eada2c3c74db3c7fe1c087513756-Abstract-Datasets_and_Benchmarks.html}.

\bibitem[Bakr et~al.(2023)Bakr, Sun, Shen, Khan, Li, and
  Elhoseiny]{bakr2023hrsbench}
E.~M. Bakr, P.~Sun, X.~Shen, F.~F. Khan, L.~E. Li, and M.~Elhoseiny.
\newblock {HRS-Bench}: Holistic, reliable and scalable benchmark for
  text-to-image models.
\newblock In \emph{ICCV}, pages 20041--20053, 2023.
\newblock
  \url{https://openaccess.thecvf.com/content/ICCV2023/html/Bakr_HRS-Bench_Holistic_Reliable_and_Scalable_Benchmark_for_Text-to-Image_Models_ICCV_2023_paper.html}.

\bibitem[Huang et~al.(2023)]{huang2023t2icompbench}
K.~Huang et~al.
\newblock {T2I-CompBench}: A comprehensive benchmark for open-world
  compositional text-to-image generation.
\newblock In \emph{NeurIPS Datasets and Benchmarks}, 2023.
\newblock
  \url{https://papers.nips.cc/paper_files/paper/2023/hash/f8ad010cdd9143dbb0e9308c093aff24-Abstract-Datasets_and_Benchmarks.html}.

\bibitem[Ghosh et~al.(2023)Ghosh, Hajishirzi, and Schmidt]{ghosh2023geneval}
D.~Ghosh, H.~Hajishirzi, and L.~Schmidt.
\newblock {GenEval}: An object-focused framework for evaluating text-to-image
  alignment.
\newblock In \emph{Advances in Neural Information Processing Systems 36
  (NeurIPS 2023), Datasets and Benchmarks Track}, 2023.
\newblock
  \url{https://papers.neurips.cc/paper_files/paper/2023/hash/a3bf71c7c63f0c3bcb7ff67c67b1e7b1-Abstract-Datasets_and_Benchmarks.html}.

\bibitem[Yang et~al.(2026)]{yang2026odibench}
L.~Yang et~al.
\newblock {ODI-Bench}: Can {MLLMs} understand immersive omnidirectional
  environments?
\newblock In \emph{ICLR}, 2026.
\newblock
  \url{https://proceedings.iclr.cc/paper_files/paper/2026/hash/87ed8f3d8e56bec81417b8c849fea358-Abstract-Conference.html}.

\bibitem[Wang et~al.(2026{\natexlab{b}})]{wang2026panoworld}
C.~Wang et~al.
\newblock {PanoWorld}: Towards spatial supersensing in 360{$^\circ$} panorama
  world, 2026{\natexlab{b}}.
\newblock arXiv:2605.13169, \url{https://arxiv.org/abs/2605.13169}.

\bibitem[Almeida(2026)]{almeida2026systemonejev}
Diogo Almeida.
\newblock {Introducing System One Models \& Jev}.
\newblock TypeSafe AI Blog, September 15, 2026.
\newblock \url{https://typesafe.ai/blog/introducing-system-one-models-and-jev}.

\bibitem[Hu et~al.(2022)Hu, Shen, Wallis, Allen-Zhu, Li, Wang, Wang, and
  Chen]{hu2022lora}
Edward~J. Hu, Yelong Shen, Phillip Wallis, Zeyuan Allen-Zhu, Yuanzhi Li, Shean
  Wang, Lu~Wang, and Weizhu Chen.
\newblock {LoRA}: Low-rank adaptation of large language models.
\newblock In \emph{ICLR}, 2022.
\newblock arXiv:2106.09685, \url{https://arxiv.org/abs/2106.09685}.

\bibitem[{Qwen Team}(2026{\natexlab{a}})]{qwen2026embedding}
{Qwen Team}.
\newblock {Qwen3-VL-Embedding-2B}, 2026{\natexlab{a}}.
\newblock Official model card and implementation,
  \url{https://huggingface.co/Qwen/Qwen3-VL-Embedding-2B}.

\bibitem[{Q-Future}(2026)]{qfuture2026qrealign}
{Q-Future}.
\newblock {Q-ReAlign-Lite-4B}, 2026.
\newblock Official model card and implementation,
  \url{https://huggingface.co/q-future/Q-ReAlign-Lite-4B}.

\bibitem[Liu et~al.(2026)]{liu2026hpsv3pp}
Y.~Liu et~al.
\newblock {HPSv3++}: Scaling reward models across the full spectrum of
  diffusion model capabilities.
\newblock In \emph{ACM Multimedia}, 2026.
\newblock arXiv:2606.14657, \url{https://arxiv.org/abs/2606.14657}.

\bibitem[Yang et~al.(2025{\natexlab{a}})Yang, Tan, Zhang, Wu, Li, Wetzstein,
  Liu, and Lin]{yang2025layerpano3d}
Shuai Yang, Jing Tan, Mengchen Zhang, Tong Wu, Yixuan Li, Gordon Wetzstein,
  Ziwei Liu, and Dahua Lin.
\newblock {LayerPano3D}: Layered {3D} panorama for hyper-immersive scene
  generation.
\newblock In \emph{SIGGRAPH}, 2025{\natexlab{a}}.
\newblock \url{https://doi.org/10.1145/3721238.3730643}.

\bibitem[Yang et~al.(2025{\natexlab{b}})Yang, Duan, Zhu, Liu, Liu, Xu, Ma, Min,
  Zhai, and Callet]{yang2025omni2}
Liu Yang, Huiyu Duan, Yucheng Zhu, Xiaohong Liu, Lu~Liu, Zitong Xu, Guangji Ma,
  Xiongkuo Min, Guangtao Zhai, and Patrick~Le Callet.
\newblock {Omni$^{2}$}: Unifying omnidirectional image generation and editing
  in an omni model.
\newblock In \emph{ACM Multimedia}, pages 10103--10112, 2025{\natexlab{b}}.
\newblock arXiv:2504.11379, \url{https://arxiv.org/abs/2504.11379}.

\bibitem[Hong et~al.(2026)Hong, Ye, Ko{\v{s}}eck{\'a}, and
  Fan]{hong2026zerotofour}
Rui Hong, Xugang Ye, Jana Ko{\v{s}}eck{\'a}, and Kai Fan.
\newblock Zero to four views: Unified panorama generation and preference {RL}
  for unobserved regions, 2026.
\newblock arXiv:2611.25389, \url{https://arxiv.org/abs/2611.25389}.

\bibitem[{Black Forest Labs}(2026)]{blackforest2026flux2klein}
{Black Forest Labs}.
\newblock {FLUX.2-klein-base-9B}, 2026.
\newblock Official model card,
  \url{https://huggingface.co/black-forest-labs/FLUX.2-klein-base-9B}.

\bibitem[Lipman et~al.(2022)Lipman, Chen, Ben-Hamu, Nickel, and
  Le]{lipman2023flowmatching}
Yaron Lipman, Ricky T.~Q. Chen, Heli Ben-Hamu, Maximilian Nickel, and Matt Le.
\newblock Flow matching for generative modeling, 2022.
\newblock arXiv:2210.02747, \url{https://arxiv.org/abs/2210.02747}.

\bibitem[Kang et~al.(2026)Kang, Shin, Kim, and Kim]{kang2026sherpa}
Jungwoon Kang, Haechan Shin, Jaehun Kim, and Jongyoo Kim.
\newblock {SHERPA}: Style-aware adaptation for open-domain panorama generation,
  2026.
\newblock arXiv:2606.12213, \url{https://arxiv.org/abs/2606.12213}.

\bibitem[Ho and Salimans(2022)]{ho2022cfg}
Jonathan Ho and Tim Salimans.
\newblock Classifier-free diffusion guidance, 2022.
\newblock arXiv:2207.12598, \url{https://arxiv.org/abs/2207.12598}.

\bibitem[Wang et~al.(2026{\natexlab{c}})Wang, Yang, Dong, and
  Xue]{wang2026clip360}
H.~Wang, X.~Yang, M.~Dong, and J.-H. Xue.
\newblock Probing {CLIP}'s comprehension of 360-degree textual and visual
  semantics, 2026{\natexlab{c}}.
\newblock arXiv:2604.24642, \url{https://arxiv.org/abs/2604.24642}.

\bibitem[Hu et~al.(2023)]{hu2023tifa}
Y.~Hu et~al.
\newblock {TIFA}: Accurate and interpretable text-to-image faithfulness
  evaluation with question answering.
\newblock In \emph{ICCV}, 2023.
\newblock
  \url{https://openaccess.thecvf.com/content/ICCV2023/html/Hu_TIFA_Accurate_and_Interpretable_Text-to-Image_Faithfulness_Evaluation_with_Question_Answering_ICCV_2023_paper.html}.

\bibitem[Cho et~al.(2024)Cho, Hu, Baldridge, Garg, Anderson, Krishna, Bansal,
  Pont-Tuset, and Wang]{cho2024dsg}
J.~Cho, Y.~Hu, J.~Baldridge, R.~Garg, P.~Anderson, R.~Krishna, M.~Bansal,
  J.~Pont-Tuset, and S.~Wang.
\newblock Davidsonian scene graph: Improving reliability in fine-grained
  evaluation for text-to-image generation.
\newblock In \emph{ICLR}, 2024.
\newblock
  \url{https://proceedings.iclr.cc/paper_files/paper/2024/hash/446905abfec9db8856f7f7465bbd5552-Abstract-Conference.html}.

\bibitem[{Qwen Team}(2026{\natexlab{b}})]{qwen2026imagebench}
{Qwen Team}.
\newblock {Qwen-Image-Bench}, 2026{\natexlab{b}}.
\newblock Official model card and implementation,
  \url{https://huggingface.co/Qwen/Qwen-Image-Bench}.

\bibitem[Wu et~al.(2024)]{wu2024qalign}
H.~Wu et~al.
\newblock {Q-Align}: Teaching {LMMs} for visual scoring via discrete
  text-defined levels.
\newblock In \emph{ICML}, 2024.
\newblock \url{https://q-align.github.io/}.

\bibitem[Oquab et~al.()]{oquab2023dinov2}
M.~Oquab et~al.
\newblock {DINOv2}: Learning robust visual features without supervision.
\newblock arXiv:2304.07193, \url{https://arxiv.org/abs/2304.07193}.

\bibitem[Salimans et~al.(2016)Salimans, Goodfellow, Zaremba, Cheung, Radford,
  and Chen]{salimans2016is}
T.~Salimans, I.~Goodfellow, W.~Zaremba, V.~Cheung, A.~Radford, and X.~Chen.
\newblock Improved techniques for training {GANs}.
\newblock In \emph{Advances in Neural Information Processing Systems 29 (NIPS
  2016)}, 2016.
\newblock
  \url{https://proceedings.neurips.cc/paper/2016/file/8a3363abe792db2d8761d6403605aeb7-Paper.pdf}.

\bibitem[Heusel et~al.(2017)Heusel, Ramsauer, Unterthiner, Nessler, and
  Hochreiter]{heusel2017fid}
M.~Heusel, H.~Ramsauer, T.~Unterthiner, B.~Nessler, and S.~Hochreiter.
\newblock {GANs} trained by a two time-scale update rule converge to a local
  {Nash} equilibrium.
\newblock In \emph{NIPS}, 2017.
\newblock
  \url{https://papers.neurips.cc/paper_files/paper/2017/hash/8a1d694707eb0fefe65871369074926d-Abstract.html}.

\bibitem[Radford et~al.(2021)]{radford2021clip}
A.~Radford et~al.
\newblock Learning transferable visual models from natural language
  supervision.
\newblock In \emph{ICML}, 2021.
\newblock \url{https://proceedings.mlr.press/v139/radford21a.html}.

\bibitem[Mittal et~al.(2013)Mittal, Soundararajan, and Bovik]{mittal2013niqe}
A.~Mittal, R.~Soundararajan, and A.~C. Bovik.
\newblock Making a ``completely blind'' image quality analyzer.
\newblock \emph{IEEE Signal Processing Letters}, 2013.
\newblock \url{https://live.ece.utexas.edu/research/quality/niqe_spl.pdf}.

\bibitem[Mittal et~al.(2012)Mittal, Moorthy, and Bovik]{mittal2012brisque}
A.~Mittal, A.~K. Moorthy, and A.~C. Bovik.
\newblock No-reference image quality assessment in the spatial domain.
\newblock \emph{IEEE Transactions on Image Processing}, 2012.
\newblock
  \url{https://live.ece.utexas.edu/research/quality/brisque_journal.pdf}.

\bibitem[Kirstain et~al.(2023)Kirstain, Polyak, Singer, Matiana, Penna, and
  Levy]{kirstain2023pickapic}
Y.~Kirstain, A.~Polyak, U.~Singer, S.~Matiana, J.~Penna, and O.~Levy.
\newblock {Pick-a-Pic}: An open dataset of user preferences for text-to-image
  generation.
\newblock In \emph{NeurIPS}, 2023.
\newblock
  \url{https://papers.nips.cc/paper_files/paper/2023/hash/73aacd8b3b05b4b503d58310b523553c-Abstract-Conference.html}.

\bibitem[Wiles et~al.(2025)]{wiles2025gecko}
O.~Wiles et~al.
\newblock Revisiting text-to-image evaluation with {Gecko}: On metrics,
  prompts, and human rating.
\newblock In \emph{ICLR}, 2025.
\newblock
  \url{https://proceedings.iclr.cc/paper_files/paper/2025/hash/0114e631f415a438d8fbb7c9a99c10c8-Abstract-Conference.html}.

\bibitem[Ma et~al.(2025)Ma, Wu, Sun, and Li]{ma2025hpsv3}
Y.~Ma, X.~Wu, K.~Sun, and H.~Li.
\newblock {HPSv3}: Towards wide-spectrum human preference score.
\newblock In \emph{ICCV}, pages 15086--15095, 2025.
\newblock
  \url{https://openaccess.thecvf.com/content/ICCV2025/html/Ma_HPSv3_Towards_Wide-Spectrum_Human_Preference_Score_ICCV_2025_paper.html}.

\bibitem[{TensorForger}(2026)]{steppe2026}
{TensorForger}.
\newblock {Steppe}: Generative latent upscalers, 2026.
\newblock \url{https://huggingface.co/TensorForger/Steppe-Flux.2}.

\bibitem[Immerk{\ae}r(1996)]{immerkaer1996fast}
John Immerk{\ae}r.
\newblock Fast noise variance estimation.
\newblock \emph{Computer Vision and Image Understanding}, 64\penalty0
  (2):\penalty0 300--302, September 1996.
\newblock ISSN 1077-3142.
\newblock \doi{10.1006/cviu.1996.0060}.

\bibitem[Wang et~al.(2025{\natexlab{b}})Wang, Li, Qi, Lin, Bai, Zhou, and
  Tong]{wang2025par}
C.~Wang, X.~Li, L.~Qi, X.~Lin, J.~Bai, Q.~Zhou, and Y.~Tong.
\newblock Conditional panoramic image generation via masked autoregressive
  modeling.
\newblock In \emph{Advances in Neural Information Processing Systems 38
  (NeurIPS 2025)}, 2025{\natexlab{b}}.
\newblock
  \url{https://proceedings.neurips.cc/paper_files/paper/2025/hash/2818054fc6de6dacdda0f142a3475933-Abstract-Conference.html}.

\bibitem[Sun et~al.(2025)Sun, Xu, Li, Ma, Deng, Jiang, and Shen]{sun2025smgd}
X.~Sun, M.~Xu, S.~Li, S.~Ma, X.~Deng, L.~Jiang, and G.~Shen.
\newblock Spherical manifold guided diffusion model for panoramic image
  generation.
\newblock In \emph{CVPR}, pages 5824--5834, 2025.
\newblock
  \url{https://openaccess.thecvf.com/content/CVPR2025/html/Sun_Spherical_Manifold_Guided_Diffusion_Model_for_Panoramic_Image_Generation_CVPR_2025_paper.html}.

\bibitem[Yang et~al.(2025{\natexlab{c}})]{yang2025matrix3d}
Z.~Yang et~al.
\newblock {Matrix-3D}: Omnidirectional explorable 3d world generation,
  2025{\natexlab{c}}.
\newblock arXiv:2508.08086, \url{https://arxiv.org/abs/2508.08086}.

\bibitem[Tirado-Gar{\'i}n and Civera(2025)]{tiradogarin2025anycalib}
Javier Tirado-Gar{\'i}n and Javier Civera.
\newblock {AnyCalib}: On-manifold learning for model-agnostic single-view
  camera calibration.
\newblock In \emph{ICCV}, 2025.
\newblock
  \url{https://openaccess.thecvf.com/content/ICCV2025/papers/Tirado-Garin_AnyCalib_On-Manifold_Learning_for_Model-Agnostic_Single-View_Camera_Calibration_ICCV_2025_paper.pdf}.

\bibitem[{LAION}(2023)]{laion_relaion_high_resolution}
{LAION}.
\newblock {ReLAION-high-resolution}.
\newblock Hugging Face Datasets, 2023.
\newblock Accessed: December 16, 2026,
  \url{https://huggingface.co/datasets/laion/relaion-high-resolution}.

\bibitem[Zhu et~al.(2026)Zhu, Huang, Xu, Li, Wu, Bai, Wu, Paul, and
  Tu]{zhu2026_4klsdb}
Zihao Zhu, Kuan-Ru Huang, Zhaoming Xu, Renjie Li, Bo~Wu, Ruizheng Bai, Mingyang
  Wu, Sayak Paul, and Zhengzhong Tu.
\newblock {4KLSDB}: A large-scale dataset for {4K} image restoration and
  text-to-image generation.
\newblock In \emph{Proceedings of the IEEE/CVF Conference on Computer Vision
  and Pattern Recognition Workshops}, pages 3052--3060, 2026.
\newblock DataCV Workshop.

\end{thebibliography}

\end{document}